\documentclass{article}
\ifdefined\pdfminorversion\pdfminorversion=7\fi

\usepackage{microtype}
\usepackage{graphicx}
\usepackage{booktabs}
\usepackage{multirow}
\usepackage{amsmath,amssymb}
\usepackage{xurl}
\usepackage[hyperfootnotes=false]{hyperref}
\usepackage[preprint]{icml2027}
\hypersetup{pdfsubject={Research Preprint}}

\icmltitlerunning{FutureBench: Temporal Generalization and Encoding Sensitivity in AI-Generated Image Detection}

\begin{document}

\twocolumn[
\icmltitle{FutureBench: Benchmarking Temporal Generalization and \mbox{Encoding Sensitivity in AI-Generated Image Detection}}

\begin{icmlauthorlist}
\icmlauthor{Xinghui Zhou}{ustc}
\icmlauthor{Heng Huang}{ustc}
\icmlauthor{Ming Mao}{ustc}
\icmlauthor{Weiming Zhang}{ustc}
\end{icmlauthorlist}

\icmlaffiliation{ustc}{University of Science and Technology of China, Hefei, Anhui, China}

\icmlcorrespondingauthor{Weiming Zhang}{zhangwm@ustc.edu.cn}

\icmlkeywords{synthetic image detection, temporal generalization, encoding sensitivity, paired evaluation, JPEG encoding}
\vskip 0.3in
]
\printAffiliationsAndNotice{}

\begin{abstract}
Do AI-generated image detectors remain reliable on recent uploads? A fixed DDA detector flags 3.4\% of Flickr photographs uploaded in 2018 and 6.5\% in 2025 as synthetic. These cohorts of 1,000 photographs each share a resolution mix but differ in cameras and content. We introduce FutureBench, a benchmark of 10,000 Flickr photographs uploaded after the latest weight release among the visual backbones we surveyed. Validation and evaluation share no uploader accounts. We pair 5,000 evaluation photographs with reconstructions from six variational autoencoders (VAEs) and compare two encodings: lossless PNG (Raw) and JPEG with matched quantization tables and chroma sampling (Aligned). All 14 detector configurations have lower mean balanced accuracy on Aligned across the six VAEs. The overall mean falls from 67.49\% to 57.65\%, almost entirely because detectors miss more reconstructions. Yet the Aligned ranking agrees more closely with the ranking across eight historical benchmarks (Spearman $\rho=0.749$ vs.\ $0.204$ for Raw). In two text-to-image studies of 1,000 photographs each, mean balanced accuracy across detectors falls on Aligned for all nine generators. We recommend reporting both class recalls, upload dates, and encoding settings. \href{https://github.com/graydove/FutureBench}{Data and code}.
\end{abstract}

\section{Introduction}
\label{sec:intro}

How often does a detector mistake a photograph for a synthetic image? The released DDA checkpoint~\citep{chen2025dda} flags 34 of 1,000 Flickr uploads from 2018 and 65 of 1,000 from 2025, before any choice of generator.

This observation motivates a question about \emph{temporal generalization}: how well do detectors perform on photographs uploaded after a reference date and on synthetic images derived from them? Across benchmark releases, the source photographs, generators, and file formats can all change at once. Even when both classes are saved as PNGs, photographs can retain traces of earlier JPEG compression. A detector could exploit those traces without recognizing the generator~\citep{grommelt2025fakejpeg}.

\begin{figure*}[t]
\centering
\includegraphics[width=475.16072pt,height=114.78197pt]{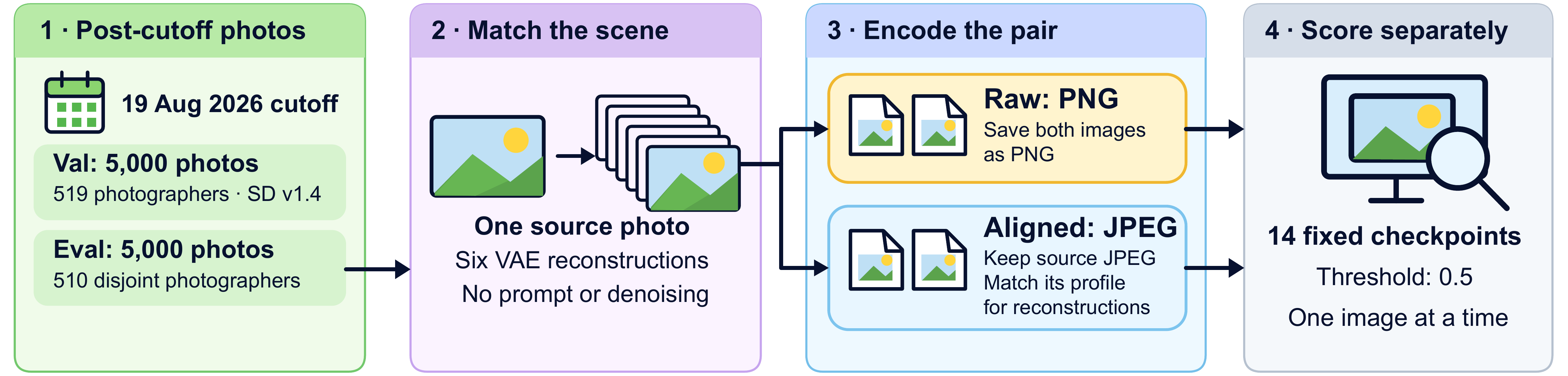}
\caption{We use Flickr uploader accounts as a proxy for photographers and keep accounts disjoint across splits. Each Eval photograph supplies six reconstructions. Both views contain the same scenes, and each detector scores one image at a time without access to its counterpart.}
\label{fig:overview}
\end{figure*}

FutureBench (Figure~\ref{fig:overview}) contains 10,000 Flickr photographs uploaded after August~19, 2026, the latest backbone weight release in our inventory. This cutoff dates the upload, not the first publication. FutureBench-Val pairs 5,000 photographs with Stable Diffusion (SD) v1.4 variational autoencoder (VAE) reconstructions. FutureBench-Eval pairs 5,000 photographs from a separate set of accounts with reconstructions from six other VAEs. Reconstruction keeps scene content approximately fixed.

\paragraph{The role of encoding.}
Our Raw view stores both classes as PNGs. Aligned keeps each source JPEG intact and encodes its reconstructions with the same quantization tables, component assignments, and chroma sampling factors. Across 30,000 pairs, the median reconstruction-to-source file size ratio is 97.4\% (interquartile range 94.6\%--99.5\%). Similar sizes do not imply equal quality or identical compression histories. Averaging over the six VAEs, we find lower balanced accuracy on Aligned for all 14 released detector configurations. The mean loss of 9.84 percentage points reflects a drop in reconstruction recall, while mean recall on photographs barely changes. Despite this drop, the ranking on Aligned more closely matches the historical ranking.

\paragraph{From reconstruction to text-to-image generation.}
Reconstruction controls scene content but omits the steps that turn a prompt into an image. We therefore extend FutureBench-Eval with two text-to-image studies. The first evaluates two closed-source systems. The second evaluates six open-weight models locally and includes MiniMax-H3 as an API comparison. For five families in the latter study, we compare generated images with reconstructions using the same source photographs and real-image scores. On Aligned, the mean difference in balanced accuracy (text-to-image minus reconstruction) is 6.43~percentage points, ranging from $-0.07$ for MiniMax to 11.66 for SD3.5.

\section{Related Work}
\label{sec:related}

\paragraph{Benchmark design.}
Benchmarks such as ForenSynths and GenImage test transfer across generators~\citep{wang2020cnngenerated,zhu2023genimage}, while RRDataset examines redistribution conditions~\citep{li2025rrdataset}. JPEG compression can itself predict the class label~\citep{grommelt2025fakejpeg}. FutureBench combines an explicit upload cutoff with two encodings of the same evaluation pairs. We can thus vary the encoding while holding the scenes, generators, and detector checkpoints fixed.

\paragraph{Temporal generalization.}
AI-GenBench orders generators by release date to test whether detectors recognize images from newer models~\citep{pellegrini2025aigenbench}. The photographs used to measure false alarms can be much older. \citet[Tables~1--2]{keuper2026real} trace the repeated use of ImageNet (2009), COCO (2014), and LSUN (2015) across detection benchmarks. These years date the collections, not the individual photographs.

\citet{chen2025dda} observed synthetic-like artifacts in some smartphone photos and suggested that AI-based camera enhancements might contribute. In LAION-Mobile, heavier neural processing was associated with more false alarms for some detectors and fewer for others~\citep{vonstryk2026laionmobile}.

In a study of posts on X from 2023 to 2025, \citet{chrysidis2026syntheticshift} found that detectors missed more generated images over time while false-positive rates on miscaptioned real images remained relatively stable. We compare false-positive rates across six Flickr upload years with the same DDA checkpoint and threshold. This comparison describes differences between cohorts without attributing them to camera processing or calendar time alone.

\paragraph{Representations and detector training.}
Detectors based on visual foundation models differ in how they exploit pretrained features. FatFormer combines spatial and frequency evidence~\citep{liu2024fatformer}, C2P-CLIP learns category-common prompts~\citep{tan2025c2p}, and AIDE combines semantic and low-level cues~\citep{yan2025sanity}. GAPL learns generator-aware prototypes~\citep{qin2025gapl}, ForensicConcept learns forensic concepts~\citep{zhou2026forensicconcept}, and PROBE exploits failures in generative space~\citep{cao2026detectors}. Other approaches change which examples or features drive learning: B-Free uses self-conditioned generation and inpainting~\citep{guillaro2025biasfree}, DEAR prunes fragile features and refines examples through inpainting~\citep{kim2026dear}, and Stay-Positive emphasizes synthetic evidence~\citep{rajan2025staypositive}. DDA aligns training examples in pixel and frequency space~\citep{chen2025dda}.

\section{Benchmark Construction}
\label{sec:design}

\subsection{Design and Scope}
We separate the choice of photographs from the choice of synthetic counterparts. First, we compare COCO and Flickr using the same validation VAE and PNG encoding. On Eval, we vary the encoding while holding the photographs, reconstructions, and detectors fixed. We also test images generated from text alone and compare them with reconstructions for families represented in both tasks. The upload cutoff defines which photographs qualify for FutureBench; it does not isolate the effect of calendar time.

\subsection{Cutoff and Photographs}
We set the cutoff at the initial MoEViE-H14-448 checkpoint commit (August~19, 2026, 00:55:13~UTC). This was the latest weight release among the visual backbones we surveyed (Appendix~\ref{app:repro}). It dates a backbone release, not the end of any detector's training. We obtain Flickr photographs through the API and an existing archive. The Val and Eval manifests record photo and photographer IDs, attribution, and the CC~BY~4.0 license.

\pagebreak
Val uploads span August~20 at 00:26:28 to October~16 at 04:06:33 UTC; Eval uploads span August~20 at 00:07:06 to October~16 at 04:40:51 UTC, all in 2026. Recorded capture dates precede the cutoff day for 1,476 Val (29.52\%) and 1,404 Eval (28.08\%) photographs. Capture dates may be inaccurate, and later uploads do not rule out earlier publication or pretraining exposure.

\subsection{Why FutureBench-Val?}
\label{sec:val-motivation}

Would the same validation task look equally difficult on an established dataset and on more recent Flickr uploads? We compare frozen visual backbones on the two cohorts without adapting them to either cohort.

\paragraph{Validation controls.}
COCO Val~\citep{lin2014coco} and FutureBench-Val each contain 5,000 photographs paired with SD~v1.4 VAE reconstructions~\citep{rombach2022high}. We store both classes as native-resolution PNGs. FutureBench-Val covers 519 photographers. The median long edge is 2,048 pixels on Flickr versus 640 on COCO Val. To test whether a gap is specific to COCO Val, we also reconstruct 1,000 MSCOCO Train photographs disjoint from both COCO Val and the reference bank used below.

\paragraph{Probes.}
For six backbones with compatible text encoders, we classify an image as synthetic if its cosine similarity to the synthetic prompt exceeds that to the real prompt. We average balanced accuracy (B.Acc) over 20 prespecified prompt pairs. For all 11 backbones, we also classify by the nearest neighbor (1-NN) in frozen feature space. We average over 20 shared draws of 1,000 labeled pairs from a bank of 2,000 MSCOCO Train pairs. The bank contains JPEG photographs and PNG reconstructions, whereas both query cohorts use PNGs for both classes. Unlike the text probe, 1-NN uses labeled COCO examples and may therefore favor COCO queries. Neither probe fits weights or tunes thresholds on the query cohorts (Appendix~\ref{app:repro}).

\begin{figure}[t]
\centering
\includegraphics[width=\columnwidth]{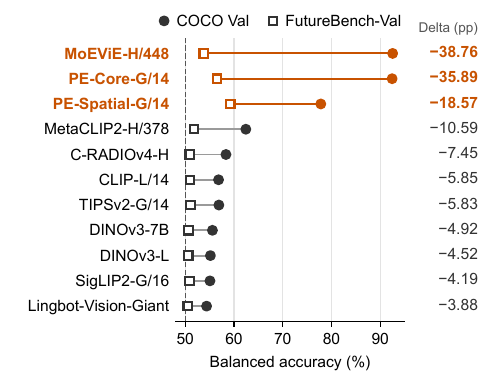}
\caption{Frozen 1-NN results from Table~\ref{tab:val}, ordered by the drop from COCO Val to FutureBench-Val. The highlighted backbones have the three largest drops. Differences are FutureBench-Val minus COCO Val, in percentage points (pp); the dashed line marks the 50\% chance level.}
\label{fig:val-comparison}
\end{figure}

\paragraph{Does the gap depend on the COCO split?}
PE-Core and MoEViE score higher on COCO Val than on FutureBench-Val for every prompt pair, by 17.38 and 26.40 percentage points (pp) on average, respectively (Table~\ref{tab:val}). The largest 1-NN gaps are 38.76~pp for MoEViE, 35.89 for PE-Core, and 18.57 for PE-Spatial (Figure~\ref{fig:val-comparison}). Across these two text-based and three nearest-neighbor comparisons, COCO Val and the held-out MSCOCO Train sample differ by at most 0.54~pp, and all five 95\% bootstrap intervals for that difference include zero. The gap thus extends to other COCO images and does not establish exposure to specific validation photographs during pretraining.

\begin{table*}[t]
\centering
\caption{FutureBench-Val as a check on COCO Val. Entries are mean B.Acc (\%) over 20 text prompt pairs or 20 labeled frozen 1-NN reference draws. COCO Val and FutureBench-Val each contain 5,000 real--reconstruction pairs; the held-out MSCOCO Train control contains 1,000. All query cohorts use the same SD~v1.4 VAE and PNG recipe. $\Delta$ is FutureBench-Val minus COCO Val (pp), computed before rounding. \textit{Not applicable} means there is no compatible native text-scoring path in this protocol.}
\label{tab:val}
\small
\setlength{\tabcolsep}{2pt}
\begin{tabular*}{\textwidth}{@{\extracolsep{\fill}}lcccccccc@{}}
\toprule
& \multicolumn{4}{c}{\textbf{Text zero-shot}} & \multicolumn{4}{c}{\textbf{Frozen 1-NN}} \\
\cmidrule(lr){2-5}\cmidrule(lr){6-9}
Backbone & \shortstack{MSCOCO\\Train} & \shortstack{COCO\\Val} & \shortstack{FutureBench\\Val} & $\Delta$
         & \shortstack{MSCOCO\\Train} & \shortstack{COCO\\Val} & \shortstack{FutureBench\\Val} & $\Delta$ \\
\midrule
CLIP-L/14~\citep{radford2021clip} & 51.57 & 51.78 & 50.59 & $-1.20$ & 56.20 & 56.83 & 50.99 & $-5.85$ \\
SigLIP2-G/16~\citep{tschannen2025siglip2} & 52.93 & 52.95 & 50.35 & $-2.60$ & 55.20 & 55.07 & 50.88 & $-4.19$ \\
PE-Core-G/14~\citep{bolya2025perception} & 72.56 & 72.08 & 54.71 & $-17.38$ & 92.48 & 92.44 & 56.55 & $-35.89$ \\
PE-Spatial-G/14~\citep{bolya2025perception} & \multicolumn{4}{c}{\textit{Not applicable}} & 77.84 & 77.81 & 59.24 & $-18.57$ \\
DINOv3-L~\citep{simeoni2025dinov3} & \multicolumn{4}{c}{\textit{Not applicable}} & 54.91 & 55.16 & 50.64 & $-4.52$ \\
DINOv3-7B~\citep{simeoni2025dinov3} & \multicolumn{4}{c}{\textit{Not applicable}} & 54.83 & 55.58 & 50.66 & $-4.92$ \\
MetaCLIP2-H/378~\citep{chuang2025metaclip2} & 52.20 & 52.25 & 50.72 & $-1.52$ & 62.38 & 62.43 & 51.83 & $-10.59$ \\
C-RADIOv4-H~\citep{ranzinger2026cradiov4} & \multicolumn{4}{c}{\textit{Not applicable}} & 58.98 & 58.35 & 50.90 & $-7.45$ \\
TIPSv2-G/14~\citep{cao2026tipsv2} & 49.49 & 49.66 & 49.60 & $-0.05$ & 56.57 & 56.90 & 51.07 & $-5.83$ \\
Lingbot-Vision-Giant~\citep{fu2026lingbotvision} & \multicolumn{4}{c}{\textit{Not applicable}} & 54.30 & 54.38 & 50.50 & $-3.88$ \\
MoEViE-H/448~\citep{zhang2026moevie} & 84.08 & 83.54 & 57.14 & $-26.40$ & 92.66 & 92.54 & 53.78 & $-38.76$ \\
\bottomrule
\end{tabular*}
\end{table*}

\subsection{FutureBench-Eval}

Eval contains 5,000 photographs from 510 photographers. Val and Eval share neither photo IDs nor photographer IDs, although re-uploads under different accounts may remain. For each Eval photo we run six frozen VAEs: FLUX.1, FLUX.2, KVAE, MiniMax, Qwen2.1, and SD3.5 (Appendix~\ref{app:repro}). None is used for Val. We do not assume that these VAEs were absent from detector training.

\subsection{Synthetic Counterparts}

For a real RGB image $x$ and a VAE $v$ with encoder $E_v$ and decoder $D_v$, the counterpart is
\begin{equation}
    \tilde{x}_v = \mathrm{crop}\big(D_v(\mu_v(\mathrm{pad}(x)))\big),
\end{equation}
where $\mu_v$ is the posterior mode returned by $E_v$. Padding makes the image dimensions compatible with the VAE, and cropping restores the original dimensions. We use no text prompt, denoising, or posterior sampling. Reconstructing each photograph keeps scene content approximately fixed rather than sampling the two classes from different scenes. Detectors can still respond to interactions between the VAE, the source image, and subsequent compression. Reconstruction does not reproduce the full text-to-image generation process.

\subsection{Raw and Aligned Views}
\label{sec:formats}

\paragraph{Raw.}
We decode each archived JPEG, apply its EXIF orientation, and store the result as a lossless PNG. We also store the VAE output as a PNG. Thus ``Raw'' does not mean camera RAW: the photograph retains traces of earlier JPEG compression, while the last lossy transformation of the reconstruction is the VAE itself.

\paragraph{Aligned.}
We retain the original JPEG for each photograph. We encode its reconstructions with IJG libjpeg~9f, using the source quantization tables, component-to-table assignments, and sampling factors, including a grayscale profile for grayscale sources. We preserve the reconstruction dimensions and do not copy EXIF or ICC metadata. The photographs decode to the same RGB pixels in both views after orientation correction. For detectors that ignore EXIF orientation, two photographs can differ across views.

\paragraph{What alignment controls.}
Even with matched JPEG settings, compression histories can differ. A photograph may have been compressed repeatedly, and its reconstruction may inherit traces of those earlier steps. JPEG quantization also changes the reconstructed pixels. A loss under Aligned could reflect weaker label-correlated JPEG cues, weaker reconstruction artifacts, or both. Our paired comparison measures the net effect of changing the input pipeline; it does not identify which cues a detector learned.

\begin{table*}[t]
\centering
\caption{FutureBench-Eval (Raw). Each VAE's reconstructions are compared with the same 5,000 Flickr photos at threshold 0.5. B.Acc and AUROC are percentages, and AUROC is averaged across the six VAEs. Rows follow publication order. Bold marks the highest score in each column; underlining marks the second-highest score in each B.Acc column.}
\label{tab:eval-raw}

\small
\setlength{\tabcolsep}{2.5pt}
\begin{tabular*}{\textwidth}{@{\extracolsep{\fill}}lcccccc cc@{}}
\toprule
& \multicolumn{6}{c}{\textbf{Balanced accuracy by VAE}}
& \multicolumn{2}{c}{\textbf{Across VAEs}} \\
\cmidrule(lr){2-7}\cmidrule(lr){8-9}
Method & FLUX.1 & FLUX.2 & KVAE & MiniMax & Qwen2.1 & SD3.5 & Mean B.Acc & AUROC \\
\midrule
FatFormer~\citep{liu2024fatformer} & 51.57 & 52.51 & 52.55 & 54.43 & 51.43 & 51.42 & 52.32 & 55.45 \\
DRCT~\citep{chen2024drct} & 56.25 & 56.86 & 58.32 & 54.73 & 61.99 & 63.54 & 58.62 & 63.45 \\
C2P-CLIP~\citep{tan2025c2p} & \underline{69.38} & \underline{80.13} & 81.44 & 79.55 & 81.58 & 80.86 & 78.82 & 89.78 \\
AIDE~\citep{yan2025sanity} & 57.57 & 74.73 & 79.78 & \underline{86.48} & 70.53 & 90.65 & 76.62 & 86.24 \\
AlignedForensics~\citep{rajan2025aligned} & 50.62 & 50.45 & 50.64 & 52.25 & 50.87 & 66.95 & 53.63 & 63.39 \\
B-Free~\citep{guillaro2025biasfree} & 54.90 & 54.26 & 53.65 & 69.74 & 49.94 & 69.53 & 58.67 & 71.35 \\
Corvi+~\citep{rajan2025staypositive} & 58.29 & 78.18 & \underline{83.08} & 80.41 & \textbf{99.53} & \textbf{99.68} & \underline{83.20} & \textbf{97.82} \\
Rajan+~\citep{rajan2025staypositive} & 50.20 & 49.96 & 50.02 & 56.29 & 52.08 & 69.64 & 54.70 & 83.46 \\
DDA~\citep{chen2025dda} & 65.48 & 66.39 & 74.37 & 82.08 & 69.41 & 77.73 & 72.58 & 84.65 \\
GAPL~\citep{qin2025gapl} & 66.36 & 70.04 & 68.84 & 83.18 & 73.78 & 79.15 & 73.56 & 81.86 \\
DEAR-c~\citep{kim2026dear} & \textbf{77.75} & \textbf{87.01} & \textbf{88.74} & 67.89 & \underline{99.24} & \underline{99.24} & \textbf{86.64} & 95.54 \\
DEAR-r~\citep{kim2026dear} & 54.01 & 52.57 & 53.48 & 79.45 & 61.30 & 90.80 & 65.27 & 79.34 \\
ForensicConcept~\citep{zhou2026forensicconcept} & 62.06 & 60.38 & 68.35 & 73.15 & 68.85 & 66.47 & 66.54 & 72.29 \\
PROBE~\citep{cao2026detectors} & 58.80 & 54.39 & 56.42 & \textbf{88.10} & 52.85 & 71.40 & 63.66 & 82.66 \\
\bottomrule
\end{tabular*}

\end{table*}

\begin{table*}[t]
\centering
\caption{FutureBench-Eval (Aligned). Photo IDs, pre-encoding reconstructions, and detector settings match Raw; each reconstruction is encoded with its source JPEG's quantization tables and sampling factors. Rows follow publication order. Bold marks the highest score in each column; underlining marks the second-highest score in each B.Acc column.}
\label{tab:eval-aligned}

\small
\setlength{\tabcolsep}{2.5pt}
\begin{tabular*}{\textwidth}{@{\extracolsep{\fill}}lcccccc cc@{}}
\toprule
& \multicolumn{6}{c}{\textbf{Balanced accuracy by VAE}}
& \multicolumn{2}{c}{\textbf{Across VAEs}} \\
\cmidrule(lr){2-7}\cmidrule(lr){8-9}
Method & FLUX.1 & FLUX.2 & KVAE & MiniMax & Qwen2.1 & SD3.5 & Mean B.Acc & AUROC \\
\midrule
FatFormer~\citep{liu2024fatformer} & 49.09 & 49.11 & 49.13 & 49.32 & 48.90 & 48.71 & 49.04 & 46.44 \\
DRCT~\citep{chen2024drct} & 50.81 & 51.93 & 54.95 & 49.82 & 60.59 & 58.71 & 54.47 & 57.16 \\
C2P-CLIP~\citep{tan2025c2p} & 52.47 & 50.63 & 51.64 & 48.27 & 52.60 & 51.84 & 51.24 & 52.81 \\
AIDE~\citep{yan2025sanity} & 50.33 & 49.89 & 51.49 & 50.30 & 49.74 & 50.42 & 50.36 & 52.43 \\
AlignedForensics~\citep{rajan2025aligned} & 50.09 & 50.02 & 50.00 & 50.31 & 50.54 & 60.31 & 51.88 & 71.08 \\
B-Free~\citep{guillaro2025biasfree} & 53.44 & 53.52 & 53.26 & 71.44 & 52.47 & 64.94 & 58.18 & 72.04 \\
Corvi+~\citep{rajan2025staypositive} & 52.97 & 50.72 & 50.97 & 63.69 & \underline{82.70} & \underline{83.99} & \underline{64.17} & 85.87 \\
Rajan+~\citep{rajan2025staypositive} & 50.06 & 49.97 & 49.95 & 51.35 & 51.32 & 61.47 & 52.35 & 76.70 \\
DDA~\citep{chen2025dda} & \underline{59.06} & \textbf{57.99} & \underline{61.63} & \underline{73.71} & 63.68 & 64.98 & 63.51 & 76.09 \\
GAPL~\citep{qin2025gapl} & 57.63 & 55.18 & 58.99 & 69.25 & 61.98 & 61.22 & 60.71 & 67.44 \\
DEAR-c~\citep{kim2026dear} & \textbf{61.56} & 53.99 & 54.38 & 62.42 & \textbf{87.75} & \textbf{91.40} & \textbf{68.58} & \textbf{87.46} \\
DEAR-r~\citep{kim2026dear} & 50.92 & 50.38 & 50.66 & 67.20 & 56.28 & 71.88 & 57.89 & 78.04 \\
ForensicConcept~\citep{zhou2026forensicconcept} & 58.41 & \underline{56.94} & \textbf{63.50} & 69.01 & 65.19 & 62.59 & 62.61 & 66.94 \\
PROBE~\citep{cao2026detectors} & 56.16 & 53.11 & 54.82 & \textbf{89.25} & 54.30 & 64.94 & 62.10 & 81.74 \\
\bottomrule
\end{tabular*}
\end{table*}

\section{Evaluation Protocol}
\label{sec:setup}

\paragraph{Detectors.}
We evaluate 14 released configurations from 12 families (Section~\ref{sec:related}). DEAR contributes DEAR-c and DEAR-r; Stay-Positive contributes Corvi+ and Rajan+. ForensicConcept denotes the DINOv3 variant unless otherwise stated. We use FatFormer's four-class ProGAN checkpoint and DRCT's GenImage SD~v1.4 CLIP-L/14 checkpoint. Each detector uses the same weights and its own native input transform in both views (Appendix~\ref{app:repro}). Appendix~\ref{app:alignedforensics} details the AlignedForensics and Stay-Positive results. We order methods by conference opening date, breaking ties by name, and use publication dates for nonconference papers. Each score therefore describes a complete configuration, not the effect of an individual design choice. Appendices~\ref{app:threshold}, \ref{app:op}, and~\ref{app:selection} report separate analyses of validation choices.

\paragraph{Metrics.}
For detector $m$, higher scores $s_m(x)\in[0,1]$ favor the synthetic class. We use a threshold of 0.5 unless stated otherwise. Let $R$ denote the photographs and $G_v$ the reconstructions from VAE $v\in\mathcal{V}$. On Eval, $|R|=|G_v|=5000$ and $|\mathcal{V}|=6$. Balanced accuracy weights real and synthetic recall equally:
\begin{align}
    \mathrm{TNR}_m &= \frac{1}{|R|}\sum_{x\in R}\mathbf{1}[s_m(x)<0.5],\\
    \mathrm{TPR}_{m,v} &= \frac{1}{|G_v|}\sum_{x\in G_v}\mathbf{1}[s_m(x)\ge 0.5],\\
    \mathrm{B.Acc}_{m,v} &= \tfrac{1}{2}\big(\mathrm{TNR}_m+\mathrm{TPR}_{m,v}\big).
\end{align}
We average B.Acc equally across VAEs. Because every VAE is evaluated against the same photographs, this mean satisfies
\begin{equation}
    \overline{\mathrm{B.Acc}}_m=\tfrac{1}{2}\big(\mathrm{TNR}_m+\overline{\mathrm{TPR}}_m\big),
\end{equation}
where $\overline{\mathrm{TPR}}_m$ averages reconstruction recall over VAEs. We also average the area under the ROC curve (AUROC) over VAEs. For each VAE, AUROC estimates the probability that a randomly drawn reconstruction scores higher than a randomly drawn photograph, with half credit for ties. We use native logits when available. Each configuration receives equal weight in cross-detector means. We compute differences before rounding. For a fixed detector and view, real recall is identical across the six VAE columns. A 1~pp gap in B.Acc between VAEs thus corresponds to a 2~pp gap in reconstruction recall (Appendix~\ref{app:full}).

\paragraph{Paired uncertainty.}
Each photograph contributes to all six VAE groups in both views, and a photographer may contribute several photographs. We therefore resample photographers~\citep{field2007cluster}, keeping all images and scores for each sampled photographer together across views and detectors. We report 95\% confidence intervals (CIs) from 20,000 resamples for paired Eval contrasts (Appendix~\ref{app:op}). These intervals condition on the six VAEs and the fitted models.

\begin{figure}[t]
\centering
\includegraphics[width=0.96\columnwidth]{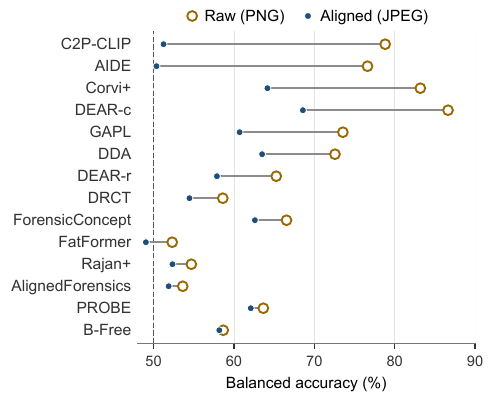}
\caption{Mean B.Acc over six VAEs at threshold 0.5, sorted by Aligned minus Raw. The dashed line marks chance (50\%).}
\label{fig:comparison}
\end{figure}

\section{Results}
\label{sec:results}

\begin{table*}[t]
\centering
\caption{Historical scores and rank agreement with FutureBench-Eval. Top: macro B.Acc (\%) by configuration, in publication order. The Aligned column averages six VAEs. Superscripts B and D mark reported and derived scores under the source protocols (Appendix~\ref{app:history}). Bottom: Spearman correlations across 14 configurations between each Eval ranking and the historical rankings. ``All eight'' uses the rank of each configuration's mean B.Acc across suites, not its mean rank.}
\label{tab:legacy}
\small
\setlength{\tabcolsep}{1.5pt}
\begin{tabular*}{\textwidth}{@{\extracolsep{\fill}}lcccccccc c@{}}
\toprule
\multirow{2}{*}[-6pt]{Method} & \multicolumn{8}{c}{Historical benchmarks (B.Acc)} & \textbf{FutureBench} \\
\cmidrule(lr){2-9}\cmidrule(l){10-10}
& \shortstack{AIGI\\Bench} & Chameleon & \shortstack{RR\\Dataset} & \shortstack{Foren\\Synths} & GenImage &
AIGCDB & \shortstack{AIGI-\\Holmes} & LOKI & \shortstack{Aligned\\B.Acc} \\
\midrule
FatFormer~\citep{liu2024fatformer} & 54.42 & 51.11 & 52.99 & 86.16 & 61.02 & 84.91 & 64.04 & 64.24 & 49.04 \\
DRCT~\citep{chen2024drct} & 52.66 & 57.72 & 51.92 & 68.90 & 88.85 & 83.21 & 85.27 & 61.56 & 54.47 \\
C2P-CLIP~\citep{tan2025c2p} & 46.57 & 51.29 & 55.77 & 46.42 & 77.26 & 84.57 & 92.99 & 64.79 & 51.24 \\
AIDE~\citep{yan2025sanity} & 61.21\textsuperscript{D} & 59.35 & 61.07 & 42.42 & 61.07 & 82.50 & 80.55\textsuperscript{D} & 72.77 & 50.36 \\
AlignedForensics~\citep{rajan2025aligned} & 71.67 & 65.79 & 65.11 & 51.58 & 77.60 & 68.04 & 83.23 & 74.11 & 51.88 \\
B-Free~\citep{guillaro2025biasfree} & 83.35 & 76.61 & 72.33 & 88.93 & 89.30\textsuperscript{B} & 89.25 & 96.89 & 78.14 & 58.18 \\
Corvi+~\citep{rajan2025staypositive} & 69.99 & 62.95 & 71.33 & 65.87 & 87.58 & 77.88 & 95.19 & 79.96 & 64.17 \\
Rajan+~\citep{rajan2025staypositive} & 68.80 & 62.20 & 62.40 & 54.95 & 80.73 & 71.01 & 86.06 & 75.72 & 52.35 \\
DDA~\citep{chen2025dda} & 83.18 & 82.41 & 75.99 & 81.39 & 91.74 & 85.35 & 96.35 & 77.17 & 63.51 \\
GAPL~\citep{qin2025gapl} & 78.04 & 69.30 & 76.61 & 90.95 & 95.56 & 97.43 & 98.39 & 77.47 & 60.71 \\
DEAR-c~\citep{kim2026dear} & 80.18 & 77.05\textsuperscript{D} & 79.06 & 68.89 & 89.15 & 76.94 & 99.19 & 78.87 & 68.58 \\
DEAR-r~\citep{kim2026dear} & 77.58 & 72.95\textsuperscript{D} & 75.88 & 57.46 & 86.73 & 74.64 & 97.69 & 79.95 & 57.89 \\
ForensicConcept~\citep{zhou2026forensicconcept} & 75.55 & 70.21 & 66.35 & 79.68 & 86.85 & 85.23 & 87.28 & 76.67 & 62.61 \\
PROBE~\citep{cao2026detectors} & 89.88 & 87.16 & 76.43 & 86.66 & 97.47 & 90.20 & 98.49 & 79.28 & 62.10 \\
\midrule
\textbf{Mean} & 70.93 & 67.58 & 67.37 & 69.30 & 83.64 & 82.23 & 90.12 & 74.34 & 57.65 \\
\midrule
\textbf{Eval view} & \multicolumn{8}{c}{Spearman $\rho$ with each historical benchmark above} & \textbf{All eight} \\
Raw & 0.108 & 0.204 & 0.429 & $-0.182$ & 0.218 & 0.081 & 0.486 & 0.411 & 0.204 \\
Aligned & 0.670 & 0.745 & 0.767 & 0.402 & 0.763 & 0.218 & 0.741 & 0.741 & 0.749 \\
\bottomrule
\end{tabular*}
\end{table*}

\subsection{Q1: Do historical detector rankings transfer to FutureBench?}

For each of the 14 configurations, we average B.Acc equally across the eight historical benchmarks in Table~\ref{tab:legacy}. We compare the resulting ranking with the ranking by mean B.Acc across six VAEs in each view. Unrounded scores give Spearman's $\rho=0.204$ on Raw and $0.749$ on Aligned. All eight benchmarks also show higher rank agreement with Aligned when considered separately. Restricting the historical mean to the four suites with local scores for every configuration (RRDataset, ForenSynths, AIGCDB, and LOKI) gives $\rho=0.090$ on Raw and $0.679$ on Aligned. Some configurations share a detector family.

\begin{figure*}[t]
\begin{minipage}[t]{\columnwidth}
\centering
\includegraphics[width=\linewidth]{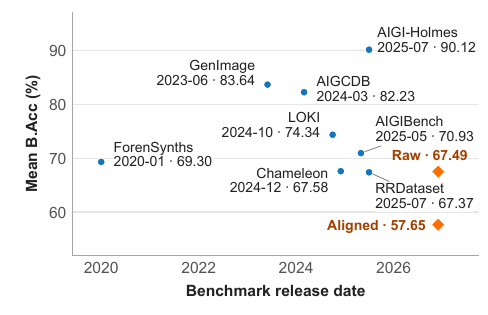}
\caption{Mean B.Acc across 14 configurations, plotted by benchmark release date. Both FutureBench views (diamonds) use the Aligned manifest date (December 2026). RRDataset and AIGCDB use the final test set and SDXL update, respectively. Protocols differ across benchmarks.}
\label{fig:release-dates}
\end{minipage}\hfill
\begin{minipage}[t]{\columnwidth}
\centering
\includegraphics[width=\linewidth]{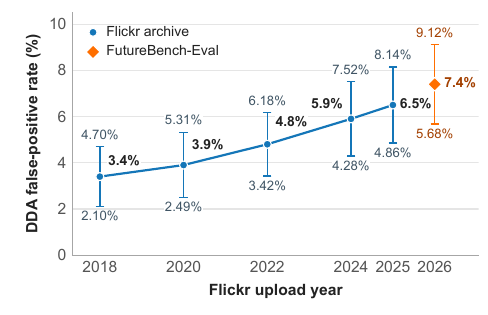}
\caption{Bold values show DDA false-positive rates on 1,000 Flickr photographs per upload year. Bars show 95\% confidence intervals clustered by account, with both limits labeled. Circles denote mixed-resolution cohorts. The diamond marks the Eval subset (2,048-pixel long edge).}
\label{fig:flickr-years}
\end{minipage}
\end{figure*}

Closer rank agreement does not imply higher accuracy. Mean B.Acc on Aligned (57.65\%) is below all eight historical means, whereas Raw (67.49\%) falls between RRDataset and Chameleon. Nor does a high historical score guarantee a lead on a particular VAE: PROBE outperforms ForensicConcept on GenImage but trails it by 16~pp on Raw Qwen2.1. The benchmarks differ in content, generators, preprocessing, and splits. Figure~\ref{fig:release-dates} therefore compares benchmark releases rather than estimating a loss over time.

\paragraph{One detector, one platform, six upload years.}
We score 1,000 Flickr photographs per upload year with the same released DDA checkpoint and a native $336\times336$ center crop. The false-positive rate (FPR) is the fraction with scores at or above 0.5. In each archive cohort, 80\% of photographs have a 2,048-pixel long edge and 20\% have a 1,024-pixel long edge (Appendix~\ref{app:flickr-years}). All photographs in the 2026 FutureBench-Eval subset have a 2,048-pixel long edge.

Across the six cohorts, the fitted FPR increases by $0.496$~pp per year (95\% CI $[0.276,0.716]$; Figure~\ref{fig:flickr-years}). DDA flags 3.4\% of the 2018 photographs and 7.4\% of the 2026 Eval subset. This difference of 4.00~pp (95\% CI $[1.84,6.16]$) amounts to 40 additional false alarms per 1,000 photographs. Without the 2026 subset, the slope is $0.451$~pp per year (95\% CI $[0.195,0.708]$).

The endpoint depends on the sample. In a separate set of 1,000 Flickr uploads from 2026 with the same resolution mix as the earlier archive cohorts, the FPR is 5.4\%. Unlike the benchmark comparison in Figure~\ref{fig:release-dates}, Figure~\ref{fig:flickr-years} holds the platform and detector fixed. Neither comparison isolates the effect of calendar time.

\paragraph{Planned refresh.}
Each month, we plan to replace the oldest 20\% of Eval uploads and their reconstructions in both views, maintain photographer disjointness, and archive previous releases and manifests.

\subsection{Q2: How sensitive are detectors to JPEG encoding?}

\paragraph{A loss concentrated in reconstruction recall.}
For all 14 configurations, B.Acc averaged over the six VAEs is lower on Aligned (Tables~\ref{tab:eval-raw} and~\ref{tab:eval-aligned}; Figure~\ref{fig:comparison}). Mean B.Acc falls from 67.49\% to 57.65\%, a loss of 9.84~pp (paired 95\% CI $[9.62,10.06]$). As expected from the near-identical real inputs, mean real recall rounds to 86.92\% in both views, but mean reconstruction recall falls from 48.06\% to 28.38\%. Because B.Acc weights the classes equally, the 19.68~pp change in reconstruction recall accounts for essentially the entire loss.

\paragraph{Do the scores still rank images correctly?}
C2P-CLIP drops from 78.82\% to 51.24\% B.Acc and AIDE from 76.62\% to 50.36\%. Both also lose most of their ranking ability: AUROC falls from 89.78\% to 52.81\% for C2P-CLIP and from 86.24\% to 52.43\% for AIDE. Changing the decision threshold cannot restore the lost ranking information. These losses are consistent with reliance on JPEG cues, but quantization could also obscure reconstruction artifacts.

\paragraph{Why a small gap can mislead.}
PROBE loses only 1.56~pp of B.Acc, from 63.66\% to 62.10\%. Its AUROC remains above 81\% in both views, yet at threshold 0.5 it detects only 29.54\% of Raw and 26.39\% of Aligned reconstructions. A small change in B.Acc can thus coexist with poor recall at the chosen operating point.

\paragraph{Changing the encoding of one class at a time.}
Holding the photographs fixed as Raw PNGs and switching only the reconstructions to source-matched JPEGs lowers B.Acc by 18.06~pp for DEAR-c, 9.06 for DDA, 0.49 for B-Free, and 4.15 for DRCT. Re-encoding only the photographs at JPEG quality factor 75 (QF75) raises DRCT's B.Acc by 19.93~pp but changes the others by at most 1.26~pp. In a separate fixed-quality test, re-encoding only the reconstructions at QF75 costs DRCT 24.04~pp. Re-encoding both classes at QF75 costs just 4.11~pp because the two effects largely cancel (Appendix~\ref{app:followup-jpeg}).

\begin{figure*}[t]
\centering
\includegraphics[width=0.99\textwidth]{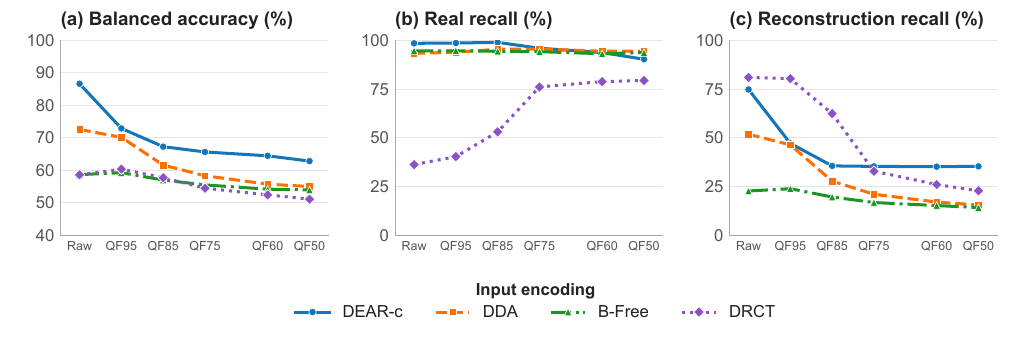}
\caption{Sensitivity to JPEG quality on FutureBench-Eval. Raw uses stored PNGs; at each QF, both classes use the same 4:4:4 JPEG profile. (a) Balanced accuracy; (b) real recall; (c) mean reconstruction recall across six VAEs. Checkpoints and thresholds are fixed.}
\label{fig:jpeg-qf-sweep}
\end{figure*}

\paragraph{Matching quality across classes.}
Even with identical encoder settings for both classes, B.Acc varies with the quality factor (Figure~\ref{fig:jpeg-qf-sweep}). Across five settings, the within-detector range of B.Acc is between 5.31 and 15.15~pp. Lowering quality from QF95 to QF50 raises DRCT's real recall from 40.34\% to 79.42\% but lowers its reconstruction recall from 80.35\% to 22.83\%.

\section{Does JPEG Sensitivity Extend to Text-to-Image Generation?}
\label{sec:t2i}

In two text-to-image (T2I) studies, generators receive descriptions but no source pixels. Each study uses 1,000 FutureBench-Eval photographs. Codex describes photographs from 232 photographers for GPT-Image-2.6 Sunburst and Nano-Banana-3. In the second study, Qwen3.5-9B describes photographs from 379 photographers for six local open-weight models and the MiniMax-H3 API. The two samples share 329 photographs. Because the remaining photographs and the captioning procedures differ, we compare encodings within each study.

\begin{table}[t]
\centering
\caption{Text-to-image B.Acc (\%) at threshold 0.5, averaged over 14 detector configurations. \emph{Lower} counts configurations with lower B.Acc on Aligned. The two groups use different sets of source photographs.}
\label{tab:t2i-summary}
\small
\begin{tabular*}{\columnwidth}{@{\extracolsep{\fill}}lrrr@{}}
\toprule
Generator & Raw & Aligned & Lower \\
\midrule
GPT-Image-2.6 Sunburst & 77.01 & 69.40 & 12/14 \\
Nano-Banana-3 & 78.10 & 70.08 & 14/14 \\
\midrule
FLUX.1-dev & 75.10 & 63.29 & 14/14 \\
FLUX.2-dev & 72.82 & 55.16 & 13/14 \\
Qwen-Image-2.1 & 77.88 & 69.05 & 12/14 \\
SD3.5-Large & 88.22 & 76.62 & 14/14 \\
Ming-Image-0.2-Design & 84.46 & 75.79 & 13/14 \\
FLUX-3 Image Klein & 76.69 & 61.55 & 14/14 \\
MiniMax-H3 & 70.56 & 62.14 & 12/14 \\
\bottomrule
\end{tabular*}
\end{table}

Each generator produces one image per photograph. We score the outputs and source photographs separately with the same 14 detector configurations at threshold 0.5. Raw uses PNGs. Aligned keeps the original JPEGs and applies each source's quantization tables and chroma sampling to the generated image at its native dimensions. Appendix~\ref{app:t2i-details} gives generation settings and per-detector scores.

\paragraph{JPEG sensitivity.}
Mean B.Acc falls on Aligned for all nine generators, with losses in at least 12 of 14 configurations per generator (Table~\ref{tab:t2i-summary}). Individual scores can rise: PROBE on MiniMax-H3 improves from 88.40\% to 89.00\%. Mean synthetic recall falls from 67.06\% to 51.84\% for Sunburst and from 69.24\% to 53.19\% for \mbox{Nano-Banana-3}. Across the seven systems in the second study, it falls from 68.69\% to 45.23\%. Mean real recall stays at 86.96\% and 87.23\% in the two studies, respectively.

\paragraph{Can reconstruction stand in for generation?}
For five families in the second study, we compare T2I outputs and VAE reconstructions using the same 1,000 photographs and the same real-image decisions. On Aligned, mean B.Acc is 65.25\% for T2I and 58.82\% for reconstruction, a gap of 6.43~pp (paired 95\% CI $[5.99,6.88]$). The gap reaches 11.66~pp for SD3.5 but is only $-0.07$~pp for MiniMax (95\% CI $[-0.74,0.58]$; Table~\ref{tab:t2i-vae-extended}). The gap does not isolate denoising: T2I can change layout and resolution, and we cannot verify which VAE MiniMax-H3 uses.

\section{Limitations}
A Flickr upload after the cutoff does not rule out earlier publication or exposure during pretraining. We have not independently authenticated the uploads, so some apparent false positives could reflect label errors. The six Flickr cohorts differ in photographer mix, camera equipment, file availability, and compression history. The Eval subset also differs from the earlier cohorts in resolution mix. The false-positive comparison covers one detector. It cannot establish that newer photographs are harder for all detectors, and photographs alone cannot measure synthetic recall.

Matching the final JPEG settings does not equalize compression histories. Quantization may weaken a shortcut, obscure reconstruction artifacts, or do both. Our results measure sensitivity to the tested pipelines. The text-to-image results concern photo-derived prompts, not unrestricted prompting. Appendix~\ref{app:examples} illustrates how generation can change scene layout.

\section{Conclusion}
A benchmark can be new even when its photographs are not. At the same resolution mix, DDA flags 34 of 1,000 photographs from 2018 and 65 of 1,000 from 2025. Rates also vary within 2026: 5.4\% in the mixed-resolution sample and 7.4\% in the Eval subset. FutureBench makes upload dates explicit and varies encoding on the same image pairs. On both reconstructions and text-to-image outputs, JPEG alignment lowers mean synthetic recall while mean real recall barely changes. On FutureBench-Eval, alignment lowers mean balanced accuracy for all 14 configurations but brings their ranking closer to the ranking across eight historical benchmarks (Spearman $\rho=0.749$ vs.\ $0.204$). Reporting both recalls alongside upload dates and encoding settings separates false alarms from missed synthetic images.

\section*{Impact Statement}
Mistakenly labeling a photograph as synthetic can harm its creator. A detector score alone cannot establish that a photograph is synthetic, since changing the encoding can change the score. Users should seek independent evidence and report false-positive and false-negative rates under the intended encoding conditions. Our real class consists of Flickr uploads that we have not independently authenticated. We retain photographer attribution and license information so that users can respect the terms of reuse.

\section*{AI Disclosure Statement}
We used GPT models and Claude to help write and debug experimental code, analyze results, prepare figures and tables, and edit the manuscript. We used Codex to condense the text-to-image section and summarize the detector results. Claude also reviewed the full manuscript for clarity and consistency. We checked the reported Flickr false-positive rates against archived DDA aggregates, not individual predictions. We used VAEs to reconstruct photographs (Section~\ref{sec:design}). For the closed-source study (Appendix~\ref{sec:t2i-closed}), Codex produced and reviewed a description of each source photograph. GPT-Image-2.6 Sunburst and Nano-Banana-3 used these descriptions and size information without the source images. For the second study (Appendix~\ref{sec:t2i-open}), Qwen3.5-9B supplied descriptions to the six local models and the MiniMax-H3 API. We take full responsibility for the content of this paper.

\bibliographystyle{icml2027}
\bibliography{references}

@inproceedings{radford2021clip,
  author       = {Radford, Alec and Kim, Jong Wook and Hallacy, Chris and Ramesh, Aditya and Goh, Gabriel and Agarwal, Sandhini and Sastry, Girish and Askell, Amanda and Mishkin, Pamela and Clark, Jack and Krueger, Gretchen and Sutskever, Ilya},
  title        = {Learning Transferable Visual Models From Natural Language Supervision},
  booktitle    = {Proceedings of the 38th International Conference on Machine Learning},
  pages        = {8748--8763},
  publisher    = {PMLR},
  year         = {2021}
}

@article{tschannen2025siglip2,
  author       = {Tschannen, Michael and Gritsenko, Alexey and Wang, Xiao and Naeem, Muhammad Ferjad and Alabdulmohsin, Ibrahim and Parthasarathy, Nikhil and Evans, Talfan and Beyer, Lucas and Xia, Ye and Mustafa, Basil and others},
  title        = {{SigLIP} 2: Multilingual vision-language encoders with improved semantic understanding, localization, and dense features},
  journal      = {arXiv preprint arXiv:2502.14786},
  year         = {2025}
}

@inproceedings{bolya2025perception,
  author       = {Bolya, Daniel and Huang, Po-Yao and Sun, Peize and Cho, Jang Hyun and Madotto, Andrea and Wei, Chen and Ma, Tengyu and Zhi, Jiale and Rajasegaran, Jathushan and Bangalath, Hanoona and Wang, Junke and Monteiro, Marco and Xu, Hu and Dong, Shiyu and Ravi, Nikhila and Li, Shang-Wen and Doll{\'a}r, Piotr and Feichtenhofer, Christoph},
  title        = {{Perception Encoder}: The best visual embeddings are not at the output of the network},
  booktitle    = {Advances in Neural Information Processing Systems},
  pages        = {60884--60937},
  year         = {2025}
}

@misc{simeoni2025dinov3,
  title         = {{DINOv3}},
  author        = {Oriane Sim{\'e}oni and Huy V. Vo and Maximilian Seitzer and Federico Baldassarre and Maxime Oquab and Cijo Jose and Vasil Khalidov and Marc Szafraniec and Seungeun Yi and Micha{\"e}l Ramamonjisoa and Francisco Massa and Daniel Haziza and Luca Wehrstedt and Jianyuan Wang and Timoth{\'e}e Darcet and Th{\'e}o Moutakanni and Leonel Sentana and Claire Roberts and Andrea Vedaldi and Jamie Tolan and John Brandt and Camille Couprie and Julien Mairal and Herv{\'e} J{\'e}gou and Patrick Labatut and Piotr Bojanowski},
  year          = {2025},
  eprint        = {2508.10104},
  archivePrefix = {arXiv},
  primaryClass  = {cs.CV},
  howpublished  = {arXiv:2508.10104},
  url           = {https://arxiv.org/abs/2508.10104}
}

@inproceedings{chuang2025metaclip2,
  author       = {Chuang, Yung-Sung and Li, Yang and Wang, Dong and Yeh, Ching-Feng and Lyu, Kehan and Raghavendra, Ramya and Glass, Jim and Huang, Lifei and Weston, Jason and Zettlemoyer, Luke and Chen, Xinlei and Liu, Zhuang and Xie, Saining and Yih, Scott and Li, Shang-Wen and Xu, Hu},
  title        = {Meta {CLIP} 2: A Worldwide Scaling Recipe},
  booktitle    = {Advances in Neural Information Processing Systems},
  pages        = {48009--48036},
  year         = {2025}
}

@inproceedings{zhang2026moevie,
  author       = {Zhang, Bonan and Dong, Shiyu and Hung Tran, Quan and Gschwind, Katharina and Yang, Shuqi and Chen, Sijia and Ahmadyan, Adel and Moon, Seungwhan and Zhang, Lu and Kirmani, Ahmed and others},
  title        = {{MoE-ViE}: Mixture of experts vision encoder for efficient image and video understanding},
  booktitle    = {European Conference on Computer Vision},
  pages        = {297--316},
  organization = {Springer},
  year         = {2026}
}

@inproceedings{yan2025sanity,
  author       = {Yan, Shilin and Li, Ouxiang and Cai, Jiayin and Hao, Yanbin and Jiang, Xiaolong and Hu, Yao and Xie, Weidi},
  title        = {A Sanity Check for {AI}-generated Image Detection},
  booktitle    = {International Conference on Learning Representations},
  pages        = {70702--70720},
  year         = {2025}
}

@inproceedings{chen2025dda,
  author       = {Chen, Ruoxin and Xi, Junwei and Yan, Zhiyuan and Zhang, Ke-Yue and Wu, Shuang and Xie, Jingyi and Chen, Xu and Xu, Lei and Guan, Isabel and Yao, Taiping and Ding, Shouhong},
  title        = {Dual Data Alignment Makes {AI}-Generated Image Detector Easier Generalizable},
  booktitle    = {Advances in Neural Information Processing Systems},
  pages        = {106475--106500},
  year         = {2025}
}

@inproceedings{guillaro2025biasfree,
  author       = {Guillaro, Fabrizio and Zingarini, Giada and Usman, Ben and Sud, Avneesh and Cozzolino, Davide and Verdoliva, Luisa},
  title        = {A Bias-Free Training Paradigm for More General {AI}-generated Image Detection},
  booktitle    = {Proceedings of the IEEE/CVF Conference on Computer Vision and Pattern Recognition (CVPR)},
  pages        = {18685--18694},
  year         = {2025}
}

@inproceedings{qin2025gapl,
  author       = {Qin, Ziheng and Ji, Yuheng and Tao, Renshuai and Tian, Yuxuan and Liu, Yuyang and Wang, Yipu and Zheng, Xiaolong},
  title        = {Scaling Up {AI}-Generated Image Detection with Generator-Aware Prototypes},
  booktitle    = {Proceedings of the IEEE/CVF Conference on Computer Vision and Pattern Recognition (CVPR)},
  pages        = {43008--43017},
  year         = {2026}
}

@inproceedings{zhou2026forensicconcept,
  author       = {Zhou, Menyanshu and Zhou, Ziyin and Sun, Ke and Luo, Yunpeng and Ji, Jiayi and Sun, Xiaoshuai and Ji, Rongrong},
  title        = {{F}orensic{C}oncept: Transferable Forensic Concepts for {AIGI} Detection},
  booktitle    = {Proceedings of the 43rd International Conference on Machine Learning},
  pages        = {166559--166582},
  publisher    = {PMLR},
  year         = {2026}
}

@inproceedings{zhu2023genimage,
  author       = {Zhu, Mingjian and Chen, Hanting and Yan, Qiangyu and Huang, Xudong and Lin, Guanyu and Li, Wei and Tu, Zhijun and Hu, Hailin and Hu, Jie and Wang, Yunhe},
  title        = {{GenImage}: A Million-Scale Benchmark for Detecting {AI}-Generated Image},
  booktitle    = {Advances in Neural Information Processing Systems},
  pages        = {77771--77782},
  year         = {2023}
}

@inproceedings{wang2020cnngenerated,
  author       = {Wang, Sheng-Yu and Wang, Oliver and Zhang, Richard and Owens, Andrew and Efros, Alexei A.},
  title        = {{CNN}-Generated Images Are Surprisingly Easy to Spot\ldots{} for Now},
  booktitle    = {IEEE/CVF Conference on Computer Vision and Pattern Recognition (CVPR)},
  year         = {2020}
}

@inproceedings{li2025rrdataset,
  author       = {Li, Chunxiao and Wang, Xiaoxiao and Li, Meiling and Miao, Boming and Sun, Peng and Zhang, Yunjian and Ji, Xiangyang and Zhu, Yao},
  title        = {Bridging the Gap Between Ideal and Real-World Evaluation: Benchmarking {AI}-Generated Image Detection in Challenging Scenarios},
  booktitle    = {2025 IEEE/CVF International Conference on Computer Vision (ICCV)},
  pages        = {20379--20389},
  year         = {2025}
}

@inproceedings{li2025aigibench,
  author       = {Li, Ziqiang and Yan, Jiazhen and He, Ziwen and Zeng, Kai and Jiang, Weiwei and Xiong, Lizhi and Fu, Zhangjie},
  title        = {Is Artificial Intelligence Generated Image Detection a Solved Problem?},
  booktitle    = {Advances in Neural Information Processing Systems},
  year         = {2025}
}

@article{zhong2023patchcraft,
  author       = {Zhong, Nan and Xu, Yiran and Li, Sheng and Qian, Zhenxing and Zhang, Xinpeng},
  title        = {{PatchCraft}: Exploring texture patch for efficient {AI}-generated image detection},
  journal      = {arXiv preprint arXiv:2311.12397},
  year         = {2023}
}

@inproceedings{zhou2025aigiholmes,
  author       = {Zhou, Ziyin and Luo, Yunpeng and Wu, Yuanchen and Sun, Ke and Ji, Jiayi and Yan, Ke and Ding, Shouhong and Sun, Xiaoshuai and Wu, Yunsheng and Ji, Rongrong},
  title        = {{AIGI-Holmes}: Towards Explainable and Generalizable {AI}-Generated Image Detection via Multimodal Large Language Models},
  booktitle    = {Proceedings of the IEEE/CVF International Conference on Computer Vision (ICCV)},
  pages        = {18746--18758},
  year         = {2025}
}

@inproceedings{ye2025loki,
  author       = {Ye, Junyan and Zhou, Baichuan and Huang, Zilong and Zhang, Junan and Bai, Tianyi and Kang, Hengrui and He, Jun and Lin, Honglin and Wang, Zihao and Wu, Tong and Wu, Zhizheng and Chen, Yiping and Lin, Dahua and He, Conghui and Li, Weijia},
  title        = {{LOKI}: A Comprehensive Synthetic Data Detection Benchmark using Large Multimodal Models},
  booktitle    = {International Conference on Learning Representations},
  pages        = {70440--70522},
  year         = {2025}
}

@article{tan2025c2p,
  author       = {Tan, Chuangchuang and Tao, Renshuai and Liu, Huan and Gu, Guanghua and Wu, Baoyuan and Zhao, Yao and Wei, Yunchao},
  title        = {{C2P-CLIP}: Injecting Category Common Prompt in {CLIP} to Enhance Generalization in Deepfake Detection},
  journal      = {Proceedings of the AAAI Conference on Artificial Intelligence},
  volume       = {39},
  number       = {7},
  pages        = {7184--7192},
  year         = {2025}
}

@inproceedings{kim2026dear,
  author       = {Kim, Dahye and Choi, Jaehyun and Seong, Hyun Seok and Kim, Seongho and Lee, Donghun and Yi, Sungwon and Choi, Jang-Ho},
  title        = {Dissect and Prune: Enhancing Robustness in {AI}-Generated Image Detection},
  booktitle    = {Proceedings of the 43rd International Conference on Machine Learning},
  pages        = {57385--57410},
  publisher    = {PMLR},
  year         = {2026}
}

@inproceedings{cao2026detectors,
  author       = {Cao, Zijie and Tu, Weijie and Xiao, Yao and Deng, Weijian and Chen, Weiyan and Lin, Liang and Wei, Pengxu},
  title        = {Where Detectors Fail: Probing Generative Space for Generalizable {AI}-Generated Image Detection},
  booktitle    = {Proceedings of the 43rd International Conference on Machine Learning},
  pages        = {11477--11495},
  publisher    = {PMLR},
  year         = {2026}
}

@inproceedings{rombach2022high,
  author       = {Rombach, Robin and Blattmann, Andreas and Lorenz, Dominik and Esser, Patrick and Ommer, Bj{\"o}rn},
  title        = {High-Resolution Image Synthesis With Latent Diffusion Models},
  booktitle    = {Proceedings of the IEEE/CVF Conference on Computer Vision and Pattern Recognition (CVPR)},
  pages        = {10684--10695},
  year         = {2022}
}

@inproceedings{lin2014coco,
  author       = {Lin, Tsung-Yi and Maire, Michael and Belongie, Serge and Hays, James and Perona, Pietro and Ramanan, Deva and Doll{\'a}r, Piotr and Zitnick, C. Lawrence},
  title        = {Microsoft {COCO}: Common Objects in Context},
  booktitle    = {Computer Vision -- ECCV 2014},
  pages        = {740--755},
  publisher    = {Springer},
  year         = {2014}
}

@inproceedings{rajan2025aligned,
  author       = {Sundara Rajan, Anirudh and Ojha, Utkarsh and Schloesser, Jedidiah and Lee, Yong Jae},
  title        = {Aligned Datasets Improve Detection of Latent Diffusion-Generated Images},
  booktitle    = {International Conference on Learning Representations},
  pages        = {63304--63322},
  year         = {2025}
}

@inproceedings{rajan2025staypositive,
  author       = {Sundara Rajan, Anirudh and Lee, Yong Jae},
  title        = {{Stay-Positive}: A Case for Ignoring Real Image Features in Fake Image Detection},
  booktitle    = {Proceedings of the 42nd International Conference on Machine Learning},
  pages        = {58008--58028},
  publisher    = {PMLR},
  year         = {2025}
}

@inproceedings{grommelt2025fakejpeg,
  author       = {Grommelt, Patrick and Weiss, Louis and Pfreundt, Franz-Josef and Keuper, Janis},
  title        = {Fake or {JPEG}? {R}evealing Common Biases in Generated Image Detection Datasets},
  booktitle    = {Computer Vision -- ECCV 2024 Workshops},
  pages        = {80--95},
  publisher    = {Springer},
  year         = {2025}
}

@inproceedings{keuper2026real,
  author       = {Keuper, Janis and Keuper, Margret},
  title        = {Position: We need to re-think the concept of ``real'' images},
  booktitle    = {Proceedings of the 43rd International Conference on Machine Learning},
  volume       = {306},
  pages        = {170978--170988},
  publisher    = {PMLR},
  year         = {2026}
}

@article{kirillov2026kvae,
  author       = {Kirillov, Ivan and Parkhomenko, Denis and Shutkin, Andrey and Chernyshev, Kirill and Chikovani, David and Malakhov, Kirill and Saginbaev, Azat and Ivanov, Alexander and Mikheev, Ivan and Silvestrov, Egor and others},
  title        = {{KVAE-3.0}: Extending Tokenizers Capabilities with Latent Alignment},
  journal      = {arXiv preprint arXiv:2611.36545},
  year         = {2026}
}

@article{field2007cluster,
  author       = {Field, Christopher A. and Welsh, Alan H.},
  title        = {Bootstrapping Clustered Data},
  journal      = {Journal of the Royal Statistical Society: Series B (Statistical Methodology)},
  volume       = {69},
  number       = {3},
  pages        = {369--390},
  year         = {2007}
}

@article{oquab2024dinov2,
  author       = {Oquab, Maxime and Darcet, Timoth{\'e}e and Moutakanni, Th{\'e}o and Vo, Huy and Szafraniec, Marc and Khalidov, Vasil and Fernandez, Pierre and Haziza, Daniel and Massa, Francisco and El-Nouby, Alaaeldin and Assran, Mahmoud and Ballas, Nicolas and Galuba, Wojciech and Howes, Russell and Huang, Po-Yao and Li, Shang-Wen and Misra, Ishan and Rabbat, Michael and Sharma, Vasu and Synnaeve, Gabriel and Xu, Hu and J{\'e}gou, Herv{\'e} and Mairal, Julien and Labatut, Patrick and Joulin, Armand and Bojanowski, Piotr},
  title        = {{DINOv2}: Learning Robust Visual Features without Supervision},
  journal      = {Transactions on Machine Learning Research},
  year         = {2024}
}

@inproceedings{darcet2024registers,
  author       = {Darcet, Timoth{\'e}e and Oquab, Maxime and Mairal, Julien and Bojanowski, Piotr},
  title        = {Vision Transformers Need Registers},
  booktitle    = {International Conference on Learning Representations},
  pages        = {2632--2652},
  year         = {2024}
}

@inproceedings{corvi2023detection,
  author       = {Corvi, Riccardo and Cozzolino, Davide and Zingarini, Giada and Poggi, Giovanni and Nagano, Koki and Verdoliva, Luisa},
  title        = {On the detection of synthetic images generated by diffusion models},
  booktitle    = {ICASSP 2023 -- 2023 IEEE International Conference on Acoustics, Speech and Signal Processing (ICASSP)},
  pages        = {1--5},
  organization = {IEEE},
  year         = {2023}
}

@inproceedings{he2016resnet,
  author       = {He, Kaiming and Zhang, Xiangyu and Ren, Shaoqing and Sun, Jian},
  title        = {Deep residual learning for image recognition},
  booktitle    = {Proceedings of the IEEE Conference on Computer Vision and Pattern Recognition},
  pages        = {770--778},
  year         = {2016}
}

@inproceedings{liu2024fatformer,
  author       = {Liu, Huan and Tan, Zichang and Tan, Chuangchuang and Wei, Yunchao and Wang, Jingdong and Zhao, Yao},
  title        = {Forgery-aware Adaptive Transformer for Generalizable Synthetic Image Detection},
  booktitle    = {Proceedings of the IEEE/CVF Conference on Computer Vision and Pattern Recognition},
  pages        = {10770--10780},
  year         = {2024}
}

@inproceedings{chen2024drct,
  author       = {Chen, Baoying and Zeng, Jishen and Yang, Jianquan and Yang, Rui},
  title        = {{DRCT}: Diffusion Reconstruction Contrastive Training towards Universal Detection of Diffusion Generated Images},
  booktitle    = {Proceedings of the 41st International Conference on Machine Learning},
  pages        = {7621--7639},
  publisher    = {PMLR},
  year         = {2024}
}

@article{guo2026spherical,
  author       = {Guo, Kun and Wang, Haoyue and Li, Sheng and Zhang, Xinpeng and Qian, Zhenxing},
  title        = {Spherical Multi-Prototype Learning for Generalizable {AI}-Generated Image Detection},
  journal      = {arXiv preprint arXiv:2611.37378},
  year         = {2026}
}

@article{ranzinger2026cradiov4,
  title={{C-RADIOv4} (Tech Report)},
  author={Ranzinger, Mike and Heinrich, Greg and McCarthy, Collin and Kautz, Jan and Tao, Andrew and Catanzaro, Bryan and Molchanov, Pavlo},
  journal={arXiv preprint arXiv:2601.17237},
  year={2026}
}

@inproceedings{cao2026tipsv2,
  title={{TIPSv2}: Advancing Vision-Language Pretraining with Enhanced Patch-Text Alignment},
  author={Cao, Bingyi and Chen, Koert and Maninis, Kevis-Kokitsi and Chen, Kaifeng and Karpur, Arjun and Xia, Ye and Dua, Sahil and Dabral, Tanmaya and Han, Guangxing and Han, Bohyung and Ainslie, Joshua and Bewley, Alex and Jacob, Mithun and Wagner, Ren{\'e} and Ramos, Washington and Choromanski, Krzysztof and Seyedhosseini, Mojtaba and Zhou, Howard and Araujo, Andre},
  booktitle={Proceedings of the IEEE/CVF Conference on Computer Vision and Pattern Recognition},
  pages={29325--29335},
  year={2026}
}

@article{fu2026lingbotvision,
  title={Vision Pretraining for Dense Spatial Perception},
  author={Fu, Zelin and Tan, Bin and Sun, Changjiang and Liu, Shaohui and Zheng, Kecheng and Xu, Yinghao and Zhu, Xing and Shen, Yujun and Xue, Nan},
  journal={arXiv preprint arXiv:2607.05247},
  year={2026}
}

@misc{blackforestlabs2024flux1,
  author       = {{Black Forest Labs}},
  title        = {{FLUX.1} [dev]},
  howpublished = {Model card},
  year         = {2024},
  url          = {https://huggingface.co/black-forest-labs/FLUX.1-dev}
}

@misc{blackforestlabs2025flux2,
  author       = {{Black Forest Labs}},
  title        = {{FLUX.2} [dev]},
  howpublished = {Model card},
  year         = {2025},
  url          = {https://huggingface.co/black-forest-labs/FLUX.2-dev/tree/e8af80c9dd820ab07ee4171d024f03e5c4b3024b}
}

@misc{minimax2026h3image,
  author       = {{MiniMax}},
  title        = {{MiniMax-H3-Image}},
  howpublished = {Model card},
  year         = {2026},
  url          = {https://huggingface.co/MiniMaxAI/MiniMax-H3-Image}
}

@misc{qwen2026image21,
  author       = {{Qwen Team}},
  title        = {{Qwen-Image-2.1}},
  howpublished = {Model card},
  year         = {2026},
  url          = {https://huggingface.co/Qwen/Qwen-Image-2.1/tree/d26bb61231c349cf6b7896fa83353113880e1ba3}
}

@misc{stability2024sd35large,
  author       = {{Stability AI}},
  title        = {{Stable Diffusion 3.5 Large}},
  howpublished = {Model card},
  year         = {2024},
  url          = {https://huggingface.co/stabilityai/stable-diffusion-3.5-large/tree/ceddf0a7fdf2064ea28e2213e3b84e4afa170a0f}
}

@inproceedings{pellegrini2025aigenbench,
  author       = {Pellegrini, Lorenzo and Cozzolino, Davide and Pandolfini, Serafino and Maltoni, Davide and Ferrara, Matteo and Verdoliva, Luisa and Prati, Marco and Ramilli, Marco},
  title        = {{AI-GenBench}: A New Ongoing Benchmark for {AI}-Generated Image Detection},
  booktitle    = {International Joint Conference on Neural Networks (IJCNN)},
  pages        = {1--9},
  publisher    = {IEEE},
  doi          = {10.1109/IJCNN64981.2025.11228377},
  year         = {2025}
}

@article{vonstryk2026laionmobile,
  author       = {von Stryk, Achim and Keuper, Janis},
  title        = {{LAION-Mobile}: Evaluating Deepfake Detectors On One Million Smartphone Photos},
  journal      = {arXiv preprint arXiv:2609.11134},
  year         = {2026}
}

@inproceedings{chrysidis2026syntheticshift,
  author       = {Chrysidis, Zacharias and Papadopoulos, Stefanos-Iordanis and Papadopoulos, Symeon},
  title        = {The Synthetic Media Shift: Tracking the Rise, Virality, and Detectability of {AI}-Generated Multimodal Misinformation},
  booktitle    = {Proceedings of the IEEE/CVF Conference on Computer Vision and Pattern Recognition Workshops},
  pages        = {8626--8635},
  year         = {2026}
}

\appendix
\onecolumn
\raggedbottom
\clubpenalty=10000
\widowpenalty=10000
\newenvironment{appendixdisplay}[1]{%
  \par%
  \noindent\begin{minipage}{\linewidth}%
  \captionsetup{type=#1}\centering
}{%
  \end{minipage}\par%
}

\section{Reconstructing the benchmark}\label{app:repro}

\begin{appendixdisplay}{table}
\caption{Detector-native Eval input and scoring policies for the main configurations, ordered by conference date. Each configuration uses the same policy in both views. Scores are oriented toward the synthetic class.}
\label{tab:preprocess}
\setlength{\tabcolsep}{2pt}
\renewcommand{\arraystretch}{0.88}
\begin{tabular*}{\textwidth}{@{\extracolsep{\fill}}lp{.60\textwidth}@{}}
\toprule
Method & Eval input and scoring policy \\
\midrule
FatFormer~\citep{liu2024fatformer} & Pillow RGB; resize to 256 px square, then center crop to 224 px; ImageNet normalization and synthetic-class softmax. \\
DRCT~\citep{chen2024drct} & OpenCV RGB decoding; zero-pad small inputs and center crop to 224 px; ImageNet normalization and synthetic-class softmax. \\
C2P-CLIP~\citep{tan2025c2p} & Repeat-tile small inputs if needed, take a 224 px center crop, apply CLIP normalization, then sigmoid. \\
AIDE~\citep{yan2025sanity} & DCT-ranked high-/low-frequency patches and whole image resized to 256 px; synthetic-class softmax. \\
AlignedForensics~\citep{rajan2025aligned} & Full-frame RGB as stored; ImageNet normalization; no resize, crop, or EXIF transpose; sigmoid fake score at 0.5. \\
B-Free~\citep{guillaro2025biasfree} & Five token-aligned views with released DINOv2-reg4 weights; mean logit followed by sigmoid. \\
Corvi+~\citep{rajan2025staypositive} & Full-frame RGB as stored; ImageNet normalization; no resize, crop, or EXIF transpose; sigmoid fake score at 0.5. \\
Rajan+~\citep{rajan2025staypositive} & Full-frame RGB as stored; ImageNet normalization; no resize, crop, or EXIF transpose; sigmoid fake score at 0.5. \\
DDA~\citep{chen2025dda} & 336 px center crop without resize; CLIP normalization and sigmoid. \\
GAPL~\citep{qin2025gapl} & Native-resolution 224 px center crop; ImageNet normalization. \\
DEAR-c~\citep{kim2026dear} & Full frame as stored without resize or crop; ImageNet normalization and sigmoid. \\
DEAR-r~\citep{kim2026dear} & Full frame as stored without resize or crop; ImageNet normalization and sigmoid. \\
ForensicConcept~\citep{zhou2026forensicconcept} & Native 224 px center crop without resize; sigmoid of the concept logit. \\
PROBE~\citep{cao2026detectors} & Non-overlapping native 336 px patches with repeat padding; sigmoid of mean patch logit. \\
\bottomrule
\end{tabular*}
\end{appendixdisplay}

\paragraph{Data and code availability.}
The \href{https://github.com/graydove/FutureBench}{FutureBench repository} provides image manifests, evaluation protocols, and verification scripts. The repository does not host the images. The \href{https://github.com/graydove/FutureBench/tree/a64a34bb4ad8e87653f454078050401ce385c2c9/paper/v6.3.3}{frozen results snapshot} supports recomputing the main accuracy and ranking comparisons without downloading images or running detectors. It does not contain individual predictions for the historical Flickr cohorts.

\paragraph{Splits and licensing.}
Val and Eval each contain 5,000 Flickr photos, from 519 and 510 photographers, respectively. No Flickr photo ID or photographer ID appears in both manifests. The manifests carry each photo's original attribution and its CC~BY~4.0 license; attribution is retained and the images are not relicensed.

\paragraph{Frozen visual features.}
Table~\ref{tab:val} identifies all 11 encoders. For each 1-NN draw we use the same reference pairs across encoders and query cohorts. Draws may overlap. The reference bank contains JPEG photographs and PNG reconstructions; the matched PNG recipe applies to the query cohorts only. We bootstrap COCO source IDs or Flickr photographers 5,000 times, retaining each pair and all fixed settings together. These intervals reflect query sampling, not uncertainty over prompts or pretraining data. The prompt pair \emph{a real photograph} versus \emph{an AI-generated photograph} reproduces the earlier two-class results to within 0.20~pp on both validation sets for all six text-capable models. Table~\ref{tab:val} reports the 20-pair means. Additional checkpoints: \href{https://huggingface.co/nvidia/C-RADIOv4-H}{C-RADIOv4-H}, \href{https://huggingface.co/google/tipsv2-g14}{TIPSv2-G/14}, and \href{https://huggingface.co/robbyant/lingbot-vision-vit-giant}{Lingbot-Vision-Giant}.

\paragraph{Supplementary Val comparison.}
Results for ForensicConcept (CLIP) \citep{zhou2026forensicconcept} are reported only in the appendix. On COCO Val and FutureBench-Val, respectively, its B.Acc is 74.06\% and 63.69\% ($-10.37$~pp), real recall is 97.78\% and 75.78\%, and synthetic recall is 50.34\% and 51.60\%.

\paragraph{Synthetic counterparts.}
For SD~v1.4, we pad to multiples of eight by replicating edge pixels, encode in FP16, decode the posterior mode in FP16, crop to native size, and save as PNG. For Aligned Eval, we match each reconstruction to its source JPEG profile (Section~\ref{sec:formats}). We observe 37 distinct profiles, including one grayscale profile. All 5,000 photographs decode to identical RGB pixels across views after display orientation is applied; 4,998 match without it. Detectors that ignore orientation can therefore receive different real inputs for two photographs.

\paragraph{Model and tool sources.} We link each short name to the checkpoint or tool used in the benchmark.
\begin{list}{$\bullet$}{\setlength{\topsep}{0pt}\setlength{\partopsep}{0pt}\setlength{\parsep}{0pt}\setlength{\itemsep}{1pt}\setlength{\leftmargin}{1.4em}}
\item \textbf{Cutoff reference:} MoEViE-H14-448 commit (\href{https://huggingface.co/facebook/MoEViE-H14-448/commit/9c5a613df3855620dd3ac9c1eeef3de65962d90a}{\scriptsize\texttt{facebook/MoEViE-H14-448@9c5a613}}).
\item \textbf{Val/control VAE:} Stable Diffusion v1.4 (\href{https://huggingface.co/CompVis/stable-diffusion-v1-4}{\scriptsize\texttt{CompVis/stable-diffusion-v1-4}}).
\item \textbf{Eval VAEs:}\\
  \begin{minipage}[t]{0.44\linewidth}\raggedright
  \begin{list}{--}{\setlength{\topsep}{0pt}\setlength{\partopsep}{0pt}\setlength{\parsep}{0pt}\setlength{\itemsep}{0.5pt}\setlength{\leftmargin}{1.1em}}
  \item MiniMax~\citep{minimax2026h3image}: \href{https://huggingface.co/MiniMaxAI/MiniMax-H3-Image}{\scriptsize\texttt{MiniMaxAI/MiniMax-H3-Image}}
  \item Qwen2.1~\citep{qwen2026image21}: \href{https://huggingface.co/Qwen/Qwen-Image-2.1}{\scriptsize\texttt{Qwen/Qwen-Image-2.1}}
  \item KVAE: KVAE-2D-3.0~\citep{kirillov2026kvae}
  \end{list}
  \end{minipage}\hfill
  \begin{minipage}[t]{0.53\linewidth}\raggedright
  \begin{list}{--}{\setlength{\topsep}{0pt}\setlength{\partopsep}{0pt}\setlength{\parsep}{0pt}\setlength{\itemsep}{0.5pt}\setlength{\leftmargin}{1.1em}}
  \item FLUX.1~\citep{blackforestlabs2024flux1}: \href{https://huggingface.co/black-forest-labs/FLUX.1-dev}{\scriptsize\texttt{black-forest-labs/FLUX.1-dev}}
  \item FLUX.2~\citep{blackforestlabs2025flux2}: \href{https://huggingface.co/black-forest-labs/FLUX.2-dev}{\scriptsize\texttt{black-forest-labs/FLUX.2-dev}}
  \item SD3.5~\citep{stability2024sd35large}: \href{https://huggingface.co/stabilityai/stable-diffusion-3.5-large}{\scriptsize\texttt{stabilityai/stable-diffusion-3.5-large}}
  \end{list}
  \end{minipage}
\item \textbf{Collection and encoding:} \href{https://www.flickr.com/services/api/flickr.photos.search.html}{Flickr API} ({\scriptsize\texttt{flickr.photos.search}}); \href{https://ijg.org/files/jpegsrc.v9f.tar.gz}{IJG libjpeg~9f} ({\scriptsize\texttt{jpegsrc.v9f.tar.gz}}).
\end{list}

\paragraph{Auditing released numbers.}
The fixed-threshold audit covers 180 cells (15 configurations, two views, six VAEs), including the supplementary ForensicConcept (CLIP) variant. Each cell contains 5,000 photographs and 5,000 reconstructions. Within a configuration and view, real counts must agree across VAEs. Confusion counts suffice to recompute B.Acc; AUROC requires individual scores. Table~\ref{tab:preprocess} gives the input policies. B-Free uses DINOv2~\citep{oquab2024dinov2} with four register tokens~\citep{darcet2024registers}.

\section{Additional Eval results: AlignedForensics and Stay-Positive}\label{app:alignedforensics}

\begin{appendixdisplay}{table}
\caption{Fixed-threshold Eval results for three additional checkpoints, in percent. Rows follow publication order within each view. Each VAE column reports B.Acc against the same real pool, with 5,000 photographs and 5,000 reconstructions per comparison. Mean B.Acc, mean AUROC, and mean synthetic recall are macro averages over the six VAEs. Real recall is measured once per checkpoint and view. VAE abbreviations follow Table~\ref{tab:eval-raw}.}
\label{tab:alignedforensics}
\small
\setlength{\tabcolsep}{1.85pt}
\begin{tabular*}{\textwidth}{@{\extracolsep{\fill}}lcccccccccc@{}}
\toprule
 & \multicolumn{6}{c}{\textbf{B.Acc by VAE}} & \multicolumn{4}{c}{\textbf{Summary}} \\
\cmidrule(lr){2-7}\cmidrule(l){8-11}
Checkpoint & FLUX.1 & FLUX.2 & KVAE & MiniMax & Qwen2.1 & SD3.5 & B.Acc & AUROC & \shortstack{Real\\recall} & \shortstack{Synthetic\\recall} \\
\midrule
\multicolumn{11}{l}{\textbf{Raw (PNG)}} \\
AlignedForensics~\citep{rajan2025aligned} & 50.62 & 50.45 & 50.64 & 52.25 & 50.87 & 66.95 & 53.63 & 63.39 & 99.86 & 7.40 \\
Corvi+~\citep{rajan2025staypositive} & 58.29 & 78.18 & 83.08 & 80.41 & 99.53 & 99.68 & 83.20 & 97.82 & 99.36 & 67.03 \\
Rajan+~\citep{rajan2025staypositive} & 50.20 & 49.96 & 50.02 & 56.29 & 52.08 & 69.64 & 54.70 & 83.46 & 99.82 & 9.58 \\
\midrule
\multicolumn{11}{l}{\textbf{Aligned (JPEG)}} \\
AlignedForensics~\citep{rajan2025aligned} & 50.09 & 50.02 & 50.00 & 50.31 & 50.54 & 60.31 & 51.88 & 71.08 & 99.86 & 3.90 \\
Corvi+~\citep{rajan2025staypositive} & 52.97 & 50.72 & 50.97 & 63.69 & 82.70 & 83.99 & 64.17 & 85.87 & 99.36 & 28.99 \\
Rajan+~\citep{rajan2025staypositive} & 50.06 & 49.97 & 49.95 & 51.35 & 51.32 & 61.47 & 52.35 & 76.70 & 99.82 & 4.89 \\
\bottomrule
\end{tabular*}
\end{appendixdisplay}

We evaluate the released AlignedForensics Ours-Sync checkpoint \citep{rajan2025aligned} and the released Stay-Positive Corvi+ and Rajan+ checkpoints \citep{rajan2025staypositive}. Corvi+ builds on the detector of \citet{corvi2023detection}; Rajan+ builds on AlignedForensics. Each checkpoint scores the same 5,000 real photographs and 30,000 reconstructions in each Eval view. All three use a ResNet-50 backbone~\citep{he2016resnet} with full-frame input and no resizing or cropping: RGB as stored, with ImageNet normalization and no EXIF transpose. We use FP32 with cuDNN TF32 enabled and no AMP. We threshold the uncalibrated sigmoid score for the synthetic class at 0.5 and compute AUROC from the corresponding logit. These checkpoints are included in the 14-configuration main-text Eval comparison and the 15-configuration supplementary recall tables. They have no Val score records in this release and therefore are not part of the separate validation-threshold analysis. Table~\ref{tab:alignedforensics} reports per-VAE and macro-average results.

\section{Replay of validation-tuned thresholds}\label{app:threshold}

\begin{appendixdisplay}{table}
\caption{Validation-tuned threshold transfer to \textbf{Raw (PNG)}. The threshold maximizes B.Acc on single-VAE PNG Val and is transferred unchanged; the displayed threshold is rounded. Rows are ordered by conference date; B.Acc is in percent. The mean covers the 10 measured configurations.}
\label{tab:threshold-raw}
\def\thresholdview{Raw Eval}

\small
\setlength{\tabcolsep}{3pt}
\begin{tabular*}{\textwidth}{@{\extracolsep{\fill}}lc cc cc@{}}
\toprule
& & \multicolumn{2}{c}{Val B.Acc} & \multicolumn{2}{c}{\textbf{\thresholdview\ B.Acc}} \\
\cmidrule(lr){3-4}\cmidrule(l){5-6}
Method & $\tau^*$ & Fixed & Tuned & Fixed & Transferred \\
\midrule
C2P-CLIP~\citep{tan2025c2p} & 0.5148 & 81.71 & 91.42 & 78.82 & 79.56 \\
AIDE~\citep{yan2025sanity} & 0.5007 & 96.90 & 96.90 & 76.62 & 76.60 \\
B-Free~\citep{guillaro2025biasfree} & 0.7580 & 96.82 & 97.79 & 58.67 & 55.06 \\
DDA~\citep{chen2025dda} & 0.8071 & 95.70 & 97.21 & 72.58 & 66.85 \\
GAPL~\citep{qin2025gapl} & 0.9542 & 89.08 & 93.36 & 73.56 & 69.16 \\
DEAR-c~\citep{kim2026dear} & 0.5959 & 98.87 & 99.67 & 86.64 & 82.40 \\
DEAR-r~\citep{kim2026dear} & 0.5178 & 99.31 & 99.42 & 65.27 & 64.49 \\
ForensicConcept (CLIP)~\citep{zhou2026forensicconcept} & 0.0504 & 63.69 & 64.05 & 53.35 & 54.36 \\
ForensicConcept~\citep{zhou2026forensicconcept} & 0.1449 & 53.65 & 58.30 & 66.54 & 60.89 \\
PROBE~\citep{cao2026detectors} & 0.8361 & 98.84 & 99.47 & 63.66 & 58.30 \\
\midrule
Mean (10) &  & 87.46 & 89.76 & 69.57 & 66.77 \\

\bottomrule
\end{tabular*}

\end{appendixdisplay}

\begin{appendixdisplay}{table}
\caption{Validation-tuned threshold transfer to \textbf{Aligned (JPEG)}. The same threshold selected on PNG Val is applied without Eval tuning. Rows are ordered by conference date; B.Acc is in percent and thresholds are rounded for display. The mean covers the 10 measured configurations.}
\label{tab:threshold-aligned}
\def\thresholdview{Aligned Eval}

\small
\setlength{\tabcolsep}{3pt}
\begin{tabular*}{\textwidth}{@{\extracolsep{\fill}}lc cc cc@{}}
\toprule
& & \multicolumn{2}{c}{Val B.Acc} & \multicolumn{2}{c}{\textbf{\thresholdview\ B.Acc}} \\
\cmidrule(lr){3-4}\cmidrule(l){5-6}
Method & $\tau^*$ & Fixed & Tuned & Fixed & Transferred \\
\midrule
C2P-CLIP~\citep{tan2025c2p} & 0.5148 & 81.71 & 91.42 & 51.24 & 50.67 \\
AIDE~\citep{yan2025sanity} & 0.5007 & 96.90 & 96.90 & 50.36 & 50.36 \\
B-Free~\citep{guillaro2025biasfree} & 0.7580 & 96.82 & 97.79 & 58.18 & 54.60 \\
DDA~\citep{chen2025dda} & 0.8071 & 95.70 & 97.21 & 63.51 & 58.79 \\
GAPL~\citep{qin2025gapl} & 0.9542 & 89.08 & 93.36 & 60.71 & 56.24 \\
DEAR-c~\citep{kim2026dear} & 0.5959 & 98.87 & 99.67 & 68.58 & 63.66 \\
DEAR-r~\citep{kim2026dear} & 0.5178 & 99.31 & 99.42 & 57.89 & 56.95 \\
ForensicConcept (CLIP)~\citep{zhou2026forensicconcept} & 0.0504 & 63.69 & 64.05 & 48.31 & 48.42 \\
ForensicConcept~\citep{zhou2026forensicconcept} & 0.1449 & 53.65 & 58.30 & 62.61 & 59.01 \\
PROBE~\citep{cao2026detectors} & 0.8361 & 98.84 & 99.47 & 62.10 & 57.23 \\
\midrule
Mean (10) &  & 87.46 & 89.76 & 58.35 & 55.59 \\

\bottomrule
\end{tabular*}

\end{appendixdisplay}

To replay a validation-tuned threshold, proceed as follows.
\begin{enumerate}
\item Collect all 10,000 Val scores for the configuration and take the distinct observed score values as candidate thresholds.
\item Predict the synthetic class if and only if the score is greater than or equal to the threshold, and compute B.Acc for each candidate.
\item Select the candidate with maximal B.Acc. Break ties by choosing the candidate closest to 0.5, then the larger one.
\item Copy the selected threshold unchanged to both Eval formats. Nothing is selected on Eval.
\end{enumerate}
Tables~\ref{tab:threshold-raw} and \ref{tab:threshold-aligned} report 10 configurations, including the supplementary CLIP variant. Reapplying the fixed threshold to their per-image scores reproduces all 120 released per-VAE confusion matrices across both Eval views.

Two caveats apply to the transfer analysis. For ForensicConcept (DINOv3), we resize images on Val but use a native crop without resizing on Eval. Its threshold therefore transfers across a change in preprocessing. PROBE's backbone weights on Val could not be verified separately from the detector.

\section{Operating points and paired uncertainty}\label{app:op}

\begin{appendixdisplay}{table}
\caption{Operating points on \textbf{Raw (PNG)}. Thresholds target 95\% real recall using only Val photographs and are not retuned on Eval. Rows follow publication order. Thresholds are rounded for display; B.Acc and class recalls are in percent.}
\label{tab:opdetail-raw}
\def\opview{Raw Eval}

\small
\setlength{\tabcolsep}{3pt}
\begin{tabular*}{\textwidth}{@{\extracolsep{\fill}}lc ccc@{}}
\toprule
& & \multicolumn{3}{c}{\textbf{\opview}} \\
\cmidrule(l){3-5}
Method & $\tau$ & B.Acc & Real recall & Synthetic recall \\
\midrule
C2P-CLIP~\citep{tan2025c2p} & 0.5188 & 72.68 & 94.98 & 50.38 \\
AIDE~\citep{yan2025sanity} & 0.3287 & 78.95 & 95.60 & 62.31 \\
B-Free~\citep{guillaro2025biasfree} & 0.5451 & 57.98 & 95.20 & 20.76 \\
DDA~\citep{chen2025dda} & 0.6699 & 69.78 & 95.46 & 44.10 \\
GAPL~\citep{qin2025gapl} & 0.9649 & 68.51 & 94.82 & 42.20 \\
DEAR-c~\citep{kim2026dear} & 0.4408 & 88.72 & 96.32 & 81.13 \\
DEAR-r~\citep{kim2026dear} & 0.4090 & 69.88 & 96.08 & 43.67 \\
ForensicConcept (CLIP)~\citep{zhou2026forensicconcept} & 0.9902 & 50.94 & 94.56 & 7.33 \\
ForensicConcept~\citep{zhou2026forensicconcept} & 0.3361 & 66.17 & 58.94 & 73.41 \\
PROBE~\citep{cao2026detectors} & 0.2574 & 67.07 & 94.92 & 39.21 \\

\bottomrule
\end{tabular*}

\end{appendixdisplay}

\begin{appendixdisplay}{table}
\caption{Operating points on \textbf{Aligned (JPEG)}. Thresholds selected for 95\% real recall on Val photographs are unchanged from Raw. Rows follow publication order. Thresholds are rounded for display; B.Acc and class recalls are in percent.}
\label{tab:opdetail-aligned}
\def\opview{Aligned Eval}

\small
\setlength{\tabcolsep}{3pt}
\begin{tabular*}{\textwidth}{@{\extracolsep{\fill}}lc ccc@{}}
\toprule
& & \multicolumn{3}{c}{\textbf{\opview}} \\
\cmidrule(l){3-5}
Method & $\tau$ & B.Acc & Real recall & Synthetic recall \\
\midrule
C2P-CLIP~\citep{tan2025c2p} & 0.5188 & 50.46 & 94.96 & 5.95 \\
AIDE~\citep{yan2025sanity} & 0.3287 & 50.51 & 95.60 & 5.42 \\
B-Free~\citep{guillaro2025biasfree} & 0.5451 & 57.50 & 95.20 & 19.80 \\
DDA~\citep{chen2025dda} & 0.6699 & 61.03 & 95.46 & 26.61 \\
GAPL~\citep{qin2025gapl} & 0.9649 & 55.87 & 94.82 & 16.92 \\
DEAR-c~\citep{kim2026dear} & 0.4408 & 72.51 & 96.32 & 48.70 \\
DEAR-r~\citep{kim2026dear} & 0.4090 & 63.69 & 96.10 & 31.29 \\
ForensicConcept (CLIP)~\citep{zhou2026forensicconcept} & 0.9902 & 49.44 & 94.56 & 4.31 \\
ForensicConcept~\citep{zhou2026forensicconcept} & 0.3361 & 62.43 & 58.94 & 65.91 \\
PROBE~\citep{cao2026detectors} & 0.2574 & 65.38 & 94.94 & 35.81 \\

\bottomrule
\end{tabular*}

\end{appendixdisplay}

\paragraph{Threshold rule.}
We first analyze B-Free, DDA, GAPL, ForensicConcept, and PROBE. The expanded analysis adds ForensicConcept (CLIP), C2P-CLIP, AIDE, DEAR-c, and DEAR-r.

We sort the scores of the 5,000 Val photographs in ascending order and set $\tau$ to the next binary64 value above the 4,750th smallest score. Since $s\ge\tau$ predicts synthetic, ties at the order statistic remain real. Real recall is at least 95\% on Val but need not transfer to Eval.

\paragraph{Uncertainty and score checks.}
In each of 20,000 replicates we draw 510 Eval photographers with replacement, retaining all their images across views and configurations. Each sampled photograph has equal weight. Intervals condition on the models, thresholds, and VAEs. We verified IDs, labels, VAE coverage, and all 180 fixed-threshold confusion matrices. For AlignedForensics, Corvi+, and Rajan+, we checked manifests and counts but not byte-for-byte image identity. Across 14 configurations the Raw advantage is 9.84~pp (95\% CI $[9.62,10.06]$).

\paragraph{Threshold transfer.}
For B-Free, DDA, GAPL, ForensicConcept, and PROBE, targeting 95\% Val real recall rather than maximizing Val B.Acc raises mean B.Acc by 3.85~pp on Raw and 3.26~pp on Aligned (95\% CI $[3.08,3.45]$ for Aligned). Relative to the default threshold of 0.5, the change on Aligned is $-0.98$~pp ($[-1.13,-0.83]$). Only PROBE improves on both views, from 63.66\% to 67.07\% on Raw and 62.10\% to 65.38\% on Aligned. ForensicConcept, whose preprocessing changes, reaches 58.94\% real recall on Aligned versus at least 94.82\% for the other four.

Across all ten configurations (Tables~\ref{tab:opdetail-raw} and~\ref{tab:opdetail-aligned}), the real-recall rule changes mean B.Acc from 69.57\% to 69.07\% on Raw and from 58.35\% to 58.88\% on Aligned. The paired threshold intervals above apply only to the original five.

\section{Checkpoint selection on a shared training trajectory}
\label{app:selection}

\paragraph{Training.}
We train a new DDA model~\citep{chen2025dda} for one epoch on 118,287 MSCOCO Train pairs, using a DINOv3 ViT-H+/16 backbone~\citep{simeoni2025dinov3} with rank-8 LoRA ($\alpha=1$), seed~3, and AdamW with initial learning rate $10^{-4}$. Each of two distributed processes samples five pairs per iteration, with six views per pair. We accumulate gradients over four iterations per optimizer update (2,957 updates). Neither validation cohort contributes gradients.

\paragraph{Selection.}
We save a candidate every 100 data-loader iterations from 100 through 11,800, excluding the final snapshot at 11,828. We score all 118 candidates on each full validation cohort with the same native $336\times336$ center crop (zero padding if needed), ImageNet normalization, FP32 inference, and threshold 0.5. For each cohort we maximize B.Acc, resolving ties in favor of the earliest iteration. Only validation scores enter this rule. A separate exploratory evaluation of iteration 2,500 on Aligned did not enter selection. The two cohorts rank the same two candidates highest but in opposite order: iteration 7,700 leads by three correct classifications on COCO Val and iteration 9,400 by 16 on FutureBench-Val, out of 10,000 images each.

\begin{appendixdisplay}{table}
\caption{B.Acc (\%) by VAE for the checkpoints selected by COCO Val (iteration 7,700) and FutureBench-Val (iteration 9,400). Both checkpoints use threshold 0.5 and the same 5,000 Eval photographs. Each view compares the same two checkpoints on the same examples.}
\label{tab:selection-vae}
\small
\setlength{\tabcolsep}{3pt}
\begin{tabular*}{\linewidth}{@{\extracolsep{\fill}}llcccccc@{}}
\toprule
View & Selected by & FLUX.1 & FLUX.2 & KVAE & MiniMax & Qwen2.1 & SD3.5 \\
\midrule
Raw & COCO Val & 69.63 & 69.18 & 78.38 & 91.69 & 74.76 & 78.21 \\
Raw & FutureBench-Val & 70.55 & 71.37 & 80.43 & 91.95 & 77.62 & 79.26 \\
Aligned & COCO Val & 64.17 & 61.02 & 67.79 & 86.50 & 67.88 & 69.52 \\
Aligned & FutureBench-Val & 64.22 & 61.67 & 68.15 & 86.54 & 68.33 & 69.96 \\
\bottomrule
\end{tabular*}
\end{appendixdisplay}

\paragraph{Transfer.}
The checkpoint selected on FutureBench-Val scores higher for all six VAEs in both views (Table~\ref{tab:selection-vae}). The gains range from 0.26 to 2.86~pp on Raw and from 0.04 to 0.65~pp on Aligned. For Qwen2.1, for example, the gain is 2.86~pp on Raw but 0.45~pp on Aligned. Mean AUROC rises from 87.58\% to 88.49\% on Raw but changes little on Aligned (81.05\% to 81.06\%).

\paragraph{Paired contrast.}
In view $j$, let $g_j$ denote the difference in B.Acc between the checkpoints selected on FutureBench-Val and COCO Val, in that order. We compute $g_{\mathrm{Raw}}-g_{\mathrm{Aligned}}$ in each of 20,000 paired bootstrap replicates. We resample the 510 photographers, retaining each photographer's images across both checkpoints, both views, and all six VAEs. We use the 2.5th and 97.5th percentiles for each gain and for this post hoc contrast. The gain is 1.56~pp on Raw (95\% CI $[1.32,1.80]$) and 0.33~pp on Aligned ($[0.11,0.55]$). The difference computed before rounding is 1.22~pp ($[1.04,1.41]$). These intervals condition on the two selected checkpoints. They do not capture uncertainty from resampling the validation sets or repeating training.

\section{Class-conditional results}\label{app:full}

\begin{appendixdisplay}{table}
\caption{Class-conditional recall on \textbf{Raw (PNG)} at threshold 0.5, in percent. Each synthetic recall uses 5,000 reconstructions from one VAE; all VAE columns share one real recall over the same 5,000 photos. Rows follow publication order. VAE names follow Table~\ref{tab:eval-raw}.}
\label{tab:recall-raw}
\small
\setlength{\tabcolsep}{2.2pt}
\begin{tabular*}{\textwidth}{@{\extracolsep{\fill}}lc cccccc cc@{}}
\toprule
& & \multicolumn{6}{c}{\textbf{Synthetic recall by VAE}}
& \multicolumn{2}{c}{\textbf{Across VAEs}} \\
\cmidrule(lr){3-8}\cmidrule(l){9-10}
Method & Real & FLUX.1 & FLUX.2 & KVAE & MiniMax & Qwen2.1 & SD3.5 & \shortstack{Mean\\synthetic} & B.Acc \\
\midrule
FatFormer~\citep{liu2024fatformer} & 91.00 & 12.14 & 14.02 & 14.10 & 17.86 & 11.86 & 11.84 & 13.64 & 52.32 \\
DRCT~\citep{chen2024drct} & 36.26 & 76.24 & 77.46 & 80.38 & 73.20 & 87.72 & 90.82 & 80.97 & 58.62 \\
C2P-CLIP~\citep{tan2025c2p} & 63.52 & 75.24 & 96.74 & 99.36 & 95.58 & 99.64 & 98.20 & 94.13 & 78.82 \\
AIDE~\citep{yan2025sanity} & 98.14 & 17.00 & 51.32 & 61.42 & 74.82 & 42.92 & 83.16 & 55.11 & 76.62 \\
AlignedForensics~\citep{rajan2025aligned} & 99.86 & 1.38 & 1.04 & 1.42 & 4.64 & 1.88 & 34.04 & 7.40 & 53.63 \\
B-Free~\citep{guillaro2025biasfree} & 94.60 & 15.20 & 13.92 & 12.70 & 44.88 & 5.28 & 44.46 & 22.74 & 58.67 \\
Corvi+~\citep{rajan2025staypositive} & 99.36 & 17.22 & 57.00 & 66.80 & 61.46 & 99.70 & 100.00 & 67.03 & 83.20 \\
Rajan+~\citep{rajan2025staypositive} & 99.82 & 0.58 & 0.10 & 0.22 & 12.76 & 4.34 & 39.46 & 9.58 & 54.70 \\
DDA~\citep{chen2025dda} & 93.32 & 37.64 & 39.46 & 55.42 & 70.84 & 45.50 & 62.14 & 51.83 & 72.58 \\
GAPL~\citep{qin2025gapl} & 81.40 & 51.32 & 58.68 & 56.28 & 84.96 & 66.16 & 76.90 & 65.72 & 73.56 \\
DEAR-c~\citep{kim2026dear} & 98.48 & 57.02 & 75.54 & 79.00 & 37.30 & 100.00 & 100.00 & 74.81 & 86.64 \\
DEAR-r~\citep{kim2026dear} & 99.20 & 8.82 & 5.94 & 7.76 & 59.70 & 23.40 & 82.40 & 31.34 & 65.27 \\
ForensicConcept (CLIP)~\citep{zhou2026forensicconcept} & 75.46 & 29.46 & 34.76 & 31.80 & 32.38 & 29.20 & 29.82 & 31.24 & 53.35 \\
ForensicConcept~\citep{zhou2026forensicconcept} & 64.08 & 60.04 & 56.68 & 72.62 & 82.22 & 73.62 & 68.86 & 69.01 & 66.54 \\
PROBE~\citep{cao2026detectors} & 97.78 & 19.82 & 11.00 & 15.06 & 78.42 & 7.92 & 45.02 & 29.54 & 63.66 \\
\midrule
Mean (15) & 86.15 & 31.94 & 39.58 & 43.62 & 55.40 & 46.61 & 64.47 & 46.94 & 66.54 \\
\bottomrule
\end{tabular*}

\end{appendixdisplay}

\begin{appendixdisplay}{table}
\caption{Class-conditional recall on \textbf{Aligned (JPEG)} at threshold 0.5, in percent. The same photo and reconstruction IDs are used as in Raw. Rows follow publication order. $\Delta$ is mean synthetic recall in Aligned minus Raw, in percentage points.}
\label{tab:recall-aligned}
\small
\setlength{\tabcolsep}{2.2pt}
\begin{tabular*}{\textwidth}{@{\extracolsep{\fill}}lc cccccc ccc@{}}
\toprule
& & \multicolumn{6}{c}{\textbf{Synthetic recall by VAE}}
& \multicolumn{3}{c}{\textbf{Across VAEs}} \\
\cmidrule(lr){3-8}\cmidrule(l){9-11}
Method & Real & FLUX.1 & FLUX.2 & KVAE & MiniMax & Qwen2.1 & SD3.5 & \shortstack{Mean\\synthetic} & B.Acc & $\Delta$ \\
\midrule
FatFormer~\citep{liu2024fatformer} & 91.00 & 7.18 & 7.22 & 7.26 & 7.64 & 6.80 & 6.42 & 7.09 & 49.04 & $-6.55$ \\
DRCT~\citep{chen2024drct} & 36.26 & 65.36 & 67.60 & 73.64 & 63.38 & 84.92 & 81.16 & 72.68 & 54.47 & $-8.29$ \\
C2P-CLIP~\citep{tan2025c2p} & 63.52 & 41.42 & 37.74 & 39.76 & 33.02 & 41.68 & 40.16 & 38.96 & 51.24 & $-55.16$ \\
AIDE~\citep{yan2025sanity} & 98.14 & 2.52 & 1.64 & 4.84 & 2.46 & 1.34 & 2.70 & 2.58 & 50.36 & $-52.52$ \\
AlignedForensics~\citep{rajan2025aligned} & 99.86 & 0.32 & 0.18 & 0.14 & 0.76 & 1.22 & 20.76 & 3.90 & 51.88 & $-3.50$ \\
B-Free~\citep{guillaro2025biasfree} & 94.60 & 12.28 & 12.44 & 11.92 & 48.28 & 10.34 & 35.28 & 21.76 & 58.18 & $-0.98$ \\
Corvi+~\citep{rajan2025staypositive} & 99.36 & 6.58 & 2.08 & 2.58 & 28.02 & 66.04 & 68.62 & 28.99 & 64.17 & $-38.04$ \\
Rajan+~\citep{rajan2025staypositive} & 99.82 & 0.30 & 0.12 & 0.08 & 2.88 & 2.82 & 23.12 & 4.89 & 52.35 & $-4.69$ \\
DDA~\citep{chen2025dda} & 93.30 & 24.82 & 22.68 & 29.96 & 54.12 & 34.06 & 36.66 & 33.72 & 63.51 & $-18.12$ \\
GAPL~\citep{qin2025gapl} & 81.40 & 33.86 & 28.96 & 36.58 & 57.10 & 42.56 & 41.04 & 40.02 & 60.71 & $-25.70$ \\
DEAR-c~\citep{kim2026dear} & 98.48 & 24.64 & 9.50 & 10.28 & 26.36 & 77.02 & 84.32 & 38.69 & 68.58 & $-36.12$ \\
DEAR-r~\citep{kim2026dear} & 99.20 & 2.64 & 1.56 & 2.12 & 35.20 & 13.36 & 44.56 & 16.57 & 57.89 & $-14.76$ \\
ForensicConcept (CLIP)~\citep{zhou2026forensicconcept} & 75.46 & 19.88 & 22.84 & 22.42 & 19.98 & 21.96 & 19.90 & 21.16 & 48.31 & $-10.07$ \\
ForensicConcept~\citep{zhou2026forensicconcept} & 64.10 & 52.72 & 49.78 & 62.90 & 73.92 & 66.28 & 61.08 & 61.11 & 62.61 & $-7.89$ \\
PROBE~\citep{cao2026detectors} & 97.80 & 14.52 & 8.42 & 11.84 & 80.70 & 10.80 & 32.08 & 26.39 & 62.10 & $-3.15$ \\
\midrule
Mean (15) & 86.15 & 20.60 & 18.18 & 21.09 & 35.59 & 32.08 & 39.86 & 27.90 & 57.03 & $-19.04$ \\
\bottomrule
\end{tabular*}
\end{appendixdisplay}

For each detector and view, all six VAEs share the same 5,000 photographs. B.Acc weights the two class recalls equally despite the 6:1 synthetic-to-real ratio. Tables~\ref{tab:recall-raw} and~\ref{tab:recall-aligned} include ForensicConcept (CLIP) in their 15-configuration means. The last column of Table~\ref{tab:recall-aligned} reports mean synthetic recall on Aligned minus Raw.

\paragraph{Supplementary Eval results for ForensicConcept (CLIP).}
At threshold 0.5, mean B.Acc is 53.35\% on Raw and 48.31\% on Aligned. Mean AUROC is 55.35\% and 47.32\%, respectively. Both metrics are averaged across the six VAEs.

\section{Historical protocols}\label{app:history}

For each locally evaluated benchmark in Table~\ref{tab:legacy}, we compute
\[
\mathrm{B.Acc}=\frac{1}{|G|}\sum_{g\in G}\frac{1}{2}
  \left(\frac{\mathrm{TN}_g}{N_{g,\mathrm{real}}}
        +\frac{\mathrm{TP}_g}{N_{g,\mathrm{fake}}}\right),
\]
where $G$ is the set of groups in the frozen test manifest. The groups are generator or manipulation families for ForenSynths, GenImage, AIGCDB, and AIGI-Holmes \citep{wang2020cnngenerated,zhu2023genimage,zhong2023patchcraft,zhou2025aigiholmes}, source subsets for AIGIBench (CommunityAI and SocialRF) \citep{li2025aigibench}, redistribution conditions for RRDataset \citep{li2025rrdataset}, and categories for LOKI \citep{ye2025loki}. We use one group for Chameleon \citep{yan2025sanity}. AIGCDB denotes AIGCDetectBenchmark; AIGI-Holmes uses Protocol~III ($P_3$). ForenSynths and GenImage use the archived QF96 inputs. No test set is used to fit a decision threshold.

\paragraph{Local results.}
We recompute historical scores for GAPL, DDA, PROBE, and both ForensicConcept variants from archived predictions. ForensicConcept (CLIP) uses codebook scoring, ImageNet normalization, and the trained LoRA weights. Its historical B.Acc is 70.77\% on AIGIBench, 67.07\% on Chameleon, 67.53\% on RRDataset, 53.02\% on ForenSynths, 75.39\% on GenImage, 83.16\% on AIGCDB, 83.57\% on AIGI-Holmes, and 75.32\% on LOKI. On Aligned Eval, CLIP scores 48.31\% and DINOv3 scores 62.61\%. Scoring and input transforms also differ, so the gap cannot be attributed to the backbone alone. We also replace published accuracy with local B.Acc on the frozen manifest for the released C2P-CLIP GenImage, AIDE SD~v1.4, and B-Free DINOv2-reg4 weights. The threshold is 0.5 (strict for C2P-CLIP; inclusive for AIDE and B-Free). We use the full test manifest for B-Free. For LOKI, we retain all group labels, classes, and repeated image references. These local evaluations do not replicate the original papers' splits. FatFormer and DRCT use the same released checkpoints and detector-native preprocessing as in FutureBench, with a fixed synthetic-score threshold of 0.5. DRCT was trained on GenImage. Its QF96 GenImage result does not measure transfer to an unseen benchmark, and we could not rule out training-image overlap.

\paragraph{Native full-frame evaluation.}
We apply the released DEAR-c and DEAR-r checkpoints to full-sized images at the same threshold of 0.5 as on FutureBench-Eval. We retain the historical manifest's groups, compute B.Acc from class counts, and neither resize images nor recalibrate scores. Chameleon scores marked as reported come from the original protocol, not our local evaluation.

\paragraph{Published protocols.}
The marked DEAR-c and DEAR-r entries average the rounded real and synthetic recalls for the original-condition Chameleon subset in \citet[Table~2]{kim2026dear}, rather than using AUROC. B-Free's reported B.Acc is from \citet[Table~7]{guillaro2025biasfree}, who use the unbiased GenImage split \citep{grommelt2025fakejpeg}, not the archived QF96 split.

For the two marked AIDE entries derived from PE-SMP~\citep{guo2026spherical}, we average CommunityAI and SocialRF for AIGIBench (Tables~1 and~9) and retain the reported generator mean for AIGI-Holmes (Tables~9 and~15). Within each group, accuracy equals B.Acc because the classes are balanced.

\clearpage
\section{Which Flickr photographs enter Figure~\ref{fig:flickr-years}?}
\label{app:flickr-cohorts}
\label{app:flickr-years}

\paragraph{Sources and eligibility.}
Figure~\ref{fig:flickr-years} covers 5,000 historical Flickr uploads (circles) and 1,000 Eval photographs from 315 accounts (diamond; 2,048-pixel long edge). For 2018, 2020, 2022 and 2024, we queried \texttt{flickr.photos.search} by upload day without a license filter. For 2025 we used a CC~BY~4.0 archive. The separate mixed-resolution 2026 sample is not plotted.

For each historical year, we required an upload from August~20 through December~31 (UTC), an uploader ID, a readable JPEG with a short edge of at least 336 pixels, and a long edge of exactly 1,024 or 2,048 pixels. Both the Flickr capture date and EXIF \texttt{DateTimeOriginal} had to match the upload \emph{year}, not necessarily the upload day. The four year-specific crawls required EXIF make, model, original date, exposure time, aperture, ISO and focal length and stored at most 120 files per account per year. The dimensions below describe the stored Flickr files, not the camera sensor or the detector crop.

\paragraph{How we chose individual photographs.}
We set the years, resolution quotas and account cap by design. Within those constraints we did not handpick scenes or select photographs by camera model, DDA score or prediction. In each year and long-edge group, we ranked Flickr photo IDs by increasing SHA-256 digest of the string \texttt{632:year:photoID}, using decimal values for the year and ID. For 2018 and 2020 we collected additional 2,048-pixel files until each year could supply a pool of 1,000 under the 12-photo account cap. These additional downloads account for 717 and 758 of the final 800 higher-resolution files, respectively.

We froze the first 1,000 eligible 2,048-pixel files per year in hash order, skipping any that would exceed the cap. We then reset the account counts, took 200 files from the 1,024-pixel list and filled the remaining 800 slots from the frozen pool, again in hash order. The final cap of 12 photographs per account per year applies across both sizes. This procedure determines membership given the archive; it does not make the archive representative of Flickr.

\begin{appendixdisplay}{table}
\caption{Historical samples in Figure~\ref{fig:flickr-years}. We count distinct uploader IDs as a proxy for photographers. The two size columns show DDA false positives (FP) / photographs by stored long edge. The last row counts each account once across years.}
\label{tab:flickr-archive}
\small
\begin{tabular*}{\linewidth}{@{\extracolsep{\fill}}lrrrrrrrr@{}}
\toprule
Year & Photos & Accounts & Upload days & Models & 1,024 px & 2,048 px & FP & FPR (\%) \\
\midrule
2018 & 1,000 & 586 & 74 & 239 & 4/200 & 30/800 & 34 & 3.4 \\
2020 & 1,000 & 525 & 78 & 242 & 10/200 & 29/800 & 39 & 3.9 \\
2022 & 1,000 & 503 & 36 & 209 & 7/200 & 41/800 & 48 & 4.8 \\
2024 & 1,000 & 279 & 7 & 163 & 6/200 & 53/800 & 59 & 5.9 \\
2025 & 1,000 & 336 & 133 & 209 & 14/200 & 51/800 & 65 & 6.5 \\
\midrule
All & 5,000 & 2,106 & 328 & 615 & 41/1,000 & 204/4,000 & 245 & 4.9 \\
\bottomrule
\end{tabular*}
\end{appendixdisplay}

\begin{appendixdisplay}{table}
\caption{Archive coverage and concentration. August through December give upload counts. The four account columns count uploaders by long edge and by their total contribution to the year's 1,000 photographs. An account can appear at both resolutions.}
\label{tab:flickr-coverage}
\small
\begin{tabular*}{\linewidth}{@{\extracolsep{\fill}}lrrrrrrrrr@{}}
\toprule
& \multicolumn{5}{c}{Uploads (UTC)} & \multicolumn{2}{c}{Accounts by size} & \multicolumn{2}{c}{Accounts contributing} \\
\cmidrule(lr){2-6}\cmidrule(lr){7-8}\cmidrule(l){9-10}
Year & Aug & Sep & Oct & Nov & Dec & 1,024 px & 2,048 px & 1 photo & 12 photos \\
\midrule
2018 & 197 & 234 & 205 & 176 & 188 & 102 & 484 & 388 & 2 \\
2020 & 352 & 170 & 164 & 158 & 156 & 58 & 467 & 341 & 6 \\
2022 & 296 & 155 & 171 & 203 & 175 & 125 & 380 & 297 & 0 \\
2024 & 319 & 317 & 127 & 198 & 39 & 66 & 215 & 124 & 30 \\
2025 & 35 & 268 & 274 & 235 & 188 & 68 & 306 & 153 & 15 \\
\bottomrule
\end{tabular*}
\end{appendixdisplay}

\paragraph{What varies across years.}
Of 2,106 accounts, 1,998 appear in one year only. All 200 lower-resolution photos from 2020 were uploaded on August~31. In 2024 just seven dates are represented, with 317 photos on September~30. The 2025 sample spans 133 days but uses a different license filter.

\paragraph{Metadata checks.}
We reconstructed the sample from manifests, verified JPEG dimensions, and matched the original annual and pooled account counts. Flickr and EXIF capture days disagree for five photos; for two others both dates follow upload. All meet the year rule. The original DDA run supplies the false-positive counts and intervals. Its per-image predictions were not retained for an ID-level comparison.

\clearpage
\subsection{Cameras, image dimensions and scene content}
\label{app:flickr-composition}

\paragraph{Reading the counts.}
We count each distinct EXIF \texttt{Make} and \texttt{Model} pair once as a device label, not as a physical camera. All 5,000 records have both fields. Table~\ref{tab:flickr-common} shows the eight most frequent labels and groups JPEGs by short-edge length within each long-edge quota, pooling portrait and landscape orientations. Table~\ref{tab:flickr-devices} lists all 615 device labels, including 221 observed only once.

\begin{appendixdisplay}{table}
\caption{Device and resolution distributions for the five historical Flickr cohorts. Each block counts the same 5,000 photographs. Pixel ranges include both endpoints and refer to the stored JPEGs before cropping.}
\label{tab:flickr-common}
\small
\begin{tabular*}{\linewidth}{@{\extracolsep{\fill}}llrrrrrr@{}}
\toprule
\multicolumn{2}{@{}l}{EXIF device} & 2018 & 2020 & 2022 & 2024 & 2025 & Total \\
\midrule
\multicolumn{2}{@{}l}{Canon EOS 5D Mark III} & 68 & 16 & 19 & 1 & 10 & 114 \\
\multicolumn{2}{@{}l}{Canon EOS R6m2} & 0 & 0 & 0 & 44 & 61 & 105 \\
\multicolumn{2}{@{}l}{Canon EOS 6D} & 26 & 23 & 27 & 21 & 6 & 103 \\
\multicolumn{2}{@{}l}{Canon EOS 5D Mark IV} & 19 & 13 & 25 & 7 & 34 & 98 \\
\multicolumn{2}{@{}l}{Canon EOS R6} & 0 & 7 & 34 & 42 & 12 & 95 \\
\multicolumn{2}{@{}l}{Sony ILCE-7M3} & 3 & 17 & 27 & 25 & 23 & 95 \\
\multicolumn{2}{@{}l}{Canon EOS R5} & 0 & 0 & 31 & 19 & 34 & 84 \\
\multicolumn{2}{@{}l}{Nikon D750} & 16 & 23 & 17 & 15 & 8 & 79 \\
\multicolumn{2}{@{}l}{All other device labels} & 868 & 901 & 820 & 826 & 812 & 4,227 \\
\midrule
Long edge (px) & Short edge (px) & 2018 & 2020 & 2022 & 2024 & 2025 & Total \\
\midrule
\multirow{4}{*}{1,024} & 336--639 & 11 & 21 & 7 & 5 & 22 & 66 \\
 & 640--767 & 149 & 119 & 139 & 145 & 105 & 657 \\
 & 768--895 & 38 & 53 & 51 & 43 & 73 & 258 \\
 & 896--1,024 & 2 & 7 & 3 & 7 & 0 & 19 \\
\midrule
\multirow{4}{*}{2,048} & 336--1,279 & 63 & 57 & 44 & 45 & 83 & 292 \\
 & 1,280--1,535 & 489 & 489 & 571 & 554 & 487 & 2,590 \\
 & 1,536--1,791 & 233 & 233 & 172 & 166 & 214 & 1,018 \\
 & 1,792--2,048 & 15 & 21 & 13 & 35 & 16 & 100 \\
\bottomrule
\end{tabular*}
\end{appendixdisplay}

Even with the long-edge quotas held fixed, the camera mix changes. For example, the Canon EOS 5D Mark III accounts for 68 photographs in 2018 and one in 2024. The Canon EOS R6m2 accounts for 44 in 2024 and 61 in 2025. Figure~\ref{fig:flickr-scenes} illustrates a second difference: scenes themselves can carry time cues.

\begin{appendixdisplay}{figure}
\includegraphics[height=.243\linewidth]{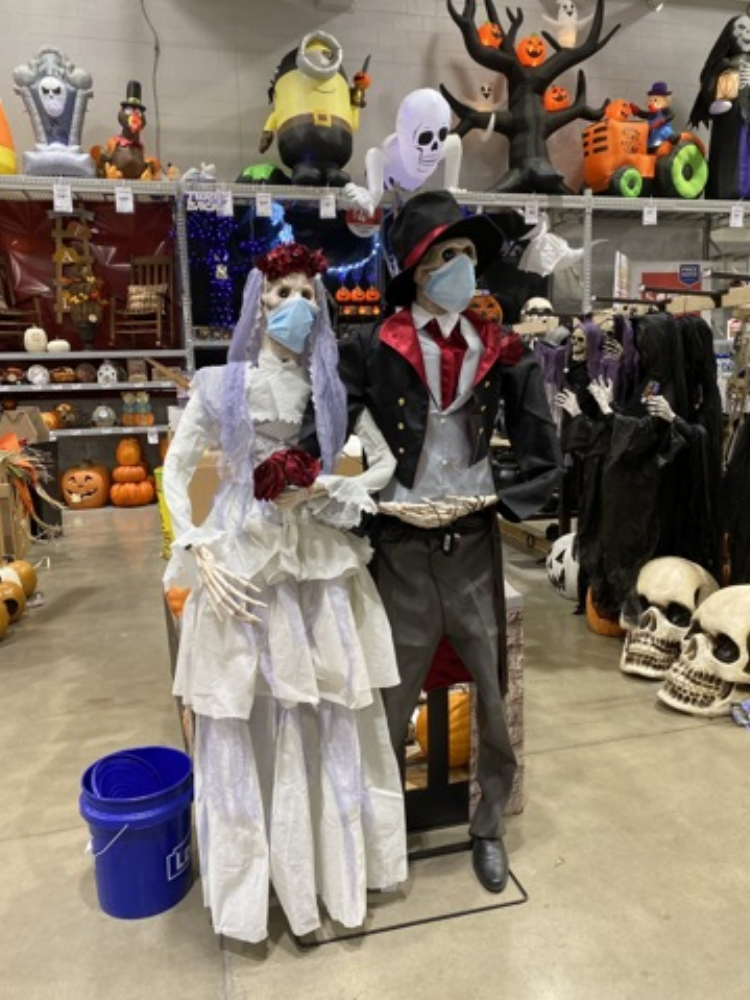}\hfill
\includegraphics[height=.243\linewidth]{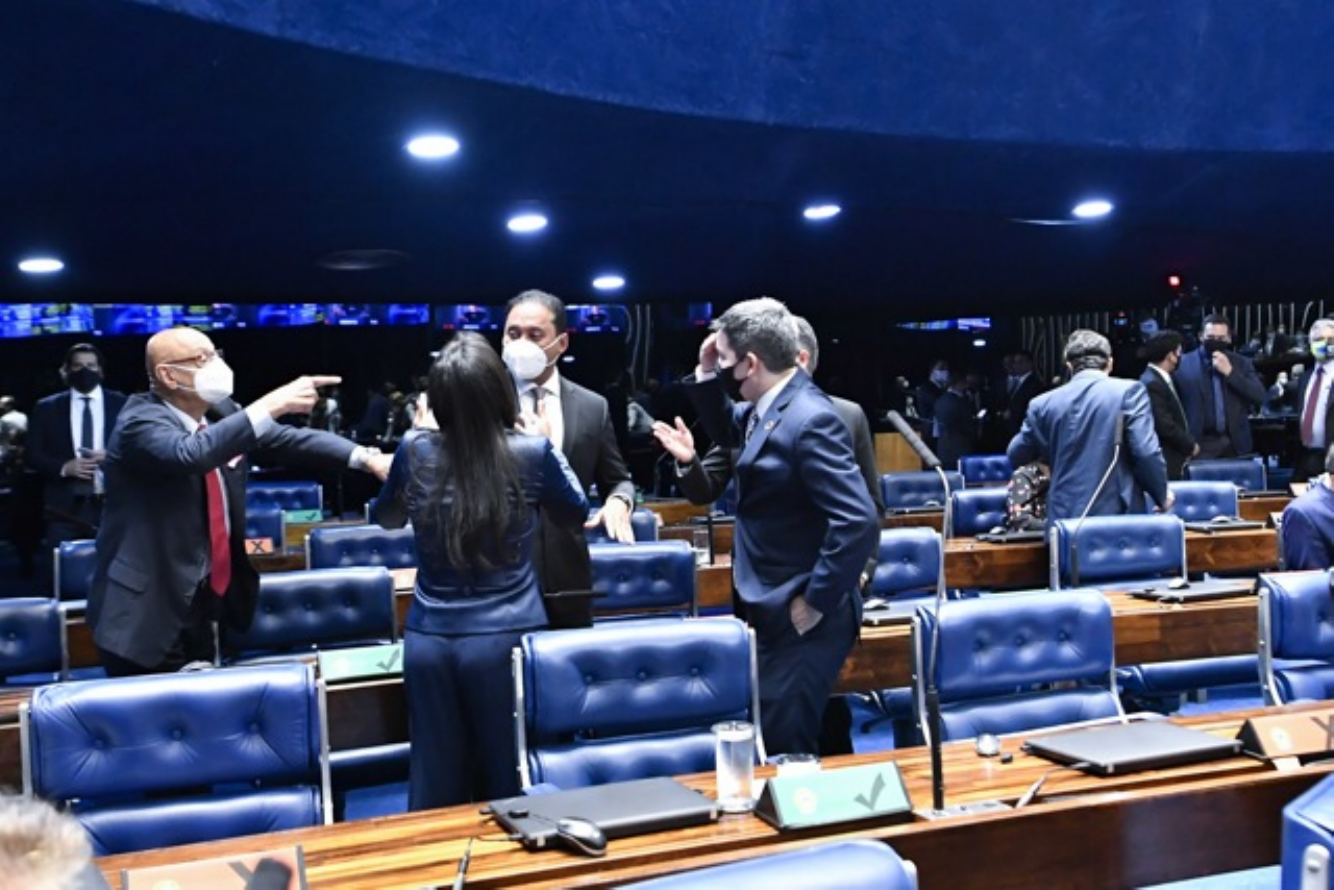}\hfill
\includegraphics[height=.243\linewidth]{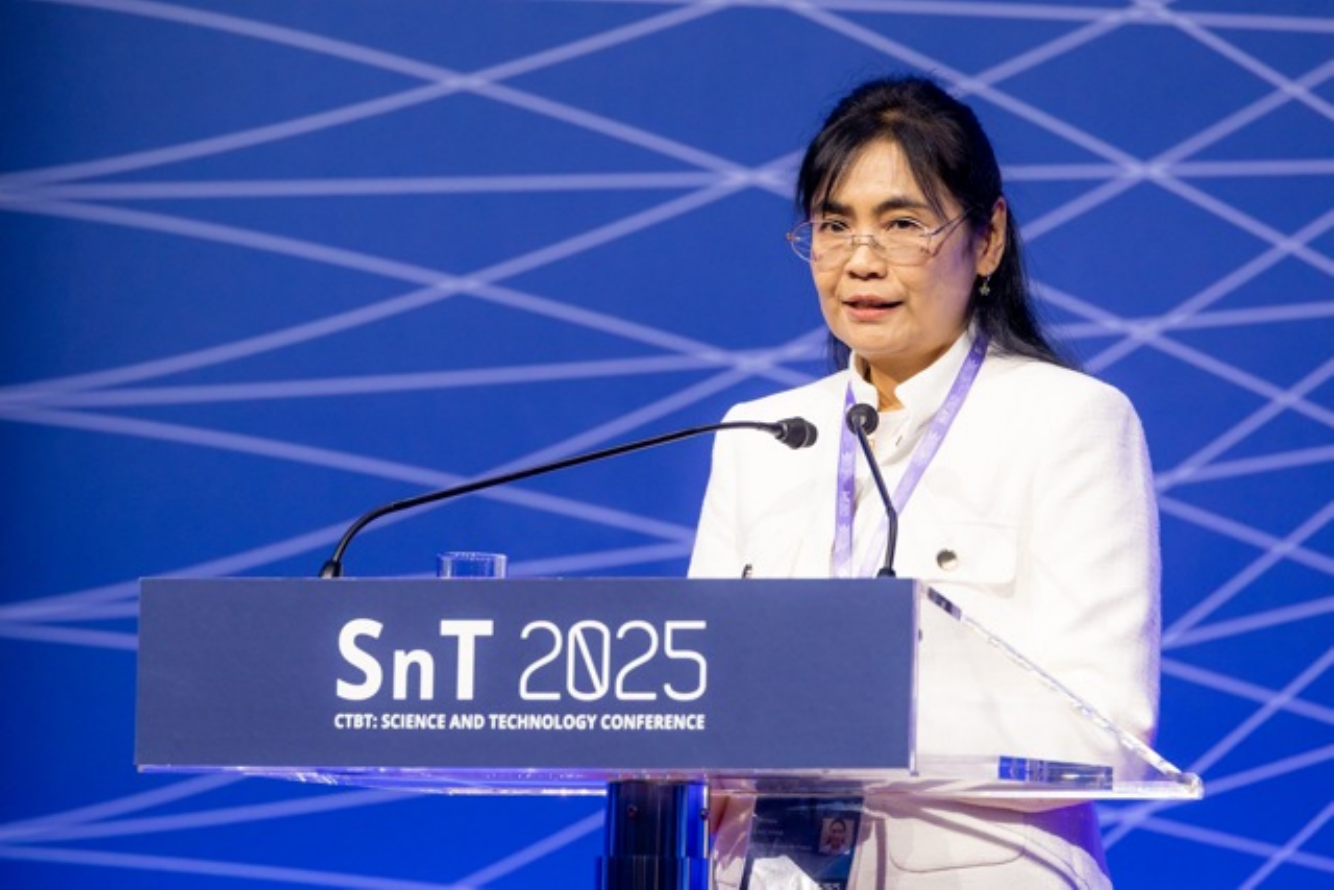}
\caption{Visible time cues in three archive photographs. Left: masked Halloween decorations (September 2020). Center: masks in the Brazilian Senate (October 2020). Right: the year printed on a conference lectern (September 2025). We chose these examples \emph{after} sampling for their visible cues and reuse permissions, not to estimate how common such cues are. These are resized full frames, not the crops scored by DDA.}
\label{fig:flickr-scenes}
\end{appendixdisplay}

{\footnotesize\noindent
\textit{Flickr credits, left to right.}
Raed Mansour, \href{https://www.flickr.com/photos/raedmansour/50391261763}{\emph{Covid19 Halloween at Lowe's}}, and Senado Federal, \href{https://www.flickr.com/photos/agenciasenado/50514099363}{\emph{Plen\'ario do Senado}} (both \href{https://creativecommons.org/licenses/by/2.0/}{CC BY 2.0}); The Official CTBTO Photostream, \href{https://www.flickr.com/photos/ctbto/54776181891}{\emph{SnT2025 -- Day 2 [High-Level Plenary] CTBT Science and Technology}} (\href{https://creativecommons.org/licenses/by/4.0/}{CC BY 4.0}).\par}

\paragraph{Scoring and uncertainty.}
We decode each JPEG as RGB and take a native $336\times336$ center crop without rotation, resizing or lossy re-encoding. A sigmoid score of at least 0.5 from the released DDA model (DINOv2 ViT-L/14) counts as a false positive. We regress this indicator multiplied by 100 on year indicators for means and contrasts, and separately on numeric upload year for the linear trend. We cluster CR1 standard errors by account across years and use two-sided $t$ intervals with one fewer degree of freedom than the number of distinct accounts. Restricting the fit to Table~\ref{tab:flickr-archive} gives $+0.451$~pp per year (95\% CI $[0.195,0.708]$). These intervals do not account for changes in archive coverage.

\clearpage
\begin{appendixdisplay}{table}
\caption{Photographs by EXIF make and model (1/5). Some labels are abbreviated, but distinct EXIF pairs remain separate. Columns 18, 20, 22, 24 and 25 denote upload years 2018, 2020, 2022, 2024 and 2025. A dash means zero. Read down each panel.}
\label{tab:flickr-devices}
\footnotesize\setlength{\tabcolsep}{1.1pt}
\renewcommand{\arraystretch}{0.965}
\begin{minipage}[t]{.485\linewidth}
\begin{tabular*}{\linewidth}[t]{@{\extracolsep{\fill}}lrrrrrr@{}}
\toprule
EXIF device & 18 & 20 & 22 & 24 & 25 & All \\
\midrule
Apple + Pro HDR iPhone & 1 & -- & -- & -- & -- & 1 \\
Apple iPad (6th gen.) & -- & 1 & -- & -- & -- & 1 \\
Apple iPad (8th gen.) & -- & -- & 1 & -- & -- & 1 \\
Apple iPad Pro & 2 & -- & -- & -- & -- & 2 \\
Apple iPad Pro (11-inch) (4th gen.) & -- & -- & -- & 1 & -- & 1 \\
Apple iPhone & 1 & -- & -- & -- & -- & 1 \\
Apple iPhone 11 & -- & 9 & 22 & 5 & 6 & 42 \\
Apple iPhone 11 Pro & -- & 5 & 9 & 5 & -- & 19 \\
Apple iPhone 11 Pro Max & -- & 9 & 4 & -- & -- & 13 \\
Apple iPhone 12 & -- & 1 & 5 & 5 & 6 & 17 \\
\addlinespace[1.5pt]
Apple iPhone 12 mini & -- & -- & 1 & -- & 3 & 4 \\
Apple iPhone 12 Pro & -- & 2 & 3 & -- & 3 & 8 \\
Apple iPhone 12 Pro Max & -- & -- & 4 & 5 & -- & 9 \\
Apple iPhone 13 & -- & -- & 7 & 4 & 5 & 16 \\
Apple iPhone 13 mini & -- & -- & 3 & 2 & 1 & 6 \\
Apple iPhone 13 Pro & -- & -- & 15 & 3 & 4 & 22 \\
Apple iPhone 13 Pro Max & -- & -- & 31 & 6 & 3 & 40 \\
Apple iPhone 14 & -- & -- & 2 & 2 & 7 & 11 \\
Apple iPhone 14 Plus & -- & -- & -- & 1 & -- & 1 \\
Apple iPhone 14 Pro & -- & -- & 2 & -- & 26 & 28 \\
\addlinespace[1.5pt]
Apple iPhone 14 Pro Max & -- & -- & -- & 7 & 15 & 22 \\
Apple iPhone 15 & -- & -- & -- & 16 & -- & 16 \\
Apple iPhone 15 Plus & -- & -- & -- & 2 & -- & 2 \\
Apple iPhone 15 Pro & -- & -- & -- & 6 & 4 & 10 \\
Apple iPhone 15 Pro Max & -- & -- & -- & 8 & 18 & 26 \\
Apple iPhone 16 & -- & -- & -- & -- & 3 & 3 \\
Apple iPhone 16 Plus & -- & -- & -- & -- & 1 & 1 \\
Apple iPhone 16 Pro & -- & -- & -- & -- & 22 & 22 \\
Apple iPhone 16 Pro Max & -- & -- & -- & 2 & 14 & 16 \\
Apple iPhone 16e & -- & -- & -- & -- & 2 & 2 \\
\addlinespace[1.5pt]
Apple iPhone 17 Pro & -- & -- & -- & -- & 2 & 2 \\
Apple iPhone 17 Pro Max & -- & -- & -- & -- & 11 & 11 \\
Apple iPhone 5s & 2 & -- & -- & -- & -- & 2 \\
Apple iPhone 6 & 6 & 1 & 1 & -- & -- & 8 \\
Apple iPhone 6 Plus & 4 & -- & -- & -- & -- & 4 \\
Apple iPhone 6s & 14 & 3 & -- & -- & -- & 17 \\
Apple iPhone 6s Plus & 7 & -- & -- & -- & -- & 7 \\
Apple iPhone 7 & 8 & 6 & 1 & -- & -- & 15 \\
Apple iPhone 7 Plus & 17 & 7 & -- & -- & -- & 24 \\
Apple iPhone 8 & 4 & 11 & 1 & 13 & -- & 29 \\
\addlinespace[1.5pt]
Apple iPhone 8 Plus & 6 & 4 & 4 & -- & -- & 14 \\
Apple iPhone SE & 8 & 6 & -- & -- & -- & 14 \\
Apple iPhone SE (1st gen.) & -- & 4 & -- & -- & -- & 4 \\
Apple iPhone SE (2nd gen.) & -- & 12 & 1 & 1 & 1 & 15 \\
Apple iPhone SE (3rd gen.) & -- & -- & -- & -- & 1 & 1 \\
Apple iPhone X & 8 & 4 & 3 & -- & -- & 15 \\
Apple iPhone XR & -- & 8 & 6 & -- & 2 & 16 \\
Apple iPhone XS & -- & 18 & 2 & -- & -- & 20 \\
Apple iPhone XS Max & -- & 4 & -- & -- & -- & 4 \\
Canon DIGITAL IXUS 75 & -- & 1 & -- & -- & -- & 1 \\
\addlinespace[1.5pt]
Canon EOS 1000D & -- & 1 & -- & -- & -- & 1 \\
Canon EOS 100D & 5 & 1 & -- & -- & -- & 6 \\
Canon EOS 1200D & -- & 2 & 1 & -- & -- & 3 \\
Canon EOS 1300D & 4 & 1 & 2 & -- & -- & 7 \\
Canon EOS 1500D & 2 & -- & 1 & -- & -- & 3 \\
Canon EOS 2000D & -- & 1 & 2 & 1 & -- & 4 \\
Canon EOS 200D & -- & -- & -- & -- & 1 & 1 \\
Canon EOS 30D & 1 & -- & -- & -- & -- & 1 \\
Canon EOS 4000D & 1 & -- & -- & 1 & -- & 2 \\
Canon EOS 40D & 1 & -- & 1 & -- & -- & 2 \\
\addlinespace[1.5pt]
Canon EOS 450D & -- & -- & -- & 1 & -- & 1 \\
Canon EOS 500D & 1 & -- & -- & -- & -- & 1 \\
\bottomrule
\end{tabular*}
\end{minipage}\hfill%
\begin{minipage}[t]{.485\linewidth}
\begin{tabular*}{\linewidth}[t]{@{\extracolsep{\fill}}lrrrrrr@{}}
\toprule
EXIF device & 18 & 20 & 22 & 24 & 25 & All \\
\midrule
Canon EOS 50D & -- & -- & -- & 10 & -- & 10 \\
Canon EOS 550D & 6 & -- & -- & -- & -- & 6 \\
Canon EOS 5D & 1 & -- & -- & -- & -- & 1 \\
Canon EOS 5D Mark II & 9 & 12 & 9 & -- & -- & 30 \\
Canon EOS 5D Mark III & 68 & 16 & 19 & 1 & 10 & 114 \\
Canon EOS 5D Mark IV & 19 & 13 & 25 & 7 & 34 & 98 \\
Canon EOS 5DS & -- & -- & 1 & -- & -- & 1 \\
Canon EOS 5DS R & 3 & 3 & -- & -- & -- & 6 \\
Canon EOS 600D & 1 & 1 & -- & -- & -- & 2 \\
Canon EOS 60D & 10 & 12 & 3 & -- & -- & 25 \\
\addlinespace[1.5pt]
Canon EOS 650D & -- & -- & -- & 3 & -- & 3 \\
Canon EOS 6D & 26 & 23 & 27 & 21 & 6 & 103 \\
Canon EOS 6D Mark II & 7 & 22 & 13 & 15 & 10 & 67 \\
Canon EOS 700D & 2 & 2 & -- & 1 & 1 & 6 \\
Canon EOS 70D & 24 & 14 & 6 & -- & 3 & 47 \\
Canon EOS 750D & 1 & -- & -- & -- & -- & 1 \\
Canon EOS 760D & -- & -- & 8 & -- & -- & 8 \\
Canon EOS 77D & 2 & 1 & 5 & -- & -- & 8 \\
Canon EOS 7D & 8 & 15 & 9 & 5 & 2 & 39 \\
Canon EOS 7D Mark II & 21 & 17 & 15 & 8 & 12 & 73 \\
\addlinespace[1.5pt]
Canon EOS 80D & 17 & 10 & 16 & 1 & 2 & 46 \\
Canon EOS 850D & -- & -- & 1 & 12 & -- & 13 \\
Canon EOS 90D & -- & 13 & 10 & 13 & 1 & 37 \\
Canon EOS DIGITAL REBEL XS & -- & 2 & 3 & 2 & -- & 7 \\
Canon EOS DIGITAL REBEL XSi & 3 & -- & -- & 1 & -- & 4 \\
Canon EOS DIGITAL REBEL XT & 3 & -- & -- & -- & -- & 3 \\
Canon EOS DIGITAL REBEL XTi & -- & 3 & 1 & -- & -- & 4 \\
Canon EOS Kiss X4 & -- & 1 & -- & -- & -- & 1 \\
Canon EOS Kiss X7 & -- & 1 & -- & -- & -- & 1 \\
Canon EOS M100 & -- & 2 & -- & -- & -- & 2 \\
\addlinespace[1.5pt]
Canon EOS M5 & 2 & 1 & -- & -- & -- & 3 \\
Canon EOS M50 & -- & 1 & -- & -- & 1 & 2 \\
Canon EOS M50m2 & -- & -- & 5 & 2 & -- & 7 \\
Canon EOS M6 Mark II & -- & -- & -- & 3 & -- & 3 \\
Canon EOS R & 2 & 2 & 12 & 9 & 4 & 29 \\
Canon EOS R1 & -- & -- & -- & -- & 1 & 1 \\
Canon EOS R10 & -- & -- & -- & 2 & -- & 2 \\
Canon EOS R100 & -- & -- & -- & -- & 2 & 2 \\
Canon EOS R3 & -- & -- & 2 & 49 & 6 & 57 \\
Canon EOS R5 & -- & -- & 31 & 19 & 34 & 84 \\
\addlinespace[1.5pt]
Canon EOS R5 C & -- & -- & -- & 2 & -- & 2 \\
Canon EOS R50 & -- & -- & -- & 15 & 4 & 19 \\
Canon EOS R5m2 & -- & -- & -- & -- & 13 & 13 \\
Canon EOS R6 & -- & 7 & 34 & 42 & 12 & 95 \\
Canon EOS R6m2 & -- & -- & -- & 44 & 61 & 105 \\
Canon EOS R7 & -- & -- & 2 & 11 & 41 & 54 \\
Canon EOS R8 & -- & -- & -- & 13 & -- & 13 \\
Canon EOS Rebel SL2 & 1 & 1 & -- & -- & 1 & 3 \\
Canon EOS Rebel SL3 & -- & -- & 2 & 9 & -- & 11 \\
Canon EOS Rebel T100 & -- & -- & 3 & -- & -- & 3 \\
\addlinespace[1.5pt]
Canon EOS REBEL T1i & 1 & -- & -- & -- & -- & 1 \\
Canon EOS REBEL T2i & 9 & 1 & -- & 8 & -- & 18 \\
Canon EOS REBEL T3 & 8 & 4 & 1 & -- & -- & 13 \\
Canon EOS REBEL T3i & 12 & 14 & 8 & 7 & -- & 41 \\
Canon EOS REBEL T4i & 5 & -- & -- & -- & -- & 5 \\
Canon EOS REBEL T5 & 12 & 19 & 16 & -- & 10 & 57 \\
Canon EOS REBEL T5i & 11 & 15 & 4 & 3 & -- & 33 \\
Canon EOS Rebel T6 & 20 & 35 & 8 & 7 & 1 & 71 \\
Canon EOS Rebel T6i & 6 & 15 & 9 & 1 & -- & 31 \\
Canon EOS Rebel T6s & 1 & 2 & -- & -- & -- & 3 \\
\addlinespace[1.5pt]
Canon EOS Rebel T7 & -- & 3 & 15 & 16 & -- & 34 \\
\bottomrule
\end{tabular*}
\end{minipage}
\end{appendixdisplay}
\clearpage
\begin{appendixdisplay}{table}
\ContinuedFloat
\caption{Photographs by EXIF make and model (2/5). Some labels are abbreviated, but distinct EXIF pairs remain separate. Columns 18, 20, 22, 24 and 25 denote upload years 2018, 2020, 2022, 2024 and 2025. A dash means zero. Read down each panel.}
\footnotesize\setlength{\tabcolsep}{1.1pt}
\renewcommand{\arraystretch}{0.965}
\begin{minipage}[t]{.485\linewidth}
\begin{tabular*}{\linewidth}[t]{@{\extracolsep{\fill}}lrrrrrr@{}}
\toprule
EXIF device & 18 & 20 & 22 & 24 & 25 & All \\
\midrule
Canon EOS REBEL T7i & -- & 4 & -- & -- & -- & 4 \\
Canon EOS Rebel T7i & 6 & 15 & 5 & 1 & -- & 27 \\
Canon EOS Rebel T8i & -- & -- & 3 & -- & 1 & 4 \\
Canon EOS RP & -- & 3 & 1 & 3 & 14 & 21 \\
Canon EOS-1D Mark IV & -- & 6 & -- & -- & -- & 6 \\
Canon EOS-1D X & 6 & 3 & 23 & 9 & -- & 41 \\
Canon EOS-1D X Mark II & 12 & 7 & 8 & 4 & -- & 31 \\
Canon EOS-1D X Mark III & -- & 3 & 8 & 13 & 1 & 25 \\
Canon EOS-1Ds Mark II & -- & -- & -- & -- & 1 & 1 \\
Canon IXUS 190 & -- & 2 & -- & -- & -- & 2 \\
\addlinespace[1.5pt]
Canon IXUS 285 HS & -- & -- & 1 & -- & -- & 1 \\
Canon PowerShot A3400 IS & -- & 3 & -- & -- & -- & 3 \\
Canon PowerShot ELPH 180 & 1 & 1 & -- & -- & -- & 2 \\
Canon PowerShot ELPH 190 IS & 1 & -- & -- & -- & -- & 1 \\
Canon PowerShot ELPH 300 HS & -- & -- & 1 & -- & -- & 1 \\
Canon PowerShot ELPH 330 HS & 1 & -- & -- & -- & -- & 1 \\
Canon PowerShot ELPH 350 HS & -- & -- & -- & 1 & -- & 1 \\
Canon PowerShot ELPH 360 HS & -- & 4 & -- & 1 & 1 & 6 \\
Canon PowerShot G10 & -- & -- & -- & -- & 1 & 1 \\
Canon PowerShot G11 & 2 & -- & -- & -- & -- & 2 \\
\addlinespace[1.5pt]
Canon PowerShot G15 & -- & 1 & -- & -- & -- & 1 \\
Canon PowerShot G5 X & 2 & 2 & -- & -- & -- & 4 \\
Canon PowerShot G5 X Mark II & -- & -- & -- & -- & 1 & 1 \\
Canon PowerShot G7 X & 1 & -- & -- & -- & -- & 1 \\
Canon PowerShot G7 X Mark II & -- & 4 & 1 & -- & -- & 5 \\
Canon PowerShot G9 X & -- & -- & 4 & -- & -- & 4 \\
Canon PowerShot G9 X Mark II & -- & -- & 1 & 1 & -- & 2 \\
Canon PowerShot S120 & -- & -- & -- & -- & 1 & 1 \\
Canon PowerShot S95 & -- & -- & 1 & -- & 1 & 2 \\
Canon PowerShot SD1200 IS & 3 & -- & -- & -- & -- & 3 \\
\addlinespace[1.5pt]
Canon PowerShot SX130 IS & 1 & -- & -- & -- & -- & 1 \\
Canon PowerShot SX160 IS & -- & -- & 1 & -- & -- & 1 \\
Canon PowerShot SX240 HS & -- & -- & -- & -- & 1 & 1 \\
Canon PowerShot SX260 HS & 1 & -- & -- & -- & -- & 1 \\
Canon PowerShot SX40 HS & -- & 1 & -- & -- & -- & 1 \\
Canon PowerShot SX430 IS & -- & 2 & -- & 2 & -- & 4 \\
Canon PowerShot SX50 HS & 4 & -- & -- & -- & -- & 4 \\
Canon PowerShot SX530 HS & 3 & 1 & -- & -- & -- & 4 \\
Canon PowerShot SX540 HS & 1 & -- & -- & -- & -- & 1 \\
Canon PowerShot SX60 HS & 9 & 16 & 8 & 12 & -- & 45 \\
\addlinespace[1.5pt]
Canon PowerShot SX620 HS & 3 & 4 & -- & -- & -- & 7 \\
Canon PowerShot SX70 HS & -- & 1 & -- & -- & 6 & 7 \\
Canon PowerShot SX710 HS & -- & 1 & -- & -- & -- & 1 \\
Canon PowerShot SX720 HS & 4 & 4 & -- & -- & -- & 8 \\
Canon PowerShot SX730 HS & -- & 1 & -- & -- & -- & 1 \\
Canon PowerShot SX740 HS & -- & 2 & 1 & -- & 3 & 6 \\
CONDOR PHS-601 & 5 & -- & -- & -- & -- & 5 \\
CUBOT CUBOT\_X18\_Plus & 2 & -- & -- & -- & -- & 2 \\
DJI FC3170 & -- & -- & 1 & -- & -- & 1 \\
DJI FC6310 & -- & 1 & -- & -- & -- & 1 \\
\addlinespace[1.5pt]
DJI PP-101 & -- & -- & -- & 3 & -- & 3 \\
Fairphone FP5 & -- & -- & -- & -- & 1 & 1 \\
Fujifilm FinePix HS50EXR & 1 & -- & -- & -- & -- & 1 \\
Fujifilm FinePix S2980 & 2 & -- & -- & -- & -- & 2 \\
Fujifilm FinePix S6500fd & -- & 1 & -- & -- & -- & 1 \\
Fujifilm FinePix X100 & -- & -- & -- & 3 & -- & 3 \\
Fujifilm FinePix XP120 XP121 XP125 & -- & -- & 2 & -- & -- & 2 \\
Fujifilm FinePix XP140 XP141 XP145 & -- & -- & 1 & -- & -- & 1 \\
Fujifilm FinePix XP70 XP71 XP75 & -- & 2 & -- & -- & -- & 2 \\
Fujifilm GFX100 II & -- & -- & -- & 7 & -- & 7 \\
\addlinespace[1.5pt]
Fujifilm GFX100S & -- & -- & -- & -- & 1 & 1 \\
Fujifilm GFX100S II & -- & -- & -- & -- & 1 & 1 \\
\bottomrule
\end{tabular*}
\end{minipage}\hfill%
\begin{minipage}[t]{.485\linewidth}
\begin{tabular*}{\linewidth}[t]{@{\extracolsep{\fill}}lrrrrrr@{}}
\toprule
EXIF device & 18 & 20 & 22 & 24 & 25 & All \\
\midrule
Fujifilm GFX50S II & -- & -- & -- & 2 & -- & 2 \\
Fujifilm X-A5 & -- & 1 & -- & -- & -- & 1 \\
Fujifilm X-E3 & -- & -- & 2 & -- & 1 & 3 \\
Fujifilm X-H1 & -- & -- & -- & 3 & -- & 3 \\
Fujifilm X-H2 & -- & -- & -- & 5 & 4 & 9 \\
Fujifilm X-H2S & -- & -- & 1 & -- & 2 & 3 \\
Fujifilm X-M5 & -- & -- & -- & -- & 1 & 1 \\
Fujifilm X-Pro2 & 1 & -- & -- & -- & -- & 1 \\
Fujifilm X-Pro3 & -- & -- & 1 & 4 & -- & 5 \\
Fujifilm X-S10 & -- & -- & -- & -- & 1 & 1 \\
\addlinespace[1.5pt]
Fujifilm X-S20 & -- & -- & -- & -- & 11 & 11 \\
Fujifilm X-T1 & 7 & -- & -- & -- & -- & 7 \\
Fujifilm X-T2 & 3 & 2 & 5 & -- & 6 & 16 \\
Fujifilm X-T20 & 4 & 4 & -- & 1 & 2 & 11 \\
Fujifilm X-T200 & -- & -- & -- & -- & 1 & 1 \\
Fujifilm X-T3 & 1 & 3 & 5 & -- & 2 & 11 \\
Fujifilm X-T30 & -- & 4 & -- & -- & -- & 4 \\
Fujifilm X-T4 & -- & 1 & 2 & -- & 1 & 4 \\
Fujifilm X-T5 & -- & -- & -- & 6 & 8 & 14 \\
Fujifilm X-T50 & -- & -- & -- & 12 & 2 & 14 \\
\addlinespace[1.5pt]
Fujifilm X10 & -- & -- & -- & -- & 1 & 1 \\
Fujifilm X100S & -- & -- & 2 & -- & -- & 2 \\
Fujifilm X100V & -- & 2 & -- & -- & -- & 2 \\
Google Pixel & 1 & -- & -- & -- & -- & 1 \\
Google Pixel 10 Pro & -- & -- & -- & -- & 1 & 1 \\
Google Pixel 10 Pro XL & -- & -- & -- & -- & 2 & 2 \\
Google Pixel 2 & 1 & 1 & -- & -- & -- & 2 \\
Google Pixel 2 XL & -- & 1 & -- & -- & -- & 1 \\
Google Pixel 3 & -- & 1 & -- & -- & -- & 1 \\
Google Pixel 3 XL & -- & 3 & -- & -- & -- & 3 \\
\addlinespace[1.5pt]
Google Pixel 3a & -- & 1 & -- & -- & -- & 1 \\
Google Pixel 5 & -- & -- & -- & 2 & -- & 2 \\
Google Pixel 6 & -- & -- & -- & 1 & 5 & 6 \\
Google Pixel 6 Pro & -- & -- & 3 & 1 & -- & 4 \\
Google Pixel 6a & -- & -- & 1 & -- & 4 & 5 \\
Google Pixel 7 & -- & -- & -- & 1 & 24 & 25 \\
Google Pixel 7 Pro & -- & -- & -- & -- & 3 & 3 \\
Google Pixel 7a & -- & -- & -- & 2 & -- & 2 \\
Google Pixel 8 Pro & -- & -- & -- & 1 & 7 & 8 \\
Google Pixel 8a & -- & -- & -- & -- & 1 & 1 \\
\addlinespace[1.5pt]
Google Pixel 9 & -- & -- & -- & -- & 6 & 6 \\
GoPro HERO5 Black & 1 & -- & -- & -- & -- & 1 \\
GoPro HERO6 Black & 1 & -- & -- & -- & -- & 1 \\
GoPro HERO9 Black & -- & -- & 1 & -- & 1 & 2 \\
Hasselblad L2D-20c & -- & -- & 1 & 1 & 1 & 3 \\
HUAWEI ANE-LX3 & 1 & -- & -- & -- & -- & 1 \\
HUAWEI CLT-L09 & 1 & -- & -- & -- & -- & 1 \\
HUAWEI CLT-L29 & -- & -- & -- & -- & 1 & 1 \\
HUAWEI EML-L09 & -- & 1 & -- & -- & -- & 1 \\
HUAWEI MAR-LX1A & -- & -- & -- & 1 & -- & 1 \\
\addlinespace[1.5pt]
HUAWEI MAR-LX3A & -- & -- & -- & 2 & -- & 2 \\
HUAWEI WAS-LX1 & 1 & -- & -- & -- & -- & 1 \\
HUAWEI YAL-AL10 & -- & 1 & -- & -- & -- & 1 \\
INFINIX X6725 & -- & -- & -- & -- & 1 & 1 \\
JK KODAK PIXPRO AZ401 & 2 & 11 & -- & -- & -- & 13 \\
JK KODAK PIXPRO AZ528 & -- & 2 & -- & -- & -- & 2 \\
JK KODAK PIXPRO FZ43 & -- & 4 & -- & -- & -- & 4 \\
JK KODAK PIXPRO WPZ2 & -- & -- & 7 & -- & -- & 7 \\
Kodak EASYSHARE Z1012 IS Dig. Camera & 2 & -- & -- & -- & -- & 2 \\
Kodak EasyShare Z990 Dig. Camera & 2 & 1 & -- & -- & -- & 3 \\
\addlinespace[1.5pt]
Kodak Z612 ZOOM Dig. Camera & -- & -- & -- & -- & 5 & 5 \\
\bottomrule
\end{tabular*}
\end{minipage}
\end{appendixdisplay}
\clearpage
\begin{appendixdisplay}{table}
\ContinuedFloat
\caption{Photographs by EXIF make and model (3/5). Some labels are abbreviated, but distinct EXIF pairs remain separate. Columns 18, 20, 22, 24 and 25 denote upload years 2018, 2020, 2022, 2024 and 2025. A dash means zero. Read down each panel.}
\footnotesize\setlength{\tabcolsep}{1.1pt}
\renewcommand{\arraystretch}{0.965}
\begin{minipage}[t]{.485\linewidth}
\begin{tabular*}{\linewidth}[t]{@{\extracolsep{\fill}}lrrrrrr@{}}
\toprule
EXIF device & 18 & 20 & 22 & 24 & 25 & All \\
\midrule
KYOCERA E6810 & 1 & -- & -- & -- & -- & 1 \\
KYOCERA Finecam-L3v & -- & -- & -- & -- & 1 & 1 \\
Leica CL & -- & 1 & -- & -- & -- & 1 \\
Leica M (Typ 240) & 1 & -- & -- & -- & -- & 1 \\
Leica M10 & 1 & -- & -- & 3 & -- & 4 \\
Leica M10-R & -- & 1 & -- & -- & -- & 1 \\
Leica Q (Typ 116) & 2 & -- & -- & -- & -- & 2 \\
Leica Q2 & -- & 1 & 2 & 1 & 1 & 5 \\
Leica SL (Typ 601) & 1 & -- & -- & -- & -- & 1 \\
Leica SL2 & -- & 2 & -- & -- & -- & 2 \\
\addlinespace[1.5pt]
Leica T (Typ 701) & -- & -- & 2 & -- & -- & 2 \\
LEICA V-LUX (Typ 114) & -- & 1 & -- & -- & -- & 1 \\
LEICA V-LUX 4 & -- & -- & -- & 5 & -- & 5 \\
LG LG-H872 & -- & 3 & -- & -- & -- & 3 \\
LG LG-M257 & 2 & -- & -- & -- & -- & 2 \\
LG LG-SP200 & -- & 1 & -- & -- & -- & 1 \\
LG LM-X415K & -- & 1 & -- & -- & -- & 1 \\
LGE LM-G710VM & -- & 11 & -- & -- & -- & 11 \\
LGE LM-G820 & -- & 2 & -- & -- & -- & 2 \\
LGE LM-Q910 & -- & 1 & -- & -- & -- & 1 \\
\addlinespace[1.5pt]
motorola edge plus 5G UW (2022) & -- & -- & -- & 1 & -- & 1 \\
Motorola Moto G (4) & 1 & -- & -- & -- & -- & 1 \\
motorola moto g - 2025 & -- & -- & -- & -- & 3 & 3 \\
motorola moto g 5G - 2023 & -- & -- & -- & -- & 12 & 12 \\
motorola moto g fast & -- & 1 & -- & -- & -- & 1 \\
motorola moto g play (2021) & -- & -- & -- & 1 & -- & 1 \\
motorola moto g power & -- & -- & -- & 1 & -- & 1 \\
motorola moto g stylus & -- & -- & 1 & -- & -- & 1 \\
motorola moto g(30) & -- & -- & 2 & -- & -- & 2 \\
motorola moto g(6) & 1 & 1 & -- & -- & -- & 2 \\
\addlinespace[1.5pt]
motorola moto g(60)s & -- & -- & -- & -- & 1 & 1 \\
motorola moto g(7) & -- & 1 & -- & -- & 2 & 3 \\
motorola moto g(7) play & -- & -- & 1 & -- & -- & 1 \\
motorola moto g(8) plus & -- & -- & 1 & -- & -- & 1 \\
motorola moto g(9) play & -- & -- & 1 & -- & -- & 1 \\
motorola moto x4 & -- & 1 & -- & -- & -- & 1 \\
motorola moto z3 & 1 & -- & -- & -- & -- & 1 \\
motorola razr 2024 & -- & -- & -- & -- & 1 & 1 \\
Nikon 1 J4 & 2 & -- & -- & -- & -- & 2 \\
Nikon 1 J5 & -- & -- & -- & -- & 1 & 1 \\
\addlinespace[1.5pt]
Nikon 1 V1 & -- & 3 & -- & -- & -- & 3 \\
Nikon COOLPIX A900 & 1 & -- & -- & -- & -- & 1 \\
Nikon COOLPIX B500 & 7 & 7 & -- & -- & -- & 14 \\
Nikon COOLPIX B600 & -- & 1 & -- & -- & -- & 1 \\
Nikon COOLPIX B700 & 5 & -- & -- & -- & -- & 5 \\
Nikon COOLPIX L30 & -- & 1 & -- & -- & -- & 1 \\
Nikon COOLPIX L310 & -- & -- & 1 & -- & -- & 1 \\
Nikon COOLPIX L330 & 1 & -- & -- & -- & -- & 1 \\
Nikon COOLPIX L820 & -- & -- & 2 & -- & -- & 2 \\
Nikon COOLPIX P1000 & 3 & -- & 3 & -- & 2 & 8 \\
\addlinespace[1.5pt]
Nikon COOLPIX P310 & 1 & -- & -- & -- & -- & 1 \\
Nikon COOLPIX P330 & -- & 1 & -- & -- & -- & 1 \\
Nikon COOLPIX P520 & -- & -- & -- & 5 & -- & 5 \\
Nikon COOLPIX P530 & -- & -- & -- & 1 & -- & 1 \\
Nikon COOLPIX P610 & 2 & -- & 1 & -- & -- & 3 \\
Nikon COOLPIX P900 & 3 & -- & -- & -- & 4 & 7 \\
Nikon COOLPIX P950 & -- & -- & 5 & -- & 4 & 9 \\
Nikon COOLPIX S7000 & 1 & -- & -- & -- & -- & 1 \\
Nikon COOLPIX S9050 & -- & 2 & 1 & -- & -- & 3 \\
Nikon COOLPIX S9300 & -- & 1 & -- & -- & -- & 1 \\
\addlinespace[1.5pt]
Nikon COOLPIX S9900 & 1 & -- & -- & -- & -- & 1 \\
Nikon D200 & 17 & -- & -- & -- & -- & 17 \\
\bottomrule
\end{tabular*}
\end{minipage}\hfill%
\begin{minipage}[t]{.485\linewidth}
\begin{tabular*}{\linewidth}[t]{@{\extracolsep{\fill}}lrrrrrr@{}}
\toprule
EXIF device & 18 & 20 & 22 & 24 & 25 & All \\
\midrule
Nikon D3 & 3 & -- & -- & -- & -- & 3 \\
Nikon D300 & -- & -- & -- & -- & 1 & 1 \\
Nikon D3000 & 1 & -- & -- & -- & 2 & 3 \\
Nikon D300S & -- & -- & 1 & -- & -- & 1 \\
Nikon D3100 & 3 & 5 & 3 & -- & 4 & 15 \\
Nikon D3200 & 12 & 6 & 3 & 10 & 2 & 33 \\
Nikon D3300 & 5 & 10 & 2 & 12 & 2 & 31 \\
Nikon D3400 & 18 & -- & 1 & 12 & 1 & 32 \\
Nikon D3500 & -- & 5 & 6 & 5 & -- & 16 \\
Nikon D3S & 5 & -- & -- & -- & -- & 5 \\
\addlinespace[1.5pt]
Nikon D4 & 3 & 1 & 5 & -- & 1 & 10 \\
Nikon D40 & -- & 3 & -- & -- & -- & 3 \\
Nikon D40X & -- & -- & 1 & -- & -- & 1 \\
Nikon D4S & 2 & 6 & 11 & -- & -- & 19 \\
Nikon D5 & 5 & 2 & -- & -- & 1 & 8 \\
Nikon D500 & 8 & 12 & 21 & 32 & -- & 73 \\
Nikon D5000 & 1 & -- & -- & -- & -- & 1 \\
Nikon D5100 & 3 & 3 & 2 & -- & -- & 8 \\
Nikon D5200 & 5 & 6 & 1 & -- & -- & 12 \\
Nikon D5300 & 8 & 5 & 4 & 1 & 10 & 28 \\
\addlinespace[1.5pt]
Nikon D5500 & 2 & 3 & 7 & -- & -- & 12 \\
Nikon D5600 & 5 & -- & 11 & 24 & 8 & 48 \\
Nikon D6 & -- & -- & -- & -- & 1 & 1 \\
Nikon D60 & -- & 2 & -- & -- & -- & 2 \\
Nikon D600 & 1 & 1 & 6 & -- & 1 & 9 \\
Nikon D610 & 8 & 2 & 13 & 11 & -- & 34 \\
Nikon D700 & -- & -- & -- & 2 & -- & 2 \\
Nikon D7000 & 5 & 3 & 4 & -- & -- & 12 \\
Nikon D7100 & 4 & 7 & 4 & -- & 5 & 20 \\
Nikon D7200 & 19 & 25 & 16 & 3 & 3 & 66 \\
\addlinespace[1.5pt]
Nikon D750 & 16 & 23 & 17 & 15 & 8 & 79 \\
Nikon D7500 & 3 & 19 & 19 & 4 & 8 & 53 \\
Nikon D780 & -- & -- & -- & -- & 1 & 1 \\
Nikon D80 & 1 & -- & -- & -- & -- & 1 \\
Nikon D800 & 1 & 2 & 1 & -- & -- & 4 \\
Nikon D800E & 2 & -- & -- & -- & -- & 2 \\
Nikon D810 & 16 & 6 & 2 & 3 & 1 & 28 \\
Nikon D850 & 12 & 18 & 16 & 4 & 18 & 68 \\
Nikon D90 & 9 & -- & -- & -- & 2 & 11 \\
Nikon Df & 1 & 4 & 1 & -- & -- & 6 \\
\addlinespace[1.5pt]
Nikon Z 5 & -- & 2 & 2 & -- & 1 & 5 \\
Nikon Z 50 & -- & 5 & -- & 3 & 4 & 12 \\
Nikon Z 6 & 3 & 5 & 14 & 13 & 1 & 36 \\
Nikon Z 6\_2 & -- & -- & 3 & 20 & 3 & 26 \\
Nikon Z 7 & -- & 4 & 2 & -- & 3 & 9 \\
Nikon Z 7\_2 & -- & -- & 4 & 5 & 11 & 20 \\
Nikon Z 8 & -- & -- & -- & 6 & 14 & 20 \\
Nikon Z 9 & -- & -- & 5 & 9 & 14 & 28 \\
Nikon Z f & -- & -- & -- & -- & 6 & 6 \\
Nikon Z fc & -- & -- & -- & -- & 7 & 7 \\
\addlinespace[1.5pt]
Nikon Z50\_2 & -- & -- & -- & -- & 1 & 1 \\
Nikon Z6\_3 & -- & -- & -- & 5 & 8 & 13 \\
Olympus E-3 & -- & 1 & -- & -- & -- & 1 \\
Olympus E-5 & -- & 1 & 1 & -- & -- & 2 \\
Olympus E-M1 & 4 & 3 & -- & 2 & 1 & 10 \\
Olympus E-M10 & 1 & 5 & -- & -- & -- & 6 \\
Olympus E-M10 Mark III & -- & 1 & -- & -- & -- & 1 \\
Olympus E-M10MarkII & -- & -- & 1 & 6 & -- & 7 \\
Olympus E-M1MarkII & 5 & 7 & 1 & 2 & 3 & 18 \\
Olympus E-M1MarkIII & -- & 1 & 1 & -- & -- & 2 \\
\addlinespace[1.5pt]
Olympus E-M5 & 1 & -- & -- & -- & -- & 1 \\
\bottomrule
\end{tabular*}
\end{minipage}
\end{appendixdisplay}
\clearpage
\begin{appendixdisplay}{table}
\ContinuedFloat
\caption{Photographs by EXIF make and model (4/5). Some labels are abbreviated, but distinct EXIF pairs remain separate. Columns 18, 20, 22, 24 and 25 denote upload years 2018, 2020, 2022, 2024 and 2025. A dash means zero. Read down each panel.}
\footnotesize\setlength{\tabcolsep}{1.1pt}
\renewcommand{\arraystretch}{0.965}
\begin{minipage}[t]{.485\linewidth}
\begin{tabular*}{\linewidth}[t]{@{\extracolsep{\fill}}lrrrrrr@{}}
\toprule
EXIF device & 18 & 20 & 22 & 24 & 25 & All \\
\midrule
Olympus E-M5MarkII & 8 & 3 & -- & -- & -- & 11 \\
Olympus E-P2 & 2 & -- & -- & -- & -- & 2 \\
Olympus E-PL7 & 5 & -- & -- & -- & -- & 5 \\
Olympus PEN-F & -- & 1 & -- & -- & -- & 1 \\
Olympus TG-3 & 1 & -- & -- & -- & -- & 1 \\
Olympus TG-4 & 1 & 2 & -- & -- & 1 & 4 \\
Olympus TG-5 & -- & -- & -- & -- & 1 & 1 \\
Olympus TG-6 & -- & 1 & 4 & -- & 1 & 6 \\
Olympus TG-860 & 11 & -- & -- & -- & -- & 11 \\
OM Digital OM-1 & -- & -- & 2 & 12 & -- & 14 \\
\addlinespace[1.5pt]
OM Digital OM-1MarkII & -- & -- & -- & -- & 2 & 2 \\
OnePlus 10T 5G & -- & -- & -- & -- & 1 & 1 \\
OnePlus A3000 & 1 & -- & -- & -- & -- & 1 \\
OnePlus A6003 & -- & 2 & -- & -- & -- & 2 \\
OPPO Reno5 Lite & -- & -- & 1 & -- & -- & 1 \\
Panasonic DC-FZ85 & -- & 1 & -- & -- & -- & 1 \\
Panasonic DC-G9 & 4 & 3 & 1 & -- & -- & 8 \\
Panasonic DC-GH5 & 2 & -- & -- & -- & 1 & 3 \\
Panasonic DC-S5M2 & -- & -- & -- & 5 & 5 & 10 \\
Panasonic DC-S9 & -- & -- & -- & 7 & 1 & 8 \\
\addlinespace[1.5pt]
Panasonic DC-TZ200 & 1 & -- & -- & -- & -- & 1 \\
Panasonic DC-TZ90 & -- & 2 & -- & -- & -- & 2 \\
Panasonic DC-TZ95D & -- & -- & -- & -- & 3 & 3 \\
Panasonic DC-ZS200 & -- & -- & 1 & -- & -- & 1 \\
Panasonic DC-ZS70 & 3 & -- & -- & -- & -- & 3 \\
Panasonic DMC-FH8 & 5 & -- & -- & -- & -- & 5 \\
Panasonic DMC-FZ1000 & 1 & 1 & 1 & 1 & -- & 4 \\
Panasonic DMC-FZ18 & -- & 12 & -- & -- & -- & 12 \\
Panasonic DMC-FZ200 & 1 & 4 & -- & -- & -- & 5 \\
Panasonic DMC-FZ300 & 2 & -- & 3 & -- & 3 & 8 \\
\addlinespace[1.5pt]
Panasonic DMC-FZ330 & -- & -- & -- & -- & 1 & 1 \\
Panasonic DMC-FZ70 & -- & 1 & -- & -- & -- & 1 \\
Panasonic DMC-G5 & 1 & -- & -- & -- & -- & 1 \\
Panasonic DMC-G7 & 2 & -- & -- & -- & -- & 2 \\
Panasonic DMC-G85 & 1 & 5 & -- & -- & -- & 6 \\
Panasonic DMC-GH3 & -- & -- & -- & 2 & -- & 2 \\
Panasonic DMC-GH4 & -- & -- & 4 & -- & -- & 4 \\
Panasonic DMC-GM1 & -- & 2 & -- & 7 & -- & 9 \\
Panasonic DMC-GX7 & 2 & 1 & -- & -- & -- & 3 \\
Panasonic DMC-GX8 & -- & 3 & -- & -- & 1 & 4 \\
\addlinespace[1.5pt]
Panasonic DMC-GX85 & 4 & 3 & -- & -- & 1 & 8 \\
Panasonic DMC-LF1 & -- & 1 & -- & -- & -- & 1 \\
Panasonic DMC-LX10 & -- & 1 & -- & -- & -- & 1 \\
Panasonic DMC-LX100 & -- & 1 & 1 & -- & 12 & 14 \\
Panasonic DMC-LX3 & -- & -- & -- & -- & 1 & 1 \\
Panasonic DMC-LX5 & 1 & -- & -- & -- & -- & 1 \\
Panasonic DMC-LX7 & 4 & -- & -- & -- & 9 & 13 \\
Panasonic DMC-LZ2 & -- & -- & -- & -- & 6 & 6 \\
Panasonic DMC-TS30 & -- & 2 & -- & -- & -- & 2 \\
Panasonic DMC-TZ60 & -- & -- & -- & -- & 9 & 9 \\
\addlinespace[1.5pt]
Panasonic DMC-TZ80 & 1 & -- & -- & -- & 5 & 6 \\
Panasonic DMC-ZS100 & -- & -- & 1 & 2 & 3 & 6 \\
Panasonic DMC-ZS40 & -- & -- & -- & 2 & -- & 2 \\
Panasonic DMC-ZS50 & 1 & -- & -- & -- & -- & 1 \\
PENTAX K-5 & 1 & 1 & -- & -- & -- & 2 \\
Pentax K10D & -- & -- & -- & -- & 1 & 1 \\
PENTAX K20D & 1 & -- & -- & -- & -- & 1 \\
Planet Cosmo\_Communicator & -- & 1 & -- & -- & -- & 1 \\
RaspberryPi RP\_ov5647 & 1 & -- & -- & -- & -- & 1 \\
realme 7i & -- & -- & 2 & -- & -- & 2 \\
\addlinespace[1.5pt]
realme GT Neo2 5G & -- & -- & -- & 1 & -- & 1 \\
realme XT & -- & -- & 1 & -- & -- & 1 \\
\bottomrule
\end{tabular*}
\end{minipage}\hfill%
\begin{minipage}[t]{.485\linewidth}
\begin{tabular*}{\linewidth}[t]{@{\extracolsep{\fill}}lrrrrrr@{}}
\toprule
EXIF device & 18 & 20 & 22 & 24 & 25 & All \\
\midrule
Ricoh GR & 1 & -- & -- & -- & -- & 1 \\
Ricoh GR II & 1 & -- & -- & -- & 1 & 2 \\
Ricoh GR IIIx & -- & -- & 1 & -- & 1 & 2 \\
Ricoh PENTAX K-1 & 2 & -- & 1 & -- & -- & 3 \\
Ricoh PENTAX K-3 & 8 & -- & 3 & 1 & -- & 12 \\
Ricoh PENTAX K-3 II & -- & -- & 10 & -- & -- & 10 \\
Ricoh PENTAX K-3 Mark III & -- & -- & 2 & -- & -- & 2 \\
Ricoh PENTAX K-70 & -- & 2 & 1 & -- & -- & 3 \\
Ricoh PENTAX K-S1 & -- & 1 & -- & -- & -- & 1 \\
Ricoh PENTAX KF & -- & -- & -- & -- & 1 & 1 \\
\addlinespace[1.5pt]
Ricoh PENTAX KP & -- & 1 & 1 & -- & -- & 2 \\
Ricoh WG-30W & 8 & -- & -- & -- & -- & 8 \\
Samsung Galaxy A05 & -- & -- & -- & -- & 1 & 1 \\
Samsung Galaxy A35 5G & -- & -- & -- & -- & 1 & 1 \\
Samsung Galaxy A54 5G & -- & -- & -- & 1 & 1 & 2 \\
Samsung Galaxy S23 & -- & -- & -- & 1 & -- & 1 \\
Samsung Galaxy S23 Ultra & -- & -- & -- & 3 & 2 & 5 \\
Samsung Galaxy S23+ & -- & -- & -- & -- & 1 & 1 \\
Samsung Galaxy S24 & -- & -- & -- & -- & 2 & 2 \\
Samsung Galaxy S24 FE & -- & -- & -- & -- & 2 & 2 \\
\addlinespace[1.5pt]
Samsung Galaxy S24 Ultra & -- & -- & -- & 2 & 1 & 3 \\
Samsung Galaxy S25 Ultra & -- & -- & -- & -- & 1 & 1 \\
Samsung Galaxy S25+ & -- & -- & -- & -- & 5 & 5 \\
Samsung GX10 & -- & -- & -- & -- & 1 & 1 \\
SAMSUNG NX mini & 2 & -- & -- & -- & -- & 2 \\
Samsung SAMSUNG-SM-G930A & 1 & -- & -- & -- & -- & 1 \\
Samsung SM-A035M & -- & -- & -- & 3 & -- & 3 \\
Samsung SM-A102U & -- & 1 & -- & -- & -- & 1 \\
Samsung SM-A125F & -- & -- & 1 & -- & 1 & 2 \\
Samsung SM-A135U & -- & -- & -- & 1 & -- & 1 \\
\addlinespace[1.5pt]
Samsung SM-A217F & -- & -- & -- & -- & 1 & 1 \\
Samsung SM-A236B & -- & -- & -- & -- & 3 & 3 \\
Samsung SM-A307GT & -- & -- & -- & 1 & -- & 1 \\
Samsung SM-A320FL & 1 & -- & -- & -- & -- & 1 \\
Samsung SM-A326U & -- & -- & -- & -- & 1 & 1 \\
Samsung SM-A405FN & -- & -- & 1 & -- & -- & 1 \\
Samsung SM-A426U & -- & -- & -- & 3 & -- & 3 \\
Samsung SM-A505G & -- & -- & 1 & -- & -- & 1 \\
Samsung SM-A505W & -- & 1 & -- & -- & -- & 1 \\
Samsung SM-A510F & 5 & -- & -- & -- & -- & 5 \\
\addlinespace[1.5pt]
Samsung SM-A520F & -- & 1 & -- & -- & -- & 1 \\
Samsung SM-A526U & -- & -- & -- & 2 & -- & 2 \\
Samsung SM-A536B & -- & -- & -- & -- & 1 & 1 \\
Samsung SM-A705MN & -- & 1 & -- & -- & -- & 1 \\
Samsung SM-A720F & 1 & -- & -- & -- & -- & 1 \\
Samsung SM-A750FN & -- & -- & -- & -- & 1 & 1 \\
Samsung SM-G530W & 1 & -- & -- & -- & -- & 1 \\
Samsung SM-G610F & -- & 1 & -- & -- & -- & 1 \\
Samsung SM-G610M & 1 & -- & -- & -- & -- & 1 \\
Samsung SM-G781U & -- & -- & 1 & -- & -- & 1 \\
\addlinespace[1.5pt]
Samsung SM-G892U & 3 & -- & -- & -- & -- & 3 \\
Samsung SM-G903W & 2 & -- & -- & -- & -- & 2 \\
Samsung SM-G925F & 1 & -- & -- & -- & -- & 1 \\
Samsung SM-G930F & 5 & -- & -- & -- & -- & 5 \\
Samsung SM-G930P & 1 & -- & -- & -- & -- & 1 \\
Samsung SM-G930T & 1 & 1 & -- & -- & -- & 2 \\
Samsung SM-G930V & 1 & -- & -- & -- & -- & 1 \\
Samsung SM-G935F & 1 & 1 & -- & -- & -- & 2 \\
Samsung SM-G950F & -- & 1 & -- & -- & -- & 1 \\
Samsung SM-G950U & -- & 3 & 2 & -- & -- & 5 \\
\addlinespace[1.5pt]
Samsung SM-G955F & 2 & -- & -- & -- & -- & 2 \\
\bottomrule
\end{tabular*}
\end{minipage}
\end{appendixdisplay}
\clearpage
\begin{appendixdisplay}{table}
\ContinuedFloat
\caption{Photographs by EXIF make and model (5/5). Some labels are abbreviated, but distinct EXIF pairs remain separate. Columns 18, 20, 22, 24 and 25 denote upload years 2018, 2020, 2022, 2024 and 2025. A dash means zero. Read down each panel.}
\footnotesize\setlength{\tabcolsep}{1.1pt}
\renewcommand{\arraystretch}{0.965}
\begin{minipage}[t]{.485\linewidth}
\begin{tabular*}{\linewidth}[t]{@{\extracolsep{\fill}}lrrrrrr@{}}
\toprule
EXIF device & 18 & 20 & 22 & 24 & 25 & All \\
\midrule
Samsung SM-G955U & 2 & -- & -- & -- & -- & 2 \\
Samsung SM-G960F & 1 & -- & -- & -- & -- & 1 \\
Samsung SM-G960U & 10 & 2 & -- & -- & 1 & 13 \\
Samsung SM-G960W & -- & 1 & -- & -- & -- & 1 \\
Samsung SM-G9650 & 1 & -- & -- & -- & -- & 1 \\
Samsung SM-G965F & -- & 2 & -- & -- & 1 & 3 \\
Samsung SM-G965U & 2 & 6 & -- & -- & -- & 8 \\
Samsung SM-G970U1 & -- & 2 & -- & -- & -- & 2 \\
Samsung SM-G970W & -- & 1 & -- & -- & -- & 1 \\
Samsung SM-G973F & -- & 1 & -- & -- & -- & 1 \\
\addlinespace[1.5pt]
Samsung SM-G973U & -- & 10 & 4 & -- & -- & 14 \\
Samsung SM-G973W & -- & 1 & 2 & -- & -- & 3 \\
Samsung SM-G975U & -- & 2 & -- & -- & -- & 2 \\
Samsung SM-G977N & -- & 1 & -- & -- & -- & 1 \\
Samsung SM-G981B & -- & -- & 1 & -- & -- & 1 \\
Samsung SM-G986U & -- & 1 & -- & -- & -- & 1 \\
Samsung SM-G986U1 & -- & -- & 1 & -- & -- & 1 \\
Samsung SM-G988U & -- & 1 & -- & -- & -- & 1 \\
Samsung SM-G991U & -- & -- & 1 & -- & -- & 1 \\
Samsung SM-G996B & -- & -- & -- & 2 & -- & 2 \\
\addlinespace[1.5pt]
Samsung SM-G998B & -- & -- & 1 & -- & -- & 1 \\
Samsung SM-J327V & 1 & -- & -- & -- & -- & 1 \\
Samsung SM-J700T & 2 & -- & -- & -- & -- & 2 \\
Samsung SM-J737V & -- & -- & 4 & -- & -- & 4 \\
Samsung SM-N950F & 1 & -- & -- & -- & -- & 1 \\
Samsung SM-N950N & 1 & -- & -- & -- & -- & 1 \\
Samsung SM-N950U & 1 & -- & -- & -- & -- & 1 \\
Samsung SM-N9600 & -- & -- & 1 & -- & -- & 1 \\
Samsung SM-N960U & 2 & -- & 2 & -- & -- & 4 \\
Samsung SM-N975U & -- & 3 & 1 & -- & -- & 4 \\
\addlinespace[1.5pt]
Samsung SM-N981U1 & -- & -- & 1 & -- & -- & 1 \\
Samsung SM-N986B & -- & 1 & -- & -- & -- & 1 \\
Samsung SM-N986U & -- & 1 & 1 & -- & -- & 2 \\
Samsung SM-N986U1 & -- & 1 & -- & -- & -- & 1 \\
Samsung SM-S320VL & 1 & -- & -- & -- & -- & 1 \\
Samsung SM-S901B & -- & -- & 1 & -- & -- & 1 \\
Samsung SM-S908B & -- & -- & 15 & -- & -- & 15 \\
Samsung SM-S908E & -- & -- & -- & 1 & -- & 1 \\
Samsung SM-S908U & -- & -- & 2 & 1 & -- & 3 \\
Samsung SM-S908U1 & -- & -- & 1 & -- & -- & 1 \\
\addlinespace[1.5pt]
SAMSUNG SM-T320 & 1 & -- & -- & -- & -- & 1 \\
SIGMA sd Quattro & -- & 1 & -- & -- & -- & 1 \\
Sony DSC-H1 & -- & -- & 1 & -- & -- & 1 \\
Sony DSC-H3 & -- & 2 & -- & -- & -- & 2 \\
Sony DSC-H400 & -- & -- & -- & -- & 2 & 2 \\
Sony DSC-HX300 & 2 & -- & -- & -- & -- & 2 \\
Sony DSC-HX350 & -- & 2 & 4 & -- & -- & 6 \\
Sony DSC-HX400V & 1 & 2 & 1 & -- & -- & 4 \\
Sony DSC-HX50 & 2 & -- & -- & -- & -- & 2 \\
Sony DSC-HX60 & -- & 1 & -- & -- & -- & 1 \\
\addlinespace[1.5pt]
Sony DSC-HX80 & -- & -- & 1 & 1 & -- & 2 \\
Sony DSC-HX90V & 1 & 1 & -- & -- & -- & 2 \\
Sony DSC-HX9V & 1 & 1 & -- & -- & -- & 2 \\
Sony DSC-P100 & -- & -- & -- & -- & 1 & 1 \\
Sony DSC-RX100 & 2 & 1 & 1 & -- & 1 & 5 \\
Sony DSC-RX100M2 & 1 & -- & -- & -- & -- & 1 \\
Sony DSC-RX100M3 & 1 & -- & -- & -- & 3 & 4 \\
Sony DSC-RX100M4 & 1 & -- & -- & -- & -- & 1 \\
Sony DSC-RX100M5A & -- & 2 & -- & -- & -- & 2 \\
Sony DSC-RX100M6 & 2 & -- & -- & -- & -- & 2 \\
\addlinespace[1.5pt]
Sony DSC-RX100M7 & -- & -- & -- & 1 & 4 & 5 \\
Sony DSC-RX10M3 & 2 & -- & -- & -- & -- & 2 \\
\bottomrule
\end{tabular*}
\end{minipage}\hfill%
\begin{minipage}[t]{.485\linewidth}
\begin{tabular*}{\linewidth}[t]{@{\extracolsep{\fill}}lrrrrrr@{}}
\toprule
EXIF device & 18 & 20 & 22 & 24 & 25 & All \\
\midrule
Sony DSC-RX10M4 & 2 & 3 & 4 & 15 & -- & 24 \\
Sony DSC-RX1RM3 & -- & -- & -- & -- & 1 & 1 \\
Sony DSC-W810 & 1 & -- & -- & -- & -- & 1 \\
Sony DSC-W830 & 2 & -- & -- & -- & -- & 2 \\
Sony DSC-WX350 & -- & 2 & 1 & 1 & -- & 4 \\
Sony DSLR-A100 & -- & -- & -- & -- & 1 & 1 \\
Sony DSLR-A380 & -- & 1 & -- & -- & -- & 1 \\
Sony DSLR-A850 & -- & 1 & -- & -- & -- & 1 \\
Sony DSLR-A900 & -- & -- & -- & 2 & -- & 2 \\
Sony E5823 & 1 & -- & -- & -- & -- & 1 \\
\addlinespace[1.5pt]
Sony H9493 & -- & 1 & -- & -- & -- & 1 \\
Sony ILCA-68 & -- & 1 & -- & -- & 4 & 5 \\
Sony ILCA-77M2 & 6 & -- & -- & -- & 1 & 7 \\
Sony ILCA-99M2 & 1 & -- & -- & -- & -- & 1 \\
Sony ILCE-1 & -- & -- & 8 & 2 & 6 & 16 \\
Sony ILCE-1M2 & -- & -- & -- & -- & 3 & 3 \\
Sony ILCE-3000 & 2 & -- & -- & -- & -- & 2 \\
Sony ILCE-6000 & 8 & 5 & 9 & 6 & 3 & 31 \\
Sony ILCE-6100 & -- & -- & -- & 8 & 10 & 18 \\
Sony ILCE-6300 & 2 & -- & -- & -- & -- & 2 \\
\addlinespace[1.5pt]
Sony ILCE-6400 & -- & -- & 9 & 9 & 3 & 21 \\
Sony ILCE-6500 & 6 & 1 & 2 & -- & -- & 9 \\
Sony ILCE-6600 & -- & 1 & 2 & -- & -- & 3 \\
Sony ILCE-6700 & -- & -- & -- & -- & 2 & 2 \\
Sony ILCE-7 & 2 & -- & -- & -- & -- & 2 \\
Sony ILCE-7C & -- & -- & 2 & 3 & -- & 5 \\
Sony ILCE-7CM2 & -- & -- & -- & 1 & 3 & 4 \\
Sony ILCE-7M2 & 6 & 4 & 2 & 1 & -- & 13 \\
Sony ILCE-7M3 & 3 & 17 & 27 & 25 & 23 & 95 \\
Sony ILCE-7M4 & -- & -- & 3 & 34 & 34 & 71 \\
\addlinespace[1.5pt]
Sony ILCE-7R & -- & -- & -- & -- & 1 & 1 \\
Sony ILCE-7RM2 & 2 & 6 & -- & -- & -- & 8 \\
Sony ILCE-7RM3 & 11 & 4 & 12 & 13 & 3 & 43 \\
Sony ILCE-7RM3A & -- & -- & 1 & 3 & 2 & 6 \\
Sony ILCE-7RM4 & -- & 2 & 2 & -- & -- & 4 \\
Sony ILCE-7RM4A & -- & -- & 3 & -- & 7 & 10 \\
Sony ILCE-7RM5 & -- & -- & -- & 2 & 5 & 7 \\
Sony ILCE-7SM2 & -- & -- & 4 & -- & -- & 4 \\
Sony ILCE-7SM3 & -- & -- & 1 & -- & -- & 1 \\
Sony ILCE-9 & 2 & 3 & 9 & 2 & 1 & 17 \\
\addlinespace[1.5pt]
Sony ILCE-9M2 & -- & 1 & 1 & 1 & 3 & 6 \\
Sony ILCE-9M3 & -- & -- & -- & 1 & 3 & 4 \\
Sony ILME-FX3 & -- & -- & 1 & -- & -- & 1 \\
Sony NEX-7 & 1 & -- & -- & -- & -- & 1 \\
Sony SLT-A55V & 1 & -- & -- & -- & -- & 1 \\
Sony SLT-A58 & 1 & -- & 1 & -- & -- & 2 \\
Sony SLT-A65V & 1 & 1 & 1 & -- & 1 & 4 \\
Sony SO-51A & -- & 1 & -- & -- & -- & 1 \\
Sony ZV-1F & -- & -- & -- & -- & 5 & 5 \\
Sony ZV-E10 & -- & -- & -- & -- & 1 & 1 \\
\addlinespace[1.5pt]
Sony ZV-E10M2 & -- & -- & -- & 5 & -- & 5 \\
T-Mobile TMRV075G & -- & -- & -- & 1 & -- & 1 \\
Xiaomi 14T Pro & -- & -- & -- & -- & 2 & 2 \\
Xiaomi 2109119DG & -- & -- & -- & 5 & -- & 5 \\
Xiaomi 22011119UY & -- & -- & -- & 4 & -- & 4 \\
Xiaomi M2003J15SC & -- & -- & 3 & -- & -- & 3 \\
Xiaomi M2006C3LG & -- & -- & 1 & -- & -- & 1 \\
Xiaomi M2101K7BG & -- & -- & 1 & -- & -- & 1 \\
Xiaomi M2103K19PG & -- & -- & 1 & -- & -- & 1 \\
Xiaomi MI 9 & -- & 3 & -- & -- & -- & 3 \\
\addlinespace[1.5pt]
ZTE Blade A30 & -- & -- & -- & 2 & -- & 2 \\
\bottomrule
\end{tabular*}
\end{minipage}
\end{appendixdisplay}

\clearpage
\section{JPEG encoding controls}
\label{app:followup-jpeg}

\subsection{Crossed real-photo re-encoding and reconstruction alignment}

\begin{appendixdisplay}{table}
\caption{The $2\times2$ encoding intervention on FutureBench-Eval. \emph{Raw} uses PNGs for both classes; \emph{Fake only} switches reconstructions to source-profile Aligned JPEGs; \emph{Real only} re-encodes photographs at QF75; \emph{Both} applies both switches. Scores are macro averages over six VAEs in percent.}
\label{tab:encoding-2x2}
\small
\setlength{\tabcolsep}{2.2pt}
\begin{tabular*}{\textwidth}{@{\extracolsep{\fill}}lcccccccc@{}}
\toprule
& \multicolumn{4}{c}{B.Acc} & \multicolumn{4}{c}{AUROC} \\
\cmidrule(lr){2-5}\cmidrule(l){6-9}
Method & Raw & Fake only & Real only & Both & Raw & Fake only & Real only & Both \\
\midrule
DEAR-c & 86.64 & 68.58 & 85.38 & 67.32 & 95.54 & 87.46 & 91.32 & 75.80 \\
DDA & 72.58 & 63.52 & 73.70 & 64.64 & 84.65 & 76.09 & 86.51 & 78.22 \\
B-Free & 58.67 & 58.18 & 58.47 & 57.98 & 71.35 & 72.05 & 69.56 & 70.26 \\
DRCT & 58.62 & 54.47 & 78.54 & 74.40 & 63.45 & 57.16 & 86.33 & 81.64 \\
\bottomrule
\end{tabular*}
\end{appendixdisplay}

\begin{appendixdisplay}{table}
\caption{Four-detector means for the $2\times2$ encoding intervention on FutureBench-Eval. Each cell reports B.Acc / AUROC (\%), averaged equally across the four detectors after macro-averaging over the six VAEs.}
\label{tab:encoding-2x2-mean}
\small
\begin{tabular}{lcc}
\toprule
& \multicolumn{2}{c}{Reconstruction encoding} \\
\cmidrule(lr){2-3}
Real-photo encoding & Raw PNG & Aligned JPEG \\
\midrule
Raw PNG & 69.13 / 78.75 & 61.19 / 73.19 \\
QF75 JPEG & 74.02 / 83.43 & 66.08 / 76.48 \\
\bottomrule
\end{tabular}
\end{appendixdisplay}

We hold the 5,000 source photographs, six sets of reconstructions, checkpoints, preprocessing, and 0.5 thresholds fixed. Independently for each class, we choose between two stored representations. Real images use the Raw PNG (decoded from the source JPEG) or a QF75, 4:4:4 JPEG encoded from that PNG. Reconstructions use the original Raw PNG or the released Aligned JPEG, which matches the source photograph's quantization and sampling profile. Unlike the main Aligned view, the reconstruction-only condition retains Raw PNG photographs rather than the original JPEG files. Because each detector scores images independently, the mixed cells combine verified per-image scores for the chosen representations without rescoring. We recompute AUROC from the mixed class rankings, then macro-average over the six VAEs.

Table~\ref{tab:encoding-2x2} reports the resulting four cells for DEAR-c, DDA, B-Free, and DRCT (CLIP-L/14). Table~\ref{tab:encoding-2x2-mean} averages the four detectors within each cell. The mean synthetic-class score for reconstructions falls under alignment for each detector. Re-encoding real photos alone raises DRCT's B.Acc by 19.93~pp, whereas reconstruction alignment alone lowers it by 4.15~pp. These interventions show sensitivity to the tested encodings; they do not distinguish the loss of genuine reconstruction traces from reduced reliance on label-correlated JPEG cues.

\subsection{Sensitivity to JPEG quality}

\begin{appendixdisplay}{table}
\caption{Balanced accuracy (\%) in the JPEG quality sweep. Raw is the no-re-encoding baseline using the stored PNGs for both classes. Each QF applies to both classes.}
\label{tab:jpeg-qf-sweep}
\small
\begin{tabular}{lcccccc}
\toprule
Method & Raw & QF95 & QF85 & QF75 & QF60 & QF50 \\
\midrule
DEAR-c & 86.64 & 72.89 & 67.28 & 65.65 & 64.46 & 62.84 \\
DDA & 72.58 & 70.15 & 61.62 & 58.32 & 55.74 & 55.00 \\
B-Free & 58.67 & 59.27 & 57.01 & 55.50 & 54.20 & 53.96 \\
DRCT & 58.62 & 60.35 & 57.72 & 54.51 & 52.43 & 51.13 \\
\bottomrule
\end{tabular}
\end{appendixdisplay}

We re-encode both classes with IJG libjpeg at fixed 4:4:4 sampling and five quality factors: QF95, QF85, QF75, QF60, and QF50. The four detectors, checkpoints, thresholds, and photo IDs are the same as in the $2\times2$ experiment. This sweep does not use source-profile Aligned reconstructions.

Table~\ref{tab:jpeg-qf-sweep} reports the B.Acc values plotted in Figure~\ref{fig:jpeg-qf-sweep}.

\subsection{Additional fixed-quality crossed controls}

\begin{appendixdisplay}{table}
\caption{JPEG re-encoding by class. For each quality factor (QF), Raw re-encodes neither class, Synth. re-encodes only reconstructions, Real re-encodes only photographs, and Both re-encodes both classes. Scores are macro averages over six VAEs in percent.}
\label{tab:followup-jpeg}
\small
\renewcommand{\arraystretch}{0.95}
\setlength{\tabcolsep}{2.2pt}
\begin{tabular*}{\textwidth}{@{\extracolsep{\fill}}lccccccccc@{}}
\toprule
& & \multicolumn{4}{c}{B.Acc} & \multicolumn{4}{c}{AUROC} \\
\cmidrule(lr){3-6}\cmidrule(lr){7-10}
Method & QF & Raw & Synth. & Real & Both & Raw & Synth. & Real & Both \\
\midrule
DRCT & 95 & 58.62 & 58.31 & 60.66 & 60.35 & 63.45 & 64.65 & 65.92 & 66.95 \\
 & 85 & 58.62 & 49.32 & 67.02 & 57.72 & 63.45 & 49.64 & 73.69 & 60.91 \\
 & 75 & 58.62 & 34.58 & 78.54 & 54.51 & 63.45 & 29.59 & 86.33 & 57.47 \\
 & 60 & 58.62 & 31.14 & 79.90 & 52.43 & 63.45 & 24.44 & 87.57 & 54.40 \\
 & 50 & 58.62 & 29.55 & 80.20 & 51.13 & 63.45 & 22.17 & 88.21 & 52.52 \\
\addlinespace[2pt]
C2P-CLIP & 95 & 78.82 & 49.75 & 87.06 & 57.99 & 89.78 & 50.81 & 94.66 & 62.41 \\
 & 85 & 78.82 & 40.38 & 89.60 & 51.16 & 89.78 & 38.78 & 95.57 & 56.03 \\
 & 75 & 78.82 & 38.96 & 91.90 & 52.04 & 89.78 & 41.77 & 96.80 & 57.19 \\
 & 60 & 78.82 & 34.08 & 94.57 & 49.83 & 89.78 & 25.44 & 98.25 & 52.80 \\
 & 50 & 78.82 & 33.46 & 95.43 & 50.07 & 89.78 & 22.01 & 98.70 & 54.19 \\
\addlinespace[2pt]
B-Free & 95 & 58.67 & 59.24 & 58.70 & 59.27 & 71.35 & 73.61 & 71.36 & 73.62 \\
 & 85 & 58.67 & 57.12 & 58.56 & 57.01 & 71.35 & 70.65 & 70.22 & 69.49 \\
 & 75 & 58.67 & 55.70 & 58.47 & 55.50 & 71.35 & 69.15 & 69.56 & 67.18 \\
 & 60 & 58.67 & 54.93 & 57.94 & 54.20 & 71.35 & 69.73 & 65.01 & 62.71 \\
 & 50 & 58.67 & 54.40 & 58.23 & 53.96 & 71.35 & 69.62 & 65.36 & 62.87 \\
\addlinespace[2pt]
DDA & 95 & 72.58 & 69.86 & 72.87 & 70.15 & 84.65 & 82.28 & 85.30 & 83.00 \\
 & 85 & 72.58 & 60.54 & 73.66 & 61.62 & 84.65 & 72.28 & 87.24 & 75.96 \\
 & 75 & 72.58 & 57.20 & 73.70 & 58.32 & 84.65 & 68.91 & 86.51 & 71.11 \\
 & 60 & 72.58 & 55.18 & 73.14 & 55.74 & 84.65 & 68.81 & 83.97 & 66.23 \\
 & 50 & 72.58 & 54.42 & 73.17 & 55.00 & 84.65 & 68.69 & 83.47 & 64.87 \\
\addlinespace[2pt]
DEAR-c & 95 & 86.64 & 72.81 & 86.72 & 72.89 & 95.54 & 90.08 & 95.72 & 90.49 \\
 & 85 & 86.64 & 67.04 & 86.88 & 67.28 & 95.54 & 87.89 & 95.76 & 88.37 \\
 & 75 & 86.64 & 66.91 & 85.38 & 65.65 & 95.54 & 90.20 & 91.32 & 79.24 \\
 & 60 & 86.64 & 66.84 & 84.26 & 64.46 & 95.54 & 91.58 & 89.37 & 76.39 \\
 & 50 & 86.64 & 66.93 & 82.56 & 62.84 & 95.54 & 92.30 & 87.88 & 73.61 \\
\addlinespace[2pt]
ForensicConcept & 95 & 66.54 & 65.06 & 67.22 & 65.74 & 72.29 & 70.31 & 73.12 & 71.15 \\
 & 85 & 66.54 & 62.88 & 69.94 & 66.28 & 72.29 & 67.08 & 76.50 & 71.69 \\
 & 75 & 66.54 & 62.34 & 65.47 & 61.27 & 72.29 & 66.22 & 70.76 & 64.55 \\
 & 60 & 66.54 & 59.79 & 65.72 & 58.97 & 72.29 & 62.75 & 71.48 & 61.81 \\
 & 50 & 66.54 & 57.69 & 65.70 & 56.85 & 72.29 & 60.07 & 71.50 & 59.17 \\
\bottomrule
\end{tabular*}
\end{appendixdisplay}

To separate the effects on the two classes, we vary independently whether the photographs and the reconstructions are re-encoded from their Raw PNGs with IJG libjpeg at QF95, QF85, QF75, QF60, or QF50 and fixed 4:4:4 sampling. Unlike Aligned, this intervention uses a fixed JPEG profile rather than a per-photograph profile. For each detector and quality level, we combine the unchanged and re-encoded per-image scores by class; this is equivalent to scoring the mixed cohort because the detector scores each image independently. No checkpoint, detector transform, or threshold is adjusted. Each cell uses the same 5,000 photos and six matched sets of reconstructions. At the fixed threshold, balanced accuracy is additive in the two recalls, whereas mixed-cell AUROC compares the new cross-class rankings. This design quantifies pipeline sensitivity but does not certify the cues or compression histories seen during training.

Table~\ref{tab:followup-jpeg} reports all six detectors: DEAR-c, DDA, B-Free, DRCT, C2P-CLIP, and ForensicConcept. Paired intervals use 20,000 bootstrap resamples of the 510 photographer clusters. At QF75, for instance, DRCT's B.Acc changes by $+19.93$~pp (95\% CI $[18.85,21.02]$) when only photos are re-encoded and by $-24.04$~pp (CI $[-24.74,-23.34]$) when only reconstructions are re-encoded. Re-encoding both changes it by $-4.11$~pp (CI $[-5.05,-3.17]$). The small net change thus reflects large, offsetting class effects. For DEAR-c, DDA, B-Free, and DRCT, two additional controls match either source quantization tables at fixed 4:4:4 sampling or source component sampling at fixed QF90. Both leave the original real JPEG bytes unchanged. Relative to Aligned, matching quantization tables alone changes B.Acc by $-0.03$, $+0.52$, $+0.09$, and $-1.70$~pp, respectively. Matching component sampling alone changes it by $+0.30$, $+0.42$, $+0.16$, and $+0.43$~pp, respectively.

\section{Text-to-Image Protocols and Detailed Results}
\label{app:t2i-details}

\subsection{Closed-Source T2I Models}
\label{sec:t2i-closed}

We use 1,000 Eval photographs from 232 photographers to evaluate GPT-Image-2.6 Sunburst and Nano-Banana-3. For each photograph, Codex writes and reviews a visual description. Both APIs receive the same description and size information, but neither receives reference pixels. We replace eight source IDs because the output pairs are incomplete. We do so before scoring, without consulting detector results. Each system contributes one output per photograph, for 2,000 generated images in total.

\begin{appendixdisplay}{table}
\centering
\caption{Balanced accuracy (B.Acc, \%) across 14 detector configurations for GPT-Image-2.6 Sunburst and Nano-Banana-3 text-to-image outputs versus their 1,000 shared Flickr source photos, at a fixed threshold of 0.5. Raw uses PNG; Aligned JPEG-encodes generated images with the paired photo's quantization tables and chroma sampling.}
\label{tab:closed-source}
\small
\setlength{\tabcolsep}{2pt}
\begin{tabular*}{\linewidth}{@{\extracolsep{\fill}}lcccc@{}}
\toprule
& \multicolumn{2}{c}{GPT-Image-2.6} & \multicolumn{2}{c}{Nano-Banana-3} \\
\cmidrule(lr){2-3}\cmidrule(lr){4-5}
Method & Raw & Aligned & Raw & Aligned \\
\midrule
FatFormer & 52.10 & 48.35 & 51.95 & 49.25 \\
DRCT & 58.60 & 52.95 & 64.50 & 58.30 \\
C2P-CLIP & 81.25 & 48.00 & 79.60 & 52.35 \\
AIDE & 54.55 & 49.75 & 52.25 & 49.75 \\
AlignedForensics & 61.85 & 55.15 & 82.55 & 71.90 \\
B-Free & 61.00 & 65.75 & 73.65 & 68.85 \\
Corvi+ & 99.65 & 96.45 & 99.05 & 95.10 \\
Rajan+ & 56.25 & 54.15 & 91.70 & 80.50 \\
DDA & 92.10 & 78.95 & 87.70 & 71.30 \\
GAPL & 89.45 & 77.10 & 64.20 & 59.20 \\
DEAR-c & 99.10 & 97.65 & 98.40 & 95.90 \\
DEAR-r & 99.20 & 82.75 & 96.85 & 88.35 \\
ForensicConcept & 80.10 & 70.30 & 73.60 & 68.95 \\
PROBE & 92.95 & 94.30 & 77.40 & 71.35 \\
\midrule
\textbf{Mean} & 77.01 & 69.40 & 78.10 & 70.08 \\
\bottomrule
\end{tabular*}
\end{appendixdisplay}

\paragraph{Generation settings.}
For Sunburst, we use medium complexity and quality and adjust the requested width and height to multiples of 16. For Nano-Banana-3, we specify the source dimensions in the prompt and use the closest supported aspect ratio at the 2K setting. We retain native output dimensions, which can differ from the source dimensions, and verify JPEG alignment across 19 source profiles.

\paragraph{Detection results.}
Mean B.Acc falls from 77.01\% to 69.40\% for Sunburst and from 78.10\% to 70.08\% for Nano-Banana-3 (Table~\ref{tab:closed-source}). Alignment lowers B.Acc for 12 of 14 configurations on Sunburst and all 14 on Nano-Banana-3. The detectors miss more synthetic images. Mean synthetic recall falls from 67.06\% to 51.84\% for Sunburst and from 69.24\% to 53.19\% for Nano-Banana-3, while mean real recall stays at 86.96\% in both views.

\subsection{Open-Weight Models and the MiniMax-H3 API}
\label{sec:t2i-open}

This study evaluates six open-weight models run locally and includes MiniMax-H3 as an API comparison. We use 1,000 Eval photographs from 379 photographers. The local models each generate one image per description, yielding 6,000 outputs. The API provides 1,000 text-only outputs for comparison with reconstructions from the released MiniMax VAE.

\paragraph{Source photographs.}
The sample includes 200 photographs from an earlier MiniMax-H3 pilot, one per photographer. We sample 800 more without replacement from the other eligible Eval photographs. Eligibility checks cover image dimensions, caption availability, and generation success, not detector scores.

\paragraph{Generation settings.}
A frozen Qwen3.5-9B model writes an English description of each source photograph. The generators receive text but no reference pixels. The six local systems (FLUX.1-dev, FLUX.2-dev, Qwen-Image-2.1, SD3.5-Large, Ming-Image-0.2-Design, and FLUX-3 Image Klein) generate images at about one megapixel, following the source aspect ratio with dimensions rounded to multiples of 32. FLUX-3 uses its supplied prompt upsampler. We request the source dimensions from the MiniMax-H3 text-only API. For one retained pilot photograph, the local prompt differs in wording from the archived MiniMax-H3 prompt. We keep one output per system and photograph.

For RGBA outputs we use the RGB channels without compositing, consistent with the detectors' RGB conversion. Each generator contributes equally to the mean for its group.

\begin{appendixdisplay}{table}
\centering
\caption{Balanced accuracy (\%) in the Raw view for six locally run open-weight models and one API comparison (MiniMax). Each generator contributes 1,000 outputs scored against the same 1,000 photographs. The last column averages all seven systems.}
\label{tab:t2i-Raw-extended}
\small
\setlength{\tabcolsep}{3pt}
\begin{tabular*}{\linewidth}{@{\extracolsep{\fill}}lcccccccc@{}}
\toprule
Detector & FLUX.1 & FLUX.2 & Qwen2.1 & SD3.5 & Ming & FLUX-3 & MiniMax & Mean \\
\midrule
FatFormer & 48.05 & 48.50 & 53.80 & 51.90 & 48.10 & 48.70 & 47.20 & 49.46 \\
DRCT & 57.90 & 41.70 & 64.75 & 56.60 & 62.55 & 41.10 & 58.95 & 54.79 \\
C2P-CLIP & 81.10 & 81.90 & 82.25 & 81.90 & 82.25 & 82.25 & 80.65 & 81.76 \\
AIDE & 87.35 & 83.25 & 84.65 & 92.55 & 87.55 & 89.60 & 87.35 & 87.47 \\
AlignedForensics & 61.80 & 62.25 & 57.90 & 96.75 & 97.15 & 56.15 & 50.15 & 68.88 \\
B-Free & 56.60 & 57.00 & 61.05 & 95.00 & 60.85 & 60.85 & 71.00 & 66.05 \\
Corvi+ & 96.60 & 95.05 & 99.65 & 99.80 & 99.80 & 99.50 & 75.65 & 95.15 \\
Rajan+ & 55.80 & 54.90 & 58.10 & 94.85 & 97.40 & 55.85 & 50.50 & 66.77 \\
DDA & 89.45 & 84.55 & 90.50 & 96.25 & 91.65 & 91.65 & 80.45 & 89.21 \\
GAPL & 87.75 & 82.25 & 89.10 & 91.00 & 89.35 & 86.85 & 87.70 & 87.71 \\
DEAR-c & 98.85 & 98.85 & 99.20 & 99.20 & 99.20 & 99.05 & 72.40 & 95.25 \\
DEAR-r & 95.00 & 95.40 & 97.30 & 99.65 & 99.70 & 96.55 & 61.10 & 92.10 \\
ForensicConcept & 76.90 & 71.75 & 80.30 & 81.15 & 80.60 & 73.85 & 76.40 & 77.28 \\
PROBE & 58.25 & 62.15 & 71.70 & 98.55 & 86.30 & 91.65 & 88.40 & 79.57 \\
\midrule
Mean & 75.10 & 72.82 & 77.88 & 88.22 & 84.46 & 76.69 & 70.56 & 77.96 \\
\bottomrule
\end{tabular*}
\end{appendixdisplay}

\begin{appendixdisplay}{table}
\centering
\caption{Balanced accuracy (\%) in the Aligned view for six locally run open-weight models and one API comparison (MiniMax). Each generator contributes 1,000 outputs scored against the same 1,000 photographs. The last column averages all seven systems.}
\label{tab:t2i-Aligned-extended}
\small
\setlength{\tabcolsep}{3pt}
\begin{tabular*}{\linewidth}{@{\extracolsep{\fill}}lcccccccc@{}}
\toprule
Detector & FLUX.1 & FLUX.2 & Qwen2.1 & SD3.5 & Ming & FLUX-3 & MiniMax & Mean \\
\midrule
FatFormer & 45.45 & 45.65 & 47.50 & 46.80 & 45.70 & 45.85 & 45.80 & 46.11 \\
DRCT & 54.20 & 42.35 & 57.90 & 49.25 & 58.00 & 34.40 & 51.65 & 49.68 \\
C2P-CLIP & 47.25 & 45.40 & 45.80 & 44.30 & 58.50 & 41.00 & 46.90 & 47.02 \\
AIDE & 56.15 & 51.70 & 54.20 & 51.65 & 53.50 & 49.60 & 50.95 & 52.54 \\
AlignedForensics & 51.60 & 50.35 & 50.40 & 77.85 & 82.65 & 50.10 & 50.10 & 59.01 \\
B-Free & 54.75 & 53.85 & 63.25 & 92.25 & 62.10 & 57.35 & 72.40 & 65.14 \\
Corvi+ & 71.55 & 52.20 & 93.55 & 96.25 & 98.95 & 78.60 & 64.00 & 79.30 \\
Rajan+ & 51.10 & 50.00 & 54.55 & 75.70 & 79.55 & 50.50 & 50.25 & 58.81 \\
DDA & 76.75 & 65.05 & 80.25 & 88.70 & 77.15 & 71.05 & 74.50 & 76.21 \\
GAPL & 78.40 & 66.75 & 80.60 & 82.30 & 83.80 & 67.80 & 77.45 & 76.73 \\
DEAR-c & 92.45 & 70.55 & 98.70 & 97.85 & 99.15 & 93.25 & 68.30 & 88.61 \\
DEAR-r & 79.70 & 58.35 & 87.85 & 94.60 & 98.85 & 70.85 & 53.10 & 77.61 \\
ForensicConcept & 72.75 & 63.05 & 78.25 & 77.55 & 77.50 & 61.45 & 75.50 & 72.29 \\
PROBE & 54.00 & 56.95 & 73.90 & 97.70 & 85.70 & 89.95 & 89.00 & 78.17 \\
\midrule
Mean & 63.29 & 55.16 & 69.05 & 76.62 & 75.79 & 61.55 & 62.14 & 66.23 \\
\bottomrule
\end{tabular*}
\end{appendixdisplay}

\paragraph{JPEG sensitivity.}
Across the six local models, mean B.Acc falls from 79.19\% on Raw to 66.91\% on Aligned. For MiniMax-H3 alone, it falls from 70.56\% to 62.14\%. Tables~\ref{tab:t2i-Raw-extended} and~\ref{tab:t2i-Aligned-extended} report each model separately and give the seven-system mean in the last column.

When we average over all seven systems, each of the 14 detector configurations scores lower on Aligned. Mean B.Acc drops from 77.96\% to 66.23\%. Mean synthetic recall falls from 68.69\% to 45.23\%, whereas mean real recall is 87.23\% in both views. AIDE loses 34.94~pp of B.Acc, compared with 0.91~pp for B-Free. Individual generators can show the opposite pattern: for MiniMax, PROBE rises from 88.40\% to 89.00\%.

\subsection{Source-paired comparison with VAE reconstructions}
We now restrict both tasks to the five families with a corresponding VAE. Within each view, we use the same 1,000 photographs and the same real-image decisions for both tasks. This excludes Ming and FLUX-3 from the text-to-image results and KVAE from the reconstruction results. Table~\ref{tab:t2i-vae-extended} reports the difference in B.Acc (T2I minus VAE) for each family, averaged over detectors. Percentile intervals for the signed differences come from 20,000 paired bootstrap draws over the 379 photographers.

\begin{appendixdisplay}{table}
\centering
\caption{Source-paired comparison for the five families represented in both tasks. The VAE scores use the same subset of photographs as the text-to-image scores, not the full Eval set. B.Acc columns are percentages; gaps are in percentage points. Absolute gaps are calculated per detector before averaging. The 95\% percentile intervals resample photographers jointly across conditions; detectors and generated images are held fixed.}
\label{tab:t2i-vae-extended}
\small
\setlength{\tabcolsep}{3pt}
\begin{tabular*}{\linewidth}{@{\extracolsep{\fill}}llccccc@{}}
\toprule
View & Family & VAE & T2I & T2I minus VAE & 95\% CI & Absolute gap \\
\midrule
Raw & FLUX.1 & 60.07 & 75.10 & +15.03 & $[14.37,15.68]$ & 15.79 \\
Raw & FLUX.2 & 63.67 & 72.82 & +9.15 & $[8.56,9.74]$ & 12.12 \\
Raw & Qwen2.1 & 67.96 & 77.88 & +9.91 & $[9.43,10.40]$ & 9.91 \\
Raw & SD3.5 & 77.85 & 88.22 & +10.38 & $[9.81,10.95]$ & 11.69 \\
Raw & MiniMax & 72.08 & 70.56 & -1.52 & $[-2.26,-0.79]$ & 3.96 \\
Raw & Mean & 68.33 & 76.92 & +8.59 & $[8.18,9.00]$ & 10.69 \\
\midrule
Aligned & FLUX.1 & 54.03 & 63.29 & +9.26 & $[8.57,9.96]$ & 11.10 \\
Aligned & FLUX.2 & 52.58 & 55.16 & +2.58 & $[2.03,3.14]$ & 5.43 \\
Aligned & Qwen2.1 & 60.31 & 69.05 & +8.74 & $[8.15,9.33]$ & 10.53 \\
Aligned & SD3.5 & 64.96 & 76.62 & +11.66 & $[11.01,12.33]$ & 14.67 \\
Aligned & MiniMax & 62.21 & 62.14 & -0.07 & $[-0.74,0.58]$ & 3.13 \\
Aligned & Mean & 58.82 & 65.25 & +6.43 & $[5.99,6.88]$ & 8.97 \\
\bottomrule
\end{tabular*}
\end{appendixdisplay}

Across these five families on Aligned, mean B.Acc is 65.25\% for text-to-image outputs and 58.82\% for reconstructions, a difference of 6.43~pp (95\% CI $[5.99,6.88]$). The difference is not uniform across families: it is 11.66~pp for SD3.5, whereas for MiniMax it is $-0.07$~pp (95\% CI $[-0.74,0.58]$). Signed means can also hide opposing shifts across detectors. Averaging the absolute difference within each detector and family gives 8.97~pp overall and 3.13~pp for MiniMax.

\paragraph{What the comparison measures.}
Holding the real examples fixed does not isolate the effect of denoising: text-to-image outputs may differ from the source in scene layout and resolution, and we cannot verify which VAE the MiniMax-H3 service uses. A higher mean score on text-to-image outputs therefore does not show that prompt-based generation is inherently easier to detect. Reconstruction and text-to-image generation are complementary tests, not interchangeable estimates of detector performance.

\clearpage
\section{Text-to-Image Examples for FutureBench}\label{app:examples}

Figure~\ref{fig:eval-example} uses one photograph across all model groups for illustration only. The VAEs reconstruct the photograph itself. The T2I models receive descriptions of the scene, not its pixels, following the protocols in Appendix~\ref{app:t2i-details}.

\begin{appendixdisplay}{figure}
\includegraphics[width=0.94\textwidth]{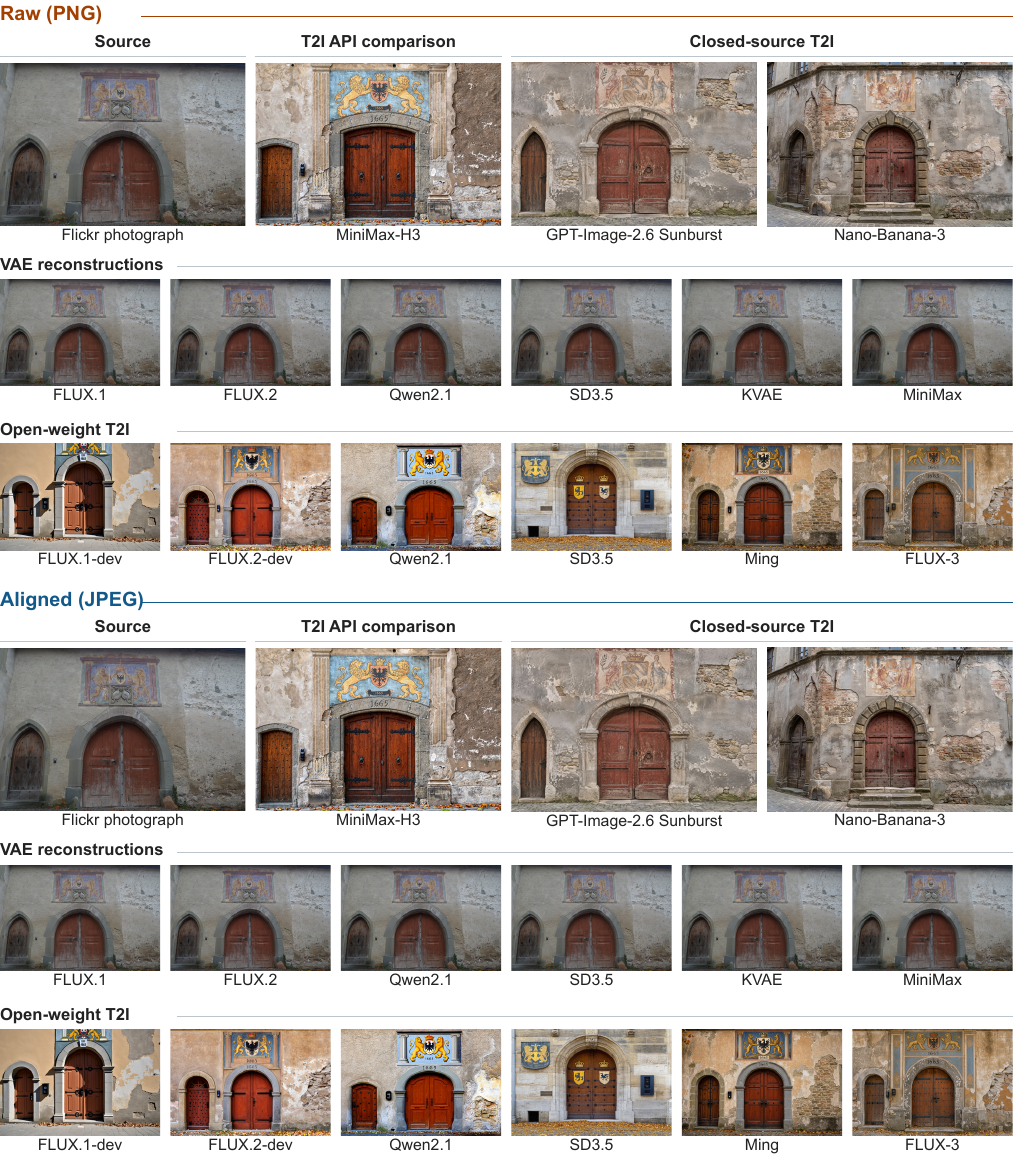}
\caption{One Flickr photograph, six VAE reconstructions, and nine text-to-image outputs. In each panel, the first row shows the source, the MiniMax-H3 API result, and the closed-source outputs from the second generation run (v2, text only). The next two rows show VAE reconstructions and locally generated images. Raw uses PNGs and Aligned uses JPEGs. Thumbnails preserve aspect ratios. Photo by \href{https://www.flickr.com/photos/pedrocaetano/55475966546}{Pedro Nuno Caetano (Flickr)}, \href{https://creativecommons.org/licenses/by/4.0/}{CC BY 4.0}.}
\label{fig:eval-example}
\end{appendixdisplay}

\end{document}